%% file: main.tex
\documentclass[acmsmall,screen,nonacm]{acmart}
\setcopyright{none}
\makeatletter
\@ifundefined{hyxmp@parse@acmart}{}{\let\hyxmp@parse@acmart\relax}
\makeatother
\usepackage{amsmath,amsthm,booktabs,tabularx,array,enumitem,microtype,needspace}
\usepackage{tikz}
\usetikzlibrary{arrows.meta,positioning,calc}
\usepackage{pgfplots}
\pgfplotsset{compat=1.18}
\pgfplotsset{every axis/.append style={font=\footnotesize}, every tick label/.append style={font=\scriptsize}, legend style={font=\footnotesize}, title style={font=\footnotesize}, every axis label/.append style={font=\footnotesize}}
\newcolumntype{Y}{>{\raggedright\arraybackslash}X}

\newtheorem{proposition}{Proposition}
\newtheorem{example}{Example}
\newcommand{\Feas}{\mathcal{F}}
\newcommand{\Req}{\mathcal{H}}
\newcommand{\Cand}{\mathcal{D}}

\definecolor{hsGray}{HTML}{767676}
\newcommand{\best}[1]{\textbf{\underline{#1}}}
\newcommand{\second}[1]{\textcolor{hsGray}{\underline{#1}}}
\setlist[itemize]{leftmargin=1.4em}
\setlist[enumerate]{leftmargin=1.6em}
\hypersetup{hidelinks,keeppdfinfo,pdftitle={What Survives Preregistered Testing in Multi-Agent Handoffs?},pdfauthor={Xiaobo Chen, Genliang Zhu, Ziyuan Wang, Chu Wang},pdfkeywords={LLM agents, subagents, replication, meta-analysis, heterogeneity, instrument artifacts, single-agent baseline, frontier models, equivalence testing, TOST, requirement checklist, TravelPlanner, multi-agent systems, agent handoff, orchestrator-subagent delegation, conditional user requirements, constraint loss, context engineering, instruction following, preregistered evaluation, quality-cost trade-off},pdfcreator={LaTeX}}
\title{What Survives Preregistered Testing in Multi-Agent Handoffs?}
\author{Xiaobo Chen}
\author{Genliang Zhu}
\author{Ziyuan Wang}
\author{Chu Wang}

\date{}
\makeatletter
\def\@mkauthors@i{\global\setbox\mktitle@bx=\vbox{\noindent\unvbox\mktitle@bx\par\medskip
  \noindent{\reset@font\fontsize{10bp}{12.5bp}\selectfont Xiaobo Chen\textsuperscript{1}, Genliang Zhu\textsuperscript{2,5}, Ziyuan Wang\textsuperscript{3}, Chu Wang\textsuperscript{4,5}\par}\medskip}}
\renewcommand\@authorsaddresses{}  
\makeatother
\begin{document}
\input{generated/finite-results}
\input{generated/v8/macros}
\input{generated/v9/macros-v9}
\input{generated/v9/macros-v9-derived}
\input{generated/sd/sd-macros}
\input{sections/00-abstract}
\renewcommand\keywordsname{\textbf{Keywords}}
\maketitle
\begingroup\makeatletter\renewcommand\@makefnmark{}\renewcommand\thefootnote{}%
\footnotetext{\footnotesize $^{1}$University of Massachusetts Amherst, USA. $^{2}$Georgia Institute of Technology, USA. $^{3}$Duke University, USA. $^{4}$University of Illinois Urbana-Champaign, USA. $^{5}$Accentrust, Canada. Correspondence to: Xiaobo Chen, xchen@umass.edu.}\endgroup

\input{sections/01-introduction}
\input{sections/02-related-work}
\input{sections/03-semantics}
\input{sections/04-interface-failures}
\input{sections/04b-finite-summary}
\input{sections/09-model-protocol}
\input{sections/09b-confirmatory-results}
\input{sections/09c-v4-sensitivity}

\input{sections/09d-v5-layer}
\input{sections/09e-v6-replication}
\input{sections/09f-v7-meta}

\input{generated/v8/section}
\input{sections/09g-v9-frontier}
\input{sections/10-discussion}
\input{sections/11-conclusion}
\section*{Use of AI Tools}
The study design, preregistration decisions and interpretation of results were made by the authors. LLM-based coding and writing assistants were used to implement and test experiment and analysis scripts and to draft and edit parts of the manuscript; the authors reviewed all of their outputs and take full responsibility for the content. AI tools are not authors. The language models evaluated in the experiments are objects of study, not authors or assistants, and no language model was used to score outcomes.

\bibliographystyle{ACM-Reference-Format}
\bibliography{references}
\appendix
\input{sections/05-method}
\input{sections/06-properties}
\input{sections/07-study-design}
\input{sections/08-results}
\input{sections/a-reproduction}
\input{sections/b-v9-cells}
\end{document}

%% file: generated/finite-results.tex
\newcommand{\FiniteEndpointTable}{\begin{table}[t]
\caption{Exact outcomes per budget on 36 authored development roots. The last column uses the 18 roots with declared preference statements. Aliased configurations share a row. Delivered violations and rejected outputs are distinct outcomes. Marks (\best{best}, \second{second best}; ties share): per column; more hard-complete and $Q$ outcomes and fewer violations are better.}
\label{tab:outcomes}
\footnotesize
\begin{tabularx}{\linewidth}{@{}Yrrrr@{}}
\toprule
Behavior group & Hard complete & Violating & In $Q$ & Ranked $Q$ \\
\midrule
Concatenation & \second{24/36} & 12/36 & 18/36 & 9/18 \\
Local-only diagnostic & \second{24/36} & 12/36 & 18/36 & 9/18 \\
Pairwise-only diagnostic & \second{24/36} & \second{3/36} & 18/36 & 9/18 \\
Full-request / matched CSP & \best{36/36} & \best{0/36} & \second{30/36} & \second{12/18} \\
Assumption audit + global repair & \best{36/36} & \best{0/36} & \second{30/36} & \second{12/18} \\
Exact minimum-change repair & \best{36/36} & \best{0/36} & 27/36 & 9/18 \\
Conditional / matched ordinal search & \best{36/36} & \best{0/36} & \best{36/36} & \best{18/18} \\
\bottomrule
\end{tabularx}
\end{table}}
\newcommand{\FiniteCostTable}{\begin{table}[t]
\caption{Total finite work per budget over all 36 assigned roots, including unsuccessful diagnostic outcomes. Input is 74,532 UTF-8 bytes for every group. Positive-control changes refer to the 24 initially hard-feasible roots. Units are not tokens, model latency, or fees. Marks (\best{best}, \second{second best}; ties share): per column; less work and fewer changed valid controls are better.}
\label{tab:cost}
\footnotesize
\begin{tabularx}{\linewidth}{@{}Yrrrr@{}}
\toprule
Behavior group & Candidates & Hard visits & Pref. visits & Changed valid \\
\midrule
Concatenation & \best{0} & \best{0} & \best{0} & \best{0/24} \\
Local-only diagnostic & 72 & \second{36} & \best{0} & \best{0/24} \\
Pairwise-only diagnostic & \second{63} & 81 & \best{0} & \best{0/24} \\
Full-request / matched CSP & 84 & 126 & \best{0} & \best{0/24} \\
Assumption audit + global repair & 84 & 138 & \best{0} & \best{0/24} \\
Exact minimum-change repair & 384 & 636 & \best{0} & \best{0/24} \\
Conditional / matched ordinal search & 384 & 636 & \second{144} & \second{15/24} \\
\bottomrule
\end{tabularx}
\end{table}}

%% file: generated/v8/macros.tex
\providecommand{\SCabstract}{}\renewcommand{\SCabstract}{On the two fresh root sets it was again never dominated, because it was the cheapest arm. Against the best parallel cell, its conformance differed by $-15.3$ points in v6 (significantly lower) and by $-13.9$ points in v7 (not distinguishable).}
\providecommand{\SCconclusion}{}\renewcommand{\SCconclusion}{On the two fresh root sets it was again never dominated, because it was the cheapest arm. Against the best parallel cell, its conformance differed by $-15.3$ points in v6 (significantly lower) and by $-13.9$ points in v7 (not distinguishable).}
\providecommand{\SCsurvivesFresh}{}\renewcommand{\SCsurvivesFresh}{v6 $-15.3$ vs.\ BUR, v7 $-13.9$ vs.\ FSR; cheapest, not dominated}
\providecommand{\SCsurvivesVerdict}{}\renewcommand{\SCsurvivesVerdict}{Not dominated (cheapest), but less conformant than the best parallel cell}
\providecommand{\MthirtyfiveAbstract}{}\renewcommand{\MthirtyfiveAbstract}{ A second model, Qwen3.6-35B-A3B, on 18 roots of the third set (Holm over two) gave structured $-$ summary $+0.0$ (Holm $p=1.000$, not supported) and reread $-$ handoff-only $+5.6$ (not supported).}
\providecommand{\MthirtyfiveConclusion}{}\renewcommand{\MthirtyfiveConclusion}{ A second model, Qwen3.6-35B-A3B, on 18 roots of the third set (Holm over two) gave structured $-$ summary $+0.0$ (Holm $p=1.000$, not supported) and reread $-$ handoff-only $+5.6$ (not supported).}

%% file: generated/v9/macros-v9.tex
\newcommand{\VnineGemmaFOTBInformative}{yes}
\newcommand{\VnineGemmaFOTBCeiling}{no}
\newcommand{\VnineGemmaFOTBSCDiff}{-8.3}
\newcommand{\VnineGemmaFOTBSCLo}{-15.3}
\newcommand{\VnineGemmaFOTBSCHi}{-1.4}
\newcommand{\VnineGemmaFOTBSCP}{0.118}
\newcommand{\VnineGemmaFOTBSCTost}{0.284}
\newcommand{\VnineGemmaFOTBSCEqb}{13.9}
\newcommand{\VnineGemmaFOTBSCDec}{not established}
\newcommand{\VnineGemmaFOTBHODiff}{+2.1}
\newcommand{\VnineGemmaFOTBHOLo}{-1.0}
\newcommand{\VnineGemmaFOTBHOHi}{+5.6}
\newcommand{\VnineGemmaFOTBHOP}{0.517}
\newcommand{\VnineGemmaFOTBHOTost}{<0.001}
\newcommand{\VnineGemmaFOTBHOEqb}{5.2}
\newcommand{\VnineGemmaFOTBHODec}{equivalent ($\pm$10)}
\newcommand{\VnineGemmaFOTBHTDiff}{+2.1}
\newcommand{\VnineGemmaFOTBHTLo}{-0.3}
\newcommand{\VnineGemmaFOTBHTHi}{+4.5}
\newcommand{\VnineGemmaFOTBHTP}{0.367}
\newcommand{\VnineGemmaFOTBHTTost}{<0.001}
\newcommand{\VnineGemmaFOTBHTEqb}{4.2}
\newcommand{\VnineGemmaFOTBHTDec}{equivalent ($\pm$10)}
\newcommand{\VnineGemmaFOTBHTpDiff}{-0.7}
\newcommand{\VnineGemmaFOTBHTpLo}{-6.6}
\newcommand{\VnineGemmaFOTBHTpHi}{+4.2}
\newcommand{\VnineGemmaFOTBHTpP}{0.903}
\newcommand{\VnineGemmaFOTBHTpTost}{0.002}
\newcommand{\VnineGemmaFOTBHTpEqb}{5.6}
\newcommand{\VnineGemmaFOTBHTpDec}{equivalent ($\pm$10)}
\newcommand{\VnineGLMFSFlashInformative}{yes}
\newcommand{\VnineGLMFSFlashCeiling}{no}
\newcommand{\VnineGLMFSFlashSCDiff}{+16.7}
\newcommand{\VnineGLMFSFlashSCLo}{+4.2}
\newcommand{\VnineGLMFSFlashSCHi}{+29.2}
\newcommand{\VnineGLMFSFlashSCP}{0.025}
\newcommand{\VnineGLMFSFlashSCTost}{1.000}
\newcommand{\VnineGLMFSFlashSCEqb}{27.8}
\newcommand{\VnineGLMFSFlashSCDec}{difference}
\newcommand{\VnineGLMFSFlashHODiff}{-13.9}
\newcommand{\VnineGLMFSFlashHOLo}{-21.5}
\newcommand{\VnineGLMFSFlashHOHi}{-6.6}
\newcommand{\VnineGLMFSFlashHOP}{<0.001}
\newcommand{\VnineGLMFSFlashHOTost}{1.000}
\newcommand{\VnineGLMFSFlashHOEqb}{20.5}
\newcommand{\VnineGLMFSFlashHODec}{difference}
\newcommand{\VnineGLMFSFlashHTDiff}{-0.7}
\newcommand{\VnineGLMFSFlashHTLo}{-6.2}
\newcommand{\VnineGLMFSFlashHTHi}{+4.5}
\newcommand{\VnineGLMFSFlashHTP}{1.000}
\newcommand{\VnineGLMFSFlashHTTost}{0.003}
\newcommand{\VnineGLMFSFlashHTEqb}{5.2}
\newcommand{\VnineGLMFSFlashHTDec}{equivalent ($\pm$10)}
\newcommand{\VnineGLMFSFlashHTpDiff}{-1.4}
\newcommand{\VnineGLMFSFlashHTpLo}{-10.8}
\newcommand{\VnineGLMFSFlashHTpHi}{+8.0}
\newcommand{\VnineGLMFSFlashHTpP}{1.000}
\newcommand{\VnineGLMFSFlashHTpTost}{0.110}
\newcommand{\VnineGLMFSFlashHTpEqb}{9.4}
\newcommand{\VnineGLMFSFlashHTpDec}{not established}
\newcommand{\VnineGptOssTZBInformative}{yes}
\newcommand{\VnineGptOssTZBCeiling}{no}
\newcommand{\VnineGptOssTZBSCDiff}{+0.0}
\newcommand{\VnineGptOssTZBSCLo}{+0.0}
\newcommand{\VnineGptOssTZBSCHi}{+0.0}
\newcommand{\VnineGptOssTZBSCP}{1.000}
\newcommand{\VnineGptOssTZBSCTost}{<0.001}
\newcommand{\VnineGptOssTZBSCEqb}{0.0}
\newcommand{\VnineGptOssTZBSCDec}{equivalent ($\pm$10)}
\newcommand{\VnineGptOssTZBHODiff}{+2.8}
\newcommand{\VnineGptOssTZBHOLo}{-1.0}
\newcommand{\VnineGptOssTZBHOHi}{+7.3}
\newcommand{\VnineGptOssTZBHOP}{0.878}
\newcommand{\VnineGptOssTZBHOTost}{0.002}
\newcommand{\VnineGptOssTZBHOEqb}{6.6}
\newcommand{\VnineGptOssTZBHODec}{equivalent ($\pm$10)}
\newcommand{\VnineGptOssTZBHTDiff}{+0.7}
\newcommand{\VnineGptOssTZBHTLo}{-1.7}
\newcommand{\VnineGptOssTZBHTHi}{+3.1}
\newcommand{\VnineGptOssTZBHTP}{1.000}
\newcommand{\VnineGptOssTZBHTTost}{<0.001}
\newcommand{\VnineGptOssTZBHTEqb}{2.8}
\newcommand{\VnineGptOssTZBHTDec}{equivalent ($\pm$10)}
\newcommand{\VnineGptOssTZBHTpDiff}{+0.7}
\newcommand{\VnineGptOssTZBHTpLo}{-1.7}
\newcommand{\VnineGptOssTZBHTpHi}{+3.1}
\newcommand{\VnineGptOssTZBHTpP}{1.000}
\newcommand{\VnineGptOssTZBHTpTost}{<0.001}
\newcommand{\VnineGptOssTZBHTpEqb}{2.8}
\newcommand{\VnineGptOssTZBHTpDec}{equivalent ($\pm$10)}
\newcommand{\VnineGPTSOsolInformative}{yes}
\newcommand{\VnineGPTSOsolCeiling}{yes}
\newcommand{\VnineGPTSOsolSCDiff}{+0.9}
\newcommand{\VnineGPTSOsolSCLo}{+0.0}
\newcommand{\VnineGPTSOsolSCHi}{+2.9}
\newcommand{\VnineGPTSOsolSCP}{1.000}
\newcommand{\VnineGPTSOsolSCTost}{<0.001}
\newcommand{\VnineGPTSOsolSCEqb}{2.7}
\newcommand{\VnineGPTSOsolSCDec}{equivalent ($\pm$10)}
\newcommand{\VnineGPTSOsolHODiff}{-0.5}
\newcommand{\VnineGPTSOsolHOLo}{-1.4}
\newcommand{\VnineGPTSOsolHOHi}{+0.4}
\newcommand{\VnineGPTSOsolHOP}{1.000}
\newcommand{\VnineGPTSOsolHOTost}{<0.001}
\newcommand{\VnineGPTSOsolHOEqb}{1.2}
\newcommand{\VnineGPTSOsolHODec}{equivalent ($\pm$10)}
\newcommand{\VnineGPTSOsolHTDiff}{+0.0}
\newcommand{\VnineGPTSOsolHTLo}{-0.9}
\newcommand{\VnineGPTSOsolHTHi}{+0.9}
\newcommand{\VnineGPTSOsolHTP}{1.000}
\newcommand{\VnineGPTSOsolHTTost}{<0.001}
\newcommand{\VnineGPTSOsolHTEqb}{0.7}
\newcommand{\VnineGPTSOsolHTDec}{equivalent ($\pm$10)}
\newcommand{\VnineGPTSOsolHTpDiff}{+0.0}
\newcommand{\VnineGPTSOsolHTpLo}{-0.9}
\newcommand{\VnineGPTSOsolHTpHi}{+0.9}
\newcommand{\VnineGPTSOsolHTpP}{1.000}
\newcommand{\VnineGPTSOsolHTpTost}{<0.001}
\newcommand{\VnineGPTSOsolHTpEqb}{0.7}
\newcommand{\VnineGPTSOsolHTpDec}{equivalent ($\pm$10)}
\newcommand{\VnineGPTSOterraInformative}{yes}
\newcommand{\VnineGPTSOterraCeiling}{yes}
\newcommand{\VnineGPTSOterraSCDiff}{+0.0}
\newcommand{\VnineGPTSOterraSCLo}{+0.0}
\newcommand{\VnineGPTSOterraSCHi}{+0.0}
\newcommand{\VnineGPTSOterraSCP}{1.000}
\newcommand{\VnineGPTSOterraSCTost}{<0.001}
\newcommand{\VnineGPTSOterraSCEqb}{0.0}
\newcommand{\VnineGPTSOterraSCDec}{equivalent ($\pm$10)}
\newcommand{\VnineGPTSOterraHODiff}{+0.0}
\newcommand{\VnineGPTSOterraHOLo}{+0.0}
\newcommand{\VnineGPTSOterraHOHi}{+0.0}
\newcommand{\VnineGPTSOterraHOP}{1.000}
\newcommand{\VnineGPTSOterraHOTost}{<0.001}
\newcommand{\VnineGPTSOterraHOEqb}{0.0}
\newcommand{\VnineGPTSOterraHODec}{equivalent ($\pm$10)}
\newcommand{\VnineGPTSOterraHTDiff}{+0.0}
\newcommand{\VnineGPTSOterraHTLo}{+0.0}
\newcommand{\VnineGPTSOterraHTHi}{+0.0}
\newcommand{\VnineGPTSOterraHTP}{1.000}
\newcommand{\VnineGPTSOterraHTTost}{<0.001}
\newcommand{\VnineGPTSOterraHTEqb}{0.0}
\newcommand{\VnineGPTSOterraHTDec}{equivalent ($\pm$10)}
\newcommand{\VnineGPTSOterraHTpDiff}{+0.0}
\newcommand{\VnineGPTSOterraHTpLo}{+0.0}
\newcommand{\VnineGPTSOterraHTpHi}{+0.0}
\newcommand{\VnineGPTSOterraHTpP}{1.000}
\newcommand{\VnineGPTSOterraHTpTost}{<0.001}
\newcommand{\VnineGPTSOterraHTpEqb}{0.0}
\newcommand{\VnineGPTSOterraHTpDec}{equivalent ($\pm$10)}
\newcommand{\VnineSCSurvivesFrontier}{yes}

%% file: generated/v9/macros-v9-derived.tex
\newcommand{\VnineWfFrontier}{1,152} 
\newcommand{\VnineWfLocal}{720} 
\newcommand{\VnineWfTotal}{4,464} 
\newcommand{\VnineCallsTotal}{19,285} 
\newcommand{\VnineSolSysFail}{5} 
\newcommand{\VnineGemmaSysFail}{1} 
\newcommand{\VnineSolGthree}{0.5} 
\newcommand{\VnineGLMTruncFSR}{18.1} 
\newcommand{\VnineGLMTruncFSH}{16.7} 
\newcommand{\VnineGLMGtwo}{0.9} 
\newcommand{\VnineGLMSCTruncDiff}{-1.4} 
\newcommand{\VnineGLMSCTruncCI}{[-11.1, +6.9]} 
\newcommand{\VnineGLMHOTruncDiff}{-4.9} 
\newcommand{\VnineGLMHOTruncCI}{[-12.8, +3.5]} 
\newcommand{\VnineGemmaSCbestDiff}{-9.7} 
\newcommand{\VnineGemmaSCbestHolm}{0.002} 
\newcommand{\VnineGemmaSCbestCell}{FUR} 
\newcommand{\VnineGemmaSCRawP}{0.029} 
\newcommand{\VnineGptOssHMDiff}{-8.3} 
\newcommand{\VnineGptOssHMHolm}{0.022} 
\newcommand{\VnineGptOssHMxHolm}{0.054} 
\newcommand{\VnineGptOssBriefFail}{3.9} 
\newcommand{\VnineGptOssStructParse}{75.6} 
\newcommand{\VnineSolUsdRatio}{5.8} 
\newcommand{\VnineSolTokRatio}{4.5} 
\newcommand{\VnineTerraUsdRatio}{5.4} 
\newcommand{\VnineTerraTokRatio}{4.4} 
\newcommand{\VnineRetestN}{36} 
\newcommand{\VnineTierMax}{0.9} 
\newcommand{\VnineUsdSol}{195} 
\newcommand{\VnineUsdTerra}{84} 
\newcommand{\VnineUsdTotal}{279} 
\newcommand{\VnineNemoGtwo}{40} 
\newcommand{\VnineNemoThink}{4} 
\newcommand{\VnineNemoCalls}{5} 
\newcommand{\VnineQwenSCDiff}{-3.7} 
\newcommand{\VnineQwenSCHolm}{0.571} 
\newcommand{\VnineQwenHODiff}{-13.9} 
\newcommand{\VnineQwenHOHolm}{0.039} 
\newcommand{\VnineQwenHTDiff}{+3.7} 
\newcommand{\VnineQwenHTHolm}{0.358} 
\newcommand{\VnineQwenHTpDiff}{+14.8} 
\newcommand{\VnineQwenHTpHolm}{<0.001} 

%% file: generated/sd/sd-macros.tex
\newcommand{\SDvThreeHOne}{17.5} 
\newcommand{\SDvThreeHTwo}{17.5} 
\newcommand{\SDvThreeHThree}{23.9} 
\newcommand{\SDvThreeLinHThree}{19.4} 
\newcommand{\SDvThreeTruncHOne}{15.8} 
\newcommand{\SDvThreeLlamaHThree}{33.5} 
\newcommand{\SDvThreeStrictHTwo}{17.6} 
\newcommand{\SDvFourA}{29.6} 
\newcommand{\SDvFourPhQwen}{21.0} 
\newcommand{\SDvFiveHThreep}{19.0} 
\newcommand{\SDvFiveHTwo}{13.2} 
\newcommand{\SDvFiveFSRFSH}{18.9} 
\newcommand{\SDvFiveHOne}{31.1} 
\newcommand{\SDvFiveHM}{24.7} 
\newcommand{\SDvSixHTwo}{17.6} 
\newcommand{\SDvSevenHThreep}{31.7} 
\newcommand{\SDvSevenHTwo}{28.3} 
\newcommand{\SDvNineGLMSCTrunc}{28.0} 
\newcommand{\SDvNineGLMHOTrunc}{25.2} 

%% file: sections/00-abstract.tex
\begin{abstract}
\begin{list}{}{\setlength{\leftmargin}{1.5em}\setlength{\rightmargin}{1.5em}\setlength{\parsep}{5pt}\setlength{\listparindent}{0pt}\setlength{\itemindent}{0pt}}\item[]\small
{\centering\normalsize\bfseries Abstract\par}\vspace{4pt}
\noindent  A user tells an AI assistant that a one-week delivery delay is fine, or a packaging change is fine, but not both. An orchestrator splits the request across parallel subagents. Each part passes its own check, yet the merged plan can break the rule: accepted, but wrong. We tested which handoff designs keep such requirements in seven preregistered layers with over 8,000 workflows and nine models, scored exactly with no LLM judge. We varied whether subagents see the full request or a brief, whether they return summaries or structured records, and whether the merger rereads the request. No interface effect held up across task sets. Rereading at merge helped Qwen3-8B on the original tasks ($+5.6$ points, Holm $p = 0.028$) but not on fresh tasks ($+2.4$, $p = 0.44$). Visibility and handoff-form effects varied across three task sets ($I^2 = 86\%$ and $87\%$). Two early effects came from the instrument: empty summaries and an orchestrator that answered instead of delegating. A replication on five new models, including two GPT-6.1 tiers, added equivalence tests. Every interface contrast (visibility, rereading, handoff form) stayed within $\pm 10$ points for the GPT-6.1 tiers, gpt-oss-20b and Gemma-4-12B. Only GLM-4.7-Flash differed, and only where its outputs hit the length limit. A single agent reading the whole request was the cheapest design for every model, never dominated on quality and cost. With GPT-6.1 it cost under a fifth of any parallel design. Builders should start from a single context and test handoff designs on many task sets.
\end{list}
\end{abstract}

%% file: sections/01-introduction.tex
\section{Introduction}
LLM orchestrators increasingly split a user request across parallel subagents and merge their results. User requirements are often \emph{conditional}: an option is acceptable only while another branch keeps a particular value, an exception applies to one entity but not another, or a ranking changes with a decision made elsewhere. Each subagent's proposal can be locally valid while the merged plan violates the request: the plan is accepted, but wrong. The same failure appears in LLM code repairs that pass a release check after an API migration yet return wrong results~\cite{RChen26abw}, and in coding agents whose repairs turn CI green but keep the documented bug~\cite{RChen26gci}. For example, a user may allow either a one-week delivery delay or a packaging change, but not both. Concurrent work shows that requirements are lost at agent boundaries in general~\cite{R23,R24,R25,R29,RChen26sig}. Left open are three questions: which interface choices preserve conditional requirements across a parallel fan-out and merge, how request length affects that, and at what cost.

We report a preregistered diagnostic study of this question. Three interface factors are crossed: whether subagents see the full request or only an orchestrator-written brief (visibility), whether handoffs are free-text summaries or structured records (form; a typed-graph form was piloted but not carried into the confirmatory runs), and whether the merger rereads the original request (reread). Requests carry declared distractors at nominal lengths from 1k to 16k tokens. Every outcome is scored exactly against a finite specification, without an LLM judge, and every model call is counted in a whole-workflow token cost. The confirmatory banks use six structural lineages and three domains that never appear in development. We ran Qwen3-8B and Llama-3.1-8B, 1,224 workflows in total, under a two-stage freeze. A disclosed, pilot-informed instrument fix to the final output format was applied before any held-out data were touched. Later layers, each frozen before its first model call, add a sensitivity layer (v4); an uncut factorial with genuine summaries, a larger model and the low-cost commercial GPT-5.6-luna, a TravelPlanner-derived track and a checklist method (v5); two replications on independently generated fresh roots with a random-effects meta-analysis (v6, v7); a single-context control on the fresh roots (v8); and a replication of the confirmatory core on five new models, including two GPT-6.1 frontier tiers, with equivalence tests (v9). Throughout, \emph{preregistered} means that a layer's written plan and its collection and scoring code were hash-frozen with SHA-256 before the layer's first test-model call. The plans are not on a public registry. Departures are listed with each layer (for example, the v3 analysis scripts were written after collection; Section~\ref{sec:departures}).

Across seven preregistered layers (v3--v9; Table~\ref{tab:survives}), two findings survive, and a third, about interface effects, is that they do not replicate.
\begin{itemize}
\item \emph{Instrument artifacts.} Statistically significant ``interface effects'' were inflated, distorted or entirely produced by the measurement instrument.
  \begin{itemize}
  \item In the confirmatory layer, structured handoffs beat summaries by 17 points. Qwen3's summary workers, however, had returned bare assignments. With genuine summaries in the extension layer, the direction reversed: summaries beat structured handoffs by 7.6 points ($p=0.009$; a confirmatory test only under one of two readings of the preregistration, Section~\ref{sec:v5}).
  \item The finding that brief-only subagents conform better than full-request subagents (contrary to prediction, $-9.7$) shrank when Llama's truncation was reduced and weakened in a post hoc completion of the design. With genuine summaries, it held only in the structured/reread pair.
  \item GPT-5.6-luna's significant visibility and checklist effects came entirely from an orchestrator that sometimes answered instead of delegating.
  \end{itemize}
  The two Qwen3 effects are not purely artifacts. With genuine summaries and little truncation on fresh roots they remained large (brief over full by 19.8 points in v6; structured over summary by 11.5 in v6 and 21.5 in v7), but their direction changed between root sets. Only the GPT-5.6-luna effects are pure artifacts.
\item \emph{A strong single-context baseline.} A single-context agent was on the quality--cost frontier (joint conformance against whole-workflow tokens) at every length and in every layer that included it. It was the cheapest arm in every family and at the ceiling for GPT-5.6-luna. A verbatim-checklist interface designed to beat it never did. \SCabstract
\item \emph{Interface effects that do not replicate.} Rereading the original request at merge was inconclusive in the cut confirmatory design. It helped Qwen3-8B by 11.2 points in a fixed-handoff replay and by 5.6 points in the uncut factorial (Holm $p=0.028$), all on the same 36 roots. An independent replication on 36 fresh roots gave only $+2.4$ ($p=0.44$). On the fresh roots, visibility and handoff form were significant in directions opposite to the v5 estimates on the original roots, which used the same prompts and settings (the artifact-affected v3 estimates had pointed the same way as the fresh roots). A third independent root set and a preregistered random-effects meta-analysis across the three sets quantify this dependence.
  \begin{itemize}
  \item No pooled effect is significant.
  \item Visibility and handoff form are heterogeneous ($I^2=86\%$ and $87\%$; between-set SD 12--14 points).
  \item Rereading is the only consistent effect ($+3.9$ pooled, $I^2=0\%$), but it is not significant (Holm $p=0.47$).
  \end{itemize}
  A final frozen replication (v9) on five new models bounds the interface effects instead of only failing to detect them. With a $\pm 10$-point equivalence margin, all four primary contrasts were equivalent for GPT-6.1-sol, GPT-6.1-terra and gpt-oss-20b, and the three interface contrasts were equivalent for Gemma-4-12B. GLM-4.7-Flash showed two differences (single context minus the full-visibility, structured, reread cell: $\VnineGLMFSFlashSCDiff$ points; full minus brief visibility: $\VnineGLMFSFlashHODiff$). Both trace to the full-visibility structured cells, where $\VnineGLMTruncFSR\%$ of the reread workflows hit the output-length limit. The single context was again never dominated and was the cheapest cell for every model (Section~\ref{sec:v9}).
\end{itemize}
Conformance did not decline with request length.

\input{generated/v5/tab-survives}

Our contributions are:
\begin{enumerate}
\item a controlled, exactly scored measurement of conditional-requirement preservation across crossed handoff-interface factors (visibility, summary vs.\ structured handoff, merger reread) and a length gradient;
\item a fully disclosed preregistration record, including an instrument fix, matched-pair estimands under a throughput cut, all preregistered sensitivity analyses, a frozen extension layer across three model tiers and a natural-request track, and two independent fresh-root replications with a preregistered meta-analysis of between-root-set heterogeneity;
\item a frozen replication on five new models from three vendors, including two GPT-6.1 frontier tiers, that turns the null interface results into equivalence bounds of $\pm 10$ points and tests the single context on tokens, wall-clock time and USD;
\item an executable finite reference that separates coverage failures from selection objectives, including a lexicographic minimal-edit-within-quality repair (Section~\ref{sec:finite}; details in Appendices~\ref{sec:method}--\ref{app:reproduction}).
\end{enumerate}
The study measures where conformance differs between interfaces. It does not causally attribute losses to the delegation or the merge stage, and it does not measure latency benefits of parallelism.

Section~\ref{sec:related} reviews related work. Sections~\ref{sec:semantics} and~\ref{sec:interface} define conditional requirements and what an interface can lose, and Section~\ref{sec:finite} summarizes an exactly scored finite reference that fixes the endpoints and controls used later (full treatment in Appendices~\ref{sec:method}--\ref{sec:results}). Section~\ref{sec:models} gives the model-study design and defines the cell codes and hypotheses. Sections~\ref{sec:confirmatory}--\ref{sec:v6} report the model layers in the order in which they were preregistered, Section~\ref{sec:v7} adds a third root set and the meta-analysis across root sets, Section~\ref{sec:v8} tests the single context on the fresh roots and a second model on the third set, and Section~\ref{sec:v9} replicates the confirmatory core on five new models. Section~\ref{sec:discussion} discusses evidence boundaries.

%% file: generated/v5/tab-survives.tex
\begin{table}[tp]
\caption{What survives across the seven preregistered layers, v3--v9 (joint hard conformance, percentage points). v3, v4 and v5 share the same 36 held-out base roots. v6 and v7 repeat the v5 parallel cells for Qwen3-8B on two further independent sets of 36 fresh roots; ``pooled'' is the preregistered random-effects meta-analysis over v5, v6 and v7 at 1k (Section~\ref{sec:v7}). v6 values in this column use 1k and 8k, as in the v6 primary analysis (Table~\ref{tab:v6}); the meta-analysis (Table~\ref{tab:v7meta}) uses 1k only, so its v6 entries differ (e.g.\ H1 $-19.8$ here vs.\ $-20.1$ at 1k). v9 runs five new models on the v6 and v7 roots; ``equivalent'' means TOST at $\pm 10$ points (Holm), and the bound is the largest equivalence bound among the equivalent models (Section~\ref{sec:v9}).}
\label{tab:survives}
\footnotesize
\setlength{\tabcolsep}{3pt}
\begin{tabularx}{\linewidth}{@{}>{\raggedright\arraybackslash}p{.11\linewidth}YYYYY>{\raggedright\arraybackslash}p{.13\linewidth}@{}}
\toprule
Claim & v3 confirmatory & Correction or check & v5 extension & v6 / v7 fresh roots; pooled & v9 five new models & Verdict \\
\midrule
Structured $>$ summary (H3) & $+17.0$, supported & Qwen3's summaries were empty (bare JSON); the v4 enforced-summary check narrowly failed & Genuine summaries: structured $-$ summary $= -7.6$, $p=0.009$ (Holm $0.036$ under §3; descriptive under §4) & v6 $+11.5$ (Holm $0.009$); v7 $+21.5$ (Holm $<0.001$); pooled $+6.5$, n.s., $I^2=87\%$ & Equivalent for GPT-6.1-sol, GPT-6.1-terra, gpt-oss-20b and Gemma-4-12B (bound $\le\VnineGemmaFOTBHTpEqb$); GLM-4.7-Flash not established & Root-set dependent; within $\pm 10$ for 4 of 5 new models \\
Brief $>$ full (H1) & $-9.7$, contrary to prediction & Llama's effect shrinks to $-4.2$ when truncation is reduced; post hoc 2$\times$2 gives $-4.0$ & $+4.9$, n.s.; the structured/reread pair is still $-9.7$, the summary pairs are $+8.3$ / $+13.9$ & v6 $-19.8$ (Holm $0.005$); v7 $-2.1$, n.s.; pooled $-1.4$, n.s., $I^2=86\%$ & Equivalent for 4 of 5 (bound $\le\VnineGptOssTZBHOEqb$); GLM-4.7-Flash $\VnineGLMFSFlashHODiff$ (Holm $\VnineGLMFSFlashHOP$), in truncated cells & Root-set dependent; within $\pm 10$ for 4 of 5 new models \\
Reread $>$ handoff-only (H2) & $+4.5$, n.s.; strict parser $-6.2$ & Fixed-handoff replay $+6.5$ (Qwen3 $+11.2$, Llama $+1.1$) & Qwen3-8B $+5.6$, Holm $0.028$; FSR$-$FSH $-8.3$; 35B $0.0$; GPT-5.6-luna $+1.4$ & v6 $+2.4$, $p=0.44$; v7 $+6.2$, n.s.; pooled $+3.9$, $I^2=0\%$ & Equivalent for all 5 (bound $\le\VnineGLMFSFlashHTEqb$) & Not replicated; small, consistent, n.s.; within $\pm 10$ for all 5 new models \\
GPT-5.6-luna H1c / HM & -- & 29 orchestrator outputs answered instead of delegating & $+20.8$ / $-19.4$ under ITT; $0.0$ / $0.0$ when those are excluded (post hoc) & -- & GPT-6.1: no orchestrator answered instead of delegating; all contrasts equivalent & Artifact (protocol compliance) \\
Single context & On the quality--cost frontier at every length & -- & Never beaten by the checklist arm; cheapest arm in every family; 100\% for GPT-5.6-luna & \SCsurvivesFresh & Never dominated; cheapest for every model; SC $-$ FSR equivalent for 3 models, $\VnineGemmaFOTBSCDiff$ (not established) for Gemma-4-12B, $\VnineGLMFSFlashSCDiff$ for GLM-4.7-Flash & \SCsurvivesVerdict; never dominated in v9 \\
\bottomrule
\end{tabularx}
\end{table}

%% file: sections/02-related-work.tex
\section{Related Work}
\label{sec:related}
\subsection{Conditional preferences and joint constraints}
CP-nets represent conditional ceteris-paribus preference statements~\cite{R02}. Their ordinal interpretation differs from both hard feasibility and an arbitrary additive reward. Semiring-based constraints provide a mature framework for satisfaction and optimization~\cite{R03}; distributed constraint satisfaction and optimization provide context-dependent messages and joint reasoning~\cite{R04,R05}. These foundations rule out describing a hard mutual exclusion, a conditional ordering, or a cross-agent constraint as a newly invented concept. They also motivate measuring message size rather than equating a small number of messages with a small communication cost.

Assume-guarantee verification checks a component under assumptions that must be discharged by its environment~\cite{R06}. Work on soft-constraint abstraction studies which information about optimal solutions carries over when a problem is mapped to an abstract version~\cite{R32}, and preference-aware agent composition already combines preferences with component behavior~\cite{R08}. Our conditional soundness proposition specializes these ideas to a finite merge interface. It does not prove that language-model extraction is complete or that an arbitrary summary preserves preferences.

\subsection{Constraint-aware agent planning and handoff}
Planning with Multi-Constraints via Collaborative Language Agents distinguishes local and global constraints and uses collaborative planning~\cite{R01}. Its reported TravelPlanner prompts have a specific global-constraint setting; this is not a general inability of its framework to represent multiple constraints. Decompose, Plan in Parallel, and Merge generates local candidates and checks combinations against global constraints, including refinement~\cite{R15}. Its fallback to a plan satisfying the most constraints must not be equated with satisfying every hard requirement.

ATLAS models planning with constraint scopes and relations, maintains constraints, and obtains targeted feedback from a planner--checker loop~\cite{R21}. Its discussion of a formal CSP solver as an enhancement should not be confused with an implemented complete solver. These systems already cover much of the generic decomposition, checking, and revision pipeline. The question here is the handling of proposal-specific qualifications and the attribution of hard and ordinal losses in fixed locally extendable bundles.

Routed Graph Handoff adaptively selects handoff representations whose graphs already include constraints, preconditions, postconditions, and dependencies~\cite{R16}. The receiving prompt is part of its method; a comparison cannot remove that prompt and attribute the resulting failure to graph handoff. Intelligent AI Delegation discusses contract-oriented decomposition, responsibility, and verification~\cite{R17}. LLMCompiler coordinates parallel function calls with execution dependencies~\cite{R11}. An execution dependency graph and a user preference relation address different questions: correct call order does not by itself establish joint user-requirement satisfaction.

Several concurrent preprints measure requirement loss at agent boundaries directly. Summary handoffs can retain operational facts while losing the boundary rules governing their use~\cite{R23}; decomposing a compliance workflow into orchestrator and subagents attenuates policy-relevant facts, more strongly for smaller models~\cite{R24}; context compaction drops most user side constraints unless they are carried in a separate structured channel~\cite{R25}. In an earlier study of signed requirement manifests, signing protected requirements in transit, but requirements corrupted during the orchestrator's extraction, before signing, still led to unsafe merges~\cite{RChen26sig}. How a handed-off history describes an earlier error changes whether the receiving agent recovers~\cite{RPak26}, and aggregators that are safe on their own can repeat a corrupted subagent's error, so that system safety lands near that of the weakest agent~\cite{RWan26}. A stylized model trades long-context attention cost against a handoff tax~\cite{R27}, and coding-agent takeover compares summary and structured handoff notes~\cite{R28}. MasDrift compares single-agent, centralized, and decentralized architectures on 600 tasks with reserved actions and evaluates a defense that re-anchors pending calls to the original user request~\cite{R29}; that defense is the closest prior analogue of our merger-reread factor, although it targets authorization rather than conditional requirements and is not crossed with handoff form or request length. A position paper frames such losses as constraint drift and argues that constraints must be carried as maintained state~\cite{R30}, and SquidAgent analyzes when parallelization pays off given re-exploration and alignment costs~\cite{R31}, which bears on our finding that a single context is cost-efficient. Loss of constraints at a handoff is therefore not a new observation here (Table~\ref{tab:concurrent}). The remaining question is narrower, and the study measures it rather than attributing losses to a delegation or merge stage: which interface choices (full-request visibility, handoff form, rereading at merge) and which request lengths determine whether \emph{conditional} requirements with triggers and scopes survive a \emph{parallel} fan-out and merge, measured by exact finite scoring and whole-workflow token cost.

Whether the multi-agent structure is needed at all is a related question.  Li argues that a multi-agent system can be compiled into a single agent that selects from a library of skills, reports competitive accuracy with substantially lower token use and latency on reasoning benchmarks, and finds that skill-selection accuracy drops sharply once the library passes a critical size~\cite{RLi26}.  Our single-context control is an empirical counterpart in a different setting: on conditional-requirement workflows it was never dominated on quality and cost by any parallel configuration, although it was not always the most conformant. In generative search, delegation likewise gave no consistent accuracy improvement over non-delegated setups, with failures to preserve and use information between agents among the recurring failure modes~\cite{RSto26}.

\begin{table}[t]
\caption{Positioning against the closest concurrent handoff-loss studies. Entries summarize the setting as stated in each paper's abstract; ``--'' means not stated there, not that the work cannot support it.}
\label{tab:concurrent}
\footnotesize
\begin{tabularx}{\linewidth}{@{}p{.13\linewidth}YYYYY@{}}
\toprule
 & Facts Without Rules~\cite{R23} & Governance at the Boundary~\cite{R24} & Context compaction~\cite{R25} & MasDrift~\cite{R29} & This study \\
\midrule
Lost content & Boundary rules on how facts may be used & Policy-relevant facts & User side constraints & Authorization boundaries (reserved actions) & Conditional requirements (trigger, scope, exception) \\
Topology & Agent-to-agent summary handoff & Single loop vs.\ pipeline vs.\ orchestrator--subagent & Single agent, compacted context & Single vs.\ centralized vs.\ decentralized; depth and width & Parallel fan-out, then merge \\
Handoff form & Budgeted summaries & Decomposed workflow messages & Compaction vs.\ separate extractor & -- & Summary vs.\ structured (crossed; graph piloted only) \\
Return to the original request & -- & -- & -- & Re-anchoring defense for pending calls & Merger reread, crossed with visibility and form \\
Length gradient & Word budget & -- & -- & -- & 1k--16k tokens with declared distractors \\
Scoring & Survival of markers vs.\ facts & Compliance outcomes & Constraint retention & Completion and unauthorized actions & Exact finite state + rule-level satisfaction \\
Cost & -- & -- & -- & -- & Whole-workflow tokens; quality--cost frontier \\
\bottomrule
\end{tabularx}
\end{table}

\subsection{Preference following and failure evaluation}
PrefEval studies preference recognition and following~\cite{R09}, while AgentIF evaluates instruction following in agentic scenarios, where long instructions carry many constraints, including conditional constraints and tool specifications~\cite{R12}. AcCoRD addresses preference dynamics during collaboration~\cite{R18}; LaMP benchmarks language-model outputs personalized to individual user profiles~\cite{R34}; PrefIx concerns interaction preferences~\cite{R20}. These works motivate preserving the distinction between current-request business choices, persistent preferences, and communication style. Our finite contracts do not estimate latent individual preferences or user satisfaction.

TravelPlanner supplies a public planning task and environment~\cite{R10}. A task augmented by an author with packaging or exception conditions is not an unmodified TravelPlanner task. We therefore separate public-source qualification from authored semantic cases and do not pool their denominators.

MAST categorizes multi-agent system failures~\cite{R13}; automated attribution work identifies responsible agents and decisive steps~\cite{R14}. TraceElephant retains full execution inputs and contexts and considers controlled re-execution and counterfactual checks~\cite{R22}. Complete traces or re-execution alone are thus not novel here. Our diagnosis concerns the particular trigger, scope, relation, or ordering changed between a locally qualified proposal and its combination. Fixed inputs aid identification but do not establish additive causal contributions of all modules in an end-to-end workflow.

\subsection{Measurement practice for agent evaluation}
Agent evaluations that report accuracy without cost can reach mistaken conclusions about the sources of accuracy gains, and benchmarks without adequate holdout sets invite overfitting~\cite{RKap24}. Flaws in task setup or reward design, such as counting empty responses as successful, can over- or underestimate agent performance~\cite{RZhu25}. Treating evaluation questions as draws from a super-population yields formulas for comparing models and planning evaluations~\cite{RMil24}, and mutation analysis of multi-agent workflows shows that task-success test suites often miss a silently removed restriction~\cite{RKah26}. Our instrument artifacts (empty summaries, truncation, an orchestrator that did not delegate), the quality--cost frontier, and the replications on independently generated root sets are concrete instances of these concerns in a handoff setting.

\begin{table}[t]
\caption{Capabilities already covered by prior work and the comparison obligation they impose. The finite controls of Appendix~\ref{sec:design} are capability controls, not claimed native reproductions.}
\label{tab:prior}
\footnotesize
\begin{tabularx}{\linewidth}{@{}p{.25\linewidth}YY@{}}
\toprule
Prior family & Existing capability & Required comparison \\
\midrule
Constraint planning & Local/global conditions, joint checking, revision & Full request and same joint repair space \\
Graph handoff & Typed conditions and dependency interpretation & Same relation information and receiving semantics \\
Distributed constraints & Contextual relations and joint optimization & Same finite specification and measured search \\
Conditional preferences & Ordinal conditional comparison & Same preference-selection capability \\
Failure attribution & Full input traces and re-execution & Requirement-level rather than generic trace claims \\
\bottomrule
\end{tabularx}
\end{table}

%% file: sections/03-semantics.tex
\section{Requirements, Proposals, and Conditions}
\label{sec:semantics}
\subsection{Requests and feasible assignments}
Let a current request contain visible text $R$, facts $K$, variables $X$, finite domains $\Cand_x$, hard requirements $\Req$, and expressed preference statements $P$. The specification is fixed during a merge. A complete assignment $y$ provides one permitted value for every required variable. It cannot omit a branch to avoid a conflict. For a hard condition $h$, its scope $S_h\subseteq X$ identifies the variables used by its relation. The feasible set is
\begin{equation}
\Feas=\{y\in\prod_{x\in X}\Cand_x:\ \forall h\in\Req,\ h(y|_{S_h})=\mathsf{true}\}.
\label{eq:feasible}
\end{equation}
All required obligations must also be completed. A legal partial draft, a clarification, a rejection, and a completed task are distinct outcomes. Authorization is fixed independently: a favorable preference ordering does not authorize an otherwise prohibited action.

\begin{example}[Mutually exclusive changes]
Let $d,p\in\{0,1\}$ indicate a delay and a packaging change. The request permitting each but not both has $h(d,p)=\neg(d\land p)$ and $\Feas=\{(0,0),(1,0),(0,1)\}$. Neither one-variable projection contains the prohibition of $(1,1)$.
\end{example}

The example is a hard constraint. A statement such as ``prefer to avoid changing both'' can instead specify an ordering within a larger feasible set. The interpreter does not upgrade a soft ordering into a prohibition. Explicit priority and current-order exceptions are applied only in their stated scope; an exception for one order does not become a rule for another order or a future request.

\subsection{Local validity has several meanings}
Branch $i$ controls variables $X_i$. Its proposal $y_i$ can satisfy all genuinely local requirements and can still depend on external variables. We call it \emph{extendable} when
\begin{equation}
\exists z\in\prod_{x\notin X_i}\Cand_x:\ y_i\cup z\in\Feas.
\label{eq:extendability}
\end{equation}
Different branches can have different witnesses $z$. Their existence does not imply that the selected proposals form a single feasible assignment. A stronger conditional contract records an assumption $A_i$ on the external context and a local guarantee $G_i$. The assumption is an obligation to check, not an observation, a commitment by another agent, or an authority grant.

A handoff may explicitly return $A_i$, or a merger may recover the relevant condition from the original request. Missing an optional JSON field is not a semantic failure when complete joint checking remains available. A failure occurs when a method relies on an unfulfilled premise or loses a condition required by its declared interface.

\subsection{Conditional ordinal quality}
A preference statement has a trigger $w$, a ranked variable $x$, and ordered groups of permitted values. Values in one group are tied. The trigger does not depend on the ranked variable itself. In a fixed context for the other variables, the statement can establish a strict single-variable improvement from feasible $y$ to feasible $y'$. The relation need not be an additive utility or a total order over all assignments.

For the implemented finite profile, construct a directed graph on $\Feas$. An edge $y\rightarrow y'$ requires a feasible single-variable change: every currently active statement ranking that variable must rank the new value no worse, and at least one must rank it strictly better. Statements targeting a different variable do not create an edge for that change. Define
\begin{equation}
Q=\{y\in\Feas:\ \nexists y'\in\Feas\text{ with }y\rightarrow y'\}.
\label{eq:quality}
\end{equation}
This is the set without a permitted strict single-variable improvement under the declared finite relation. We do not infer cardinal weights or a complete human ranking. Opposing active rankings can leave alternatives incomparable under the all-statements rule; this profile does not diagnose their normative consistency. Cyclic improvement relations are diagnosed separately, and an empty $Q$ is not silently repaired by inventing a utility. The main finite tasks use acyclic improvement relations with a nonempty $Q$.

For example, packaging can be ranked as changed-before-original under on-time delivery, but original-before-changed under delayed delivery. A local choice made under the first context can remain hard-feasible after the delivery branch changes and still fail the second ranking. Quality is therefore evaluated against the final context, not the context a branch originally assumed.

\begin{table}[t]
\caption{Semantic distinctions preserved by the study.}
\label{tab:semantics}
\footnotesize
\begin{tabularx}{\linewidth}{@{}p{.29\linewidth}YY@{}}
\toprule
Notion & Evidence & Does not imply \\
\midrule
Local satisfaction & Local conditions hold & Cross-branch validity \\
Extendability & At least one feasible completion & Validity with the actual other proposals \\
Conditional guarantee & Contract holds under an assumption & The assumption is actually true \\
Hard completion & Complete assignment in $\Feas$ & Conditional preference attainment \\
Quality attainment & Hard completion in fixed $Q$ & Satisfaction of an unexpressed user preference \\
\bottomrule
\end{tabularx}
\end{table}

%% file: sections/04-interface-failures.tex
\section{What an Interface Can Lose}
\label{sec:interface}
\subsection{Projection is not joint certification}
The delay/packaging example provides a minimal witness, not a general communication lower bound. Let $F_0=\{0,1\}^2$ and $F_1=F_0\setminus\{(1,1)\}$. Their one-variable projections are equal:
\begin{equation}
\pi_d(F_0)=\pi_d(F_1),\qquad\pi_p(F_0)=\pi_p(F_1).
\end{equation}
A receiver given only these projections cannot distinguish whether $(1,1)$ is allowed. It can nevertheless choose $(0,0)$ safely in both worlds. Thus indistinguishability does not prove that every policy violates a constraint, nor that a safe policy completes an arbitrary task at acceptable quality. If the receiver can reread $R$, the full relation is recoverable; the comparison concerns reading and reasoning cost rather than an unavoidable loss of information.

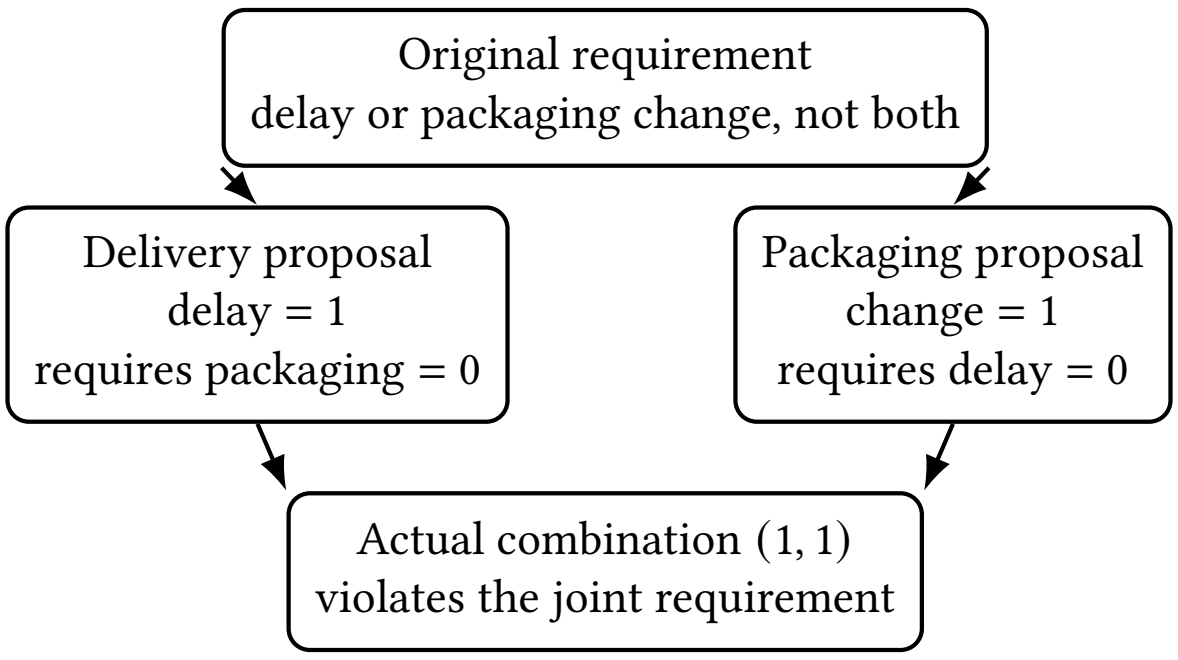
\begin{figure}[t]
\centering
\begin{tikzpicture}[>=Latex,box/.style={draw,rounded corners,align=center,font=\small,inner sep=5pt},every path/.style={thick}]
\node[box] (r) at (0,2.4) {Original requirement\\delay or packaging change, not both};
\node[box] (a) at (-2.3,.9) {Delivery proposal\\delay $=1$\\requires packaging $=0$};
\node[box] (b) at (2.3,.9) {Packaging proposal\\change $=1$\\requires delay $=0$};
\node[box] (m) at (0,-.8) {Actual combination $(1,1)$\\violates the joint requirement};
\draw[->] (r.south west) -- (a.north);
\draw[->] (r.south east) -- (b.north);
\draw[->] (a.south) -- (m.north west);
\draw[->] (b.south) -- (m.north east);
\end{tikzpicture}
\caption{Both local proposals admit a feasible completion. Their selected combination does not. Arrows depict logical information flow, not a product architecture or measured model behavior.}
\Description{An original mutually exclusive delay and packaging requirement branches into two proposals. The delivery proposal selects a delay assuming unchanged packaging. The packaging proposal selects a change assuming on-time delivery. Their actual merged tuple violates the joint requirement.}
\label{fig:example}
\end{figure}

\subsection{Triggers, scope, and higher-order relations}
A qualification can be lost without deleting the entire statement. A trigger may be omitted, an entity reference can be rebound, an unresolved condition can be treated as true, or a temporary exception can acquire a broader scope. The failure is identified at the requirement rather than simply at an agent name. Each finding links the original source, relevant variables, proposal assumptions, actual input to the merger, combined assignment, and repair outcome.

Pairwise validation has a separate limitation. Suppose three changes are individually permissible, and at most two may occur together. Every two-change subset is valid, but the three-change tuple is not. A graph containing only pairwise exclusion edges cannot express this restriction without additional state or a higher-order factor. This does not establish that every graph method is incomplete: a typed graph can retain a factor whose scope contains three variables, and a general CSP can represent it directly.

Already-valid interacting bundles are essential controls. A method that treats every cross-branch relation as a conflict can needlessly repair a valid plan, lose an expressed preference, or use extra budget. Therefore the diagnosis reports both missed violations and false conflict reports. Deliberately selected failure witnesses demonstrate possibility, not the frequency of failure in naturally sampled workflows.

%% file: sections/04b-finite-summary.tex
\section{The Finite Reference in Brief}
\label{sec:finite}
Before any model call, we built an exactly scored finite reference. It is a deterministic development study, not a model experiment; Appendices~\ref{sec:method}--\ref{sec:results} give the method, its verification obligations, the design and the full results, and Appendix~\ref{app:reproduction} the reproduction details.

\paragraph{What was run.} Three fictional domains instantiate six structural lineages with two variants each, giving 36 authored request roots. Nine recorded configurations, which represent seven computational behavior groups, were run under two budgets: 648 main assignments plus 36 on four typed diagnostics, all 684 independently reconstructed. The diagnostic arms are concatenation, local-only checks and pairwise-only checks. The strong arms are complete-request checking with repair, joint CSP search, assumption audit with general repair, exact minimum-change repair, and conditional preservation with a capability-matched preference-search control. Every arm receives the same exact specification, candidate domains, initial tuple and allowed edits.

\paragraph{What it establishes.}
\begin{itemize}
\item \emph{Coverage of the actual joint tuple decides hard conformance.} Concatenation and local-only checking delivered 12 hard violations on 36 roots, and pairwise-only checking delivered three; every global configuration reached hard completion on all 36 (Table~\ref{tab:outcomes} in Appendix~\ref{sec:results}). An interface is therefore only informative against a complete-request control with the same information and search opportunities. This is the role of the single context in the model study.
\item \emph{Repair objectives are not interchangeable.} First-feasible search reached $Q$ on 30 of 36 roots and exact minimum-change repair on 27. Non-dominated search reached $Q$ on all 36 but changed 15 of the 24 initially feasible tuples; a lexicographic minimal-edit-within-$Q$ repair also reached $Q$ on all 36 while changing 24 variables instead of 72. An objective difference must not be read as an interface effect.
\item \emph{The scoring is checkable.} A structurally separate Python implementation rebuilt every endpoint and charged operation, and all 40 directed mutations were rejected by semantic validation after rehashing.
\end{itemize}

\paragraph{What it fixes for the model study.} Outcomes are scored exactly against a finite specification, without an LLM judge. Every assigned task stays in the denominator, and rejection, budget exhaustion or a merely valid draft is not a completion. Cost is counted for the whole workflow, including failed attempts and repair.

\paragraph{What it does not show.} The methods share the exact authored specification, so the finite layer measures neither natural-language extraction, nor model collaboration, nor inference cost; both budgets were nonbinding, and its outcome frequencies describe this bank only. Those questions are what the model layers in Sections~\ref{sec:models}--\ref{sec:v8} address.

%% file: sections/09-model-protocol.tex
\section{Protocol for Language-Model Evaluation}
\label{sec:models}
The finite results (Section~\ref{sec:finite}) and the following protocol have different evidential status. The protocol was frozen before any confirmatory call; its results are reported in Section~\ref{sec:confirmatory}. The protocol specifies how to test whether condition preservation has an operational benefit once the request must be interpreted and messages consume actual inference resources. The confirmatory layer and the later layers run under this protocol are reported in Sections~\ref{sec:confirmatory}--\ref{sec:v9}.

\paragraph{Terms and models.}
A \emph{base root} is one authored request structure, instantiated at several nominal request lengths (1k--16k tokens); a \emph{root set} is a bank of 36 base roots (six lineages $\times$ three domains $\times$ two variants). The original held-out roots are used in v3--v5; v6 and v7 use two further, independently generated root sets (the \emph{fresh roots}). Study~A denotes the 1k and 8k levels and Study~B the longer levels (16k in v3; 4k and 16k in v5). Parallel cells are coded by three letters: F/B for full or brief visibility, U/S for summary or structured handoff, and R/H for a merger that rereads the request or sees only the handoffs (for example, FSR is full visibility, structured handoff, reread). The \emph{single context} is the one-call full-request control, and CHK is the checklist arm (Section~\ref{sec:v5}). The primary endpoint, \emph{joint hard conformance}, is the share of assigned workflows whose final assignment satisfies every hard requirement; differences are in percentage points (``points''), and every assigned workflow counts under intention to treat (ITT). The \emph{quality--cost frontier} plots joint conformance against mean whole-workflow tokens; an arm is \emph{dominated} if another arm is both more conformant and cheaper. Hypotheses are matched-pair contrasts: H1 full $-$ brief visibility, H2 reread $-$ handoff-only, H3 structured $-$ summary (H3$'$ against genuine summaries), H4 the length slope, and HM checklist $-$ single context; H1c and H2c are single-pair versions used where not all cells were run. Qwen3-8B~\cite{RQwen3} and Llama-3.1-8B-Instruct~\cite{RLlama3} (``Qwen3'' and ``Llama'' in tables) ran locally as 4-bit MLX checkpoints, Qwen3 with thinking disabled; Qwen3.6-35B-A3B ran locally with thinking off; all local runs used temperature 0 and seed 0. GPT-5.6-luna (reasoning effort high) ran through the Codex CLI, which exposes no temperature or seed control.

\subsection{Preregistered handoff-boundary design}
The model study is a diagnostic factorial rather than a contest between named methods. Each parallel workflow crosses three interface factors: whether branch subagents see the full request or only an orchestrator-written brief; whether a handoff is a free-text summary, a structured record, or a typed graph (the typed graph was used only in the development pilot; the confirmatory cut-2 cells use summary and structured handoffs); and whether the merger rereads the original request or receives only the variables and handoffs. A single-context full-request control completes 13 cells. A request-length gradient inserts declared non-binding distractors, including out-of-scope near-miss conditions, to nominal lengths of 1k, 2k, 4k, 8k, and 16k tokens while keeping every source sentence verbatim and in order, so the exact gold semantics are unchanged. Confirmatory banks use six structural lineages and three business domains that do not occur in development. Two open model families with pinned checkpoints form the confirmatory set; a larger local model and a small frontier subset are exploratory. Final assignments are extracted by one shared non-gold parser and scored by an independent finite scorer; joint hard conformance is primary, and quality attainment, cross-branch rule violations, condition retention in handoffs, and whole-workflow tokens are secondary. Hypotheses, sample sizes, budgets, and the freeze procedure are fixed before any confirmatory call.

The report format is fixed as well. A documented amendment written before the confirmatory freeze, and independent of pilot outcomes except the preregistered throughput cut, specifies the figures and tables in Table~\ref{tab:prespecified}. They are generated directly from the frozen scorer's reports; nothing is rescored or filtered for presentation. Reporting change: in all layers we print each effect as its mean $\pm$ the sample SD of the per-cluster values that the frozen analysis averages (base roots, or lineages and root families where an analysis clusters on them), not the preregistered 95\% bootstrap intervals, which remain in the frozen outputs together with every $p$ value and decision.

\begin{table}[t]
\caption{Pre-specified confirmatory figures and tables (amendment 01). F4 and F5 are descriptive and outside the Holm family.}
\label{tab:prespecified}
\footnotesize
\begin{tabularx}{\linewidth}{@{}lYY@{}}
\toprule
ID & Content & Purpose \\
\midrule
F1 & H1--H3 differences in joint conformance with 95\% cluster-bootstrap intervals, per family (printed here as mean $\pm$ SD) & Primary inference \\
F2 & Joint conformance against nominal length (log scale) for the gradient cells & H4 length slope and interaction \\
F3 & Mean whole-workflow tokens against joint conformance per family and length; Pareto cells marked & Quality--cost frontier \\
F4 & Cross-branch hard-rule satisfaction when the source sentence was or was not retained verbatim in a handoff, by lineage & Retention vs.\ satisfaction (descriptive; not a stage attribution) \\
F5 & Decomposition of every assigned root: conformant, violating, parse failure, workflow failure, not run & Denominator accounting \\
\bottomrule
\end{tabularx}
\end{table}

\subsection{Separate interface effects from extraction effects}
The fixed-bundle track first generates and freezes local proposals, retaining the preparation calls and their cost separately. Eligibility is determined before merger outcomes are observed. Each merger receives the identical bundle, original request access, candidate space, and whole-workflow budget. The track includes qualified bundles that already compose correctly, not only selected failures. It measures checking and repair of fixed inputs, rather than deployment cost for independently generated plans.

The end-to-end track lets each method interpret the same request and generate its own proposals. Every allocated request remains in its denominator. Invalid local proposals, parse failures, incomplete responses, timeouts, and exhausted budgets remain outcomes. Local correctness is treatment-dependent in this track: conditioning the primary ranking on it would select different samples for different methods. A conditional failure analysis is secondary to all-assignment completion and quality attainment.

An earlier collector prepared five prompt-based workflows; it was superseded by the 13-cell factorial above, and only the factorial was run. In every parallel cell, workers actually generate messages before the merger receives them, and an explanation field is not taken as evidence that the final tuple is correct.

The fixed-bundle track, a shared online parser feeding joint CSP or minimum-repair solvers, and reconstructions of published systems were specified but \emph{not run}. The confirmatory comparison is therefore limited to prompt-level interface factors: it measures where conformance differs between interfaces, but it cannot causally attribute a loss to the delegation stage or to the merge stage. In the confirmatory layer (v3), the preregistered larger-model tier, the frontier subset, the TravelPlanner variant track, and the exploratory hypotheses H5--H6 were also not run; the first three and H5 were later run in the separately frozen v5 layer (Section~\ref{sec:v5}).

\subsection{Protect labels and count the complete workflow}
The model-visible task view contains only the request, role variables, obligations, and, in the fixed-bundle track, the frozen proposals. Machine-readable gold hard/preference specifications, structural labels, and offline feasible/quality sets are withheld; conditions and rankings expressed in the original request remain visible. The collector records unscored assignments; model outcomes require a separately qualified evaluator. A hidden gold violation or optimal alternative is never supplied as online repair feedback.

Two separately identified model families were evaluated, with exact deployed revision, tokenizer, serving implementation, sampling parameters, and stopping rules frozen before test execution. Neither a user-supplied model name nor a server response echoing that name proves the weights' identity. Each run therefore required a deployment record tied to the already-loaded endpoint, checked by an identity gate. A missing identity binding or real usage record prevents a scored completion; it is not replaced by a character-count estimate.

Charge the request interpretation, all worker inputs and outputs, summaries, conditions, each receiver's input, rereading, checking, repair, failed attempts, and final output. Logical input tokens and verified cache/billing adjustments are recorded separately. Actual tokens are analyzed within a tokenizer/model family, not interpreted as common computational work across families. Communication bytes and message hops are reported separately rather than added to token counts in an arbitrary scalar score. Sequential service on one device does not demonstrate parallel inference speedup.

The collector defaults to offline qualification and requires an explicit execution flag. It does not start, load, stop, or reconfigure a model service. Each attempt has a new evidence root with frozen source, configuration, task views, prompts, raw responses, failures, and usage. No automatic retry chooses a better answer or conceals a failed call. A changed implementation or deployment is a new run, not an overwrite of the first one.

\subsection{Sampling, transfer, and confirmation}
The 36 development roots are not a held-out test set. Confirmation requires new independently generated relation structures, split by their highest shared lineage before development choices are frozen. Entity renaming, paraphrases, and repeated seeds remain nested repetitions. Sample size must follow a prospectively specified practically important paired difference and precision, informed by a separate pilot rather than by the desired claim or available convenient count.

Main comparisons include complete-request rereading and the strongest applicable capability-matched solver, with paired all-assignment endpoints. Model families are reported separately; uncertainty is clustered at the highest independently sampled structural lineage. A task-specific author review confirms that the visible text expresses the intended requirements, scopes, and tied alternatives. This is semantic qualification, not a participant study or proof of real user satisfaction.

External tasks form a distinct track. Native tasks and author-added conditional variants have separate provenance and denominators. A license-qualified upstream utility is not an executed benchmark. When a repository does not expose a runnable implementation, a reconstruction must be labeled and checked against its published capabilities rather than called a native reproduction. No native TravelPlanner score is reported; the adapted TravelPlanner track (Section~\ref{sec:v5}) is reported separately from the authored banks.

%% file: sections/09b-confirmatory-results.tex
\section{Confirmatory Model Results}
\label{sec:confirmatory}
\subsection{Protocol history, instrument checks, and data}
The confirmatory study ran under preregistration~v3, a pilot-informed instrument fix to preregistration~v2. In the first development pilot, mergers in summary-handoff cells returned scalars such as \texttt{\{"assignment": 1\}}, which the frozen parser rejected. Version~3 appended one identical final-format instruction to the final call of every cell and prespecified a lenient-parser rule that accepts a bare assignment object. Hypotheses, cells, banks, models, budgets, and scoring semantics were unchanged, and v2 is archived unmodified. A second development pilot verified the instrument without gold data (pooled final-format failure 0\%) and selected the preregistered throughput cut (cut~2: Study~A with seven cells at 1k and 8k, Study~B with three cells at 16k; 4k dropped). That pilot also showed truncation in two full-visibility structured cells (3 of 12 roots each); the instrument criterion did not cover truncation, by design.

Each family ran all 36 structurally held-out roots: 612 workflows per family, 2,357 model calls for Qwen3-8B and 2,211 for Llama-3.1-8B, each run preceded by a 12-call identity gate. There was one attempt per family and no retries, and cost reconstruction matched for every root. Final-format failures were at most 2 of 108 roots in any cell. Truncations were at most 5 of 108 per cell for Qwen3; for Llama they reached 15--22\% in the three full-visibility parallel cells and 4--6\% in the brief cells. Llama also had seven orchestrator-brief parse failures. Under the preregistered intention-to-treat (ITT) rule all of these count as non-conformant (Table~\ref{tab:conf-f5}).

\input{generated/confirmatory-v3/results-r2}

\subsection{Preregistered contrasts}
Table~\ref{tab:conf-cells} reports every cell. Table~\ref{tab:conf-contrasts} reports the primary pooled decisions; its by-family rows are the preregistered sensitivity analysis~(iii), not separate confirmatory decisions. The primary estimand uses matched cell pairs that differ only in the tested factor (Section~\ref{sec:departures}).
\begin{itemize}
\item \emph{H3 (form).} Supported: structured handoffs beat summaries by $+17.0 \pm \SDvThreeHThree$ points, Holm $p<0.001$.
\item \emph{H2 (reread).} Not supported: $+4.5 \pm \SDvThreeHTwo$ points.
\item \emph{H1 (visibility).} Significant in the direction \emph{opposite} to the preregistered one: brief-only subagents conformed 9.7 points better than full-request subagents ($\Delta = -9.7 \pm \SDvThreeHOne$), Holm $p=0.002$.
\item \emph{H4 (length).} Not supported (Table~\ref{tab:conf-h4}): no pooled slope was negative, the brief/summary/handoff-only cell rose with length (slope $+0.12$ per doubling), and the interaction was not distinguishable from zero. Individual family--cell series did dip, for example Llama's full/structured/reread cell at 8k.
\end{itemize}

\subsection{Sensitivity analyses}
We examined both the frozen scorer's pooled contrasts and the matched pairs before writing any decision. Table~\ref{tab:sens-decomp} shows the exact relation between them. Table~\ref{tab:sens-pooled} reports the preregistered sensitivity analyses: GEE~(i), the lineage bootstrap~(ii), and the strict parser~(iv). It also reports post hoc truncation bounds. Table~\ref{tab:sens-family} gives the by-family analysis~(iii).
\begin{itemize}
\item \emph{H3} remains positive under GEE (OR 2.63, Holm $p<0.001$), under the strict parser (+17.4), and under both truncation bounds (+16.3 to +18.8). With only six lineage clusters it is no longer significant ($+17.0 \pm \SDvThreeLinHThree$ across lineages, Holm $p=0.063$).
\item \emph{H1} is robust for Qwen3 under every preregistered analysis within the cut-2 matched pairs ($-8.3$ to $-9.1$); it weakens when the merger-level comparison is completed post hoc from the v4 merger replays ($-3.1 \pm \SDvFourPhQwen$; Table~\ref{tab:posthoc}). Pooled, it is \emph{not} robust to truncation: counting truncated roots as conformant gives $-0.7 \pm \SDvThreeTruncHOne$, and Llama's estimate becomes $+6.9$. Llama's H1 is therefore confounded by truncation, which is itself caused by the visibility treatment. The post hoc per-length split puts the H1 effect mainly at 8k ($-13.9$ for both families, versus $-4.2$ and $-6.9$ at 1k).
\item \emph{H2} reverses under the preregistered strict parser: pooled $-6.2 \pm \SDvThreeStrictHTwo$, Holm $p=0.080$; Llama $-21.5$. Llama's strict pass rates collapse at 8k, for example to 8\% in the single-context cell (Table~\ref{tab:sens-strict}).
\end{itemize}
H2 is therefore not supported under any analysis. Table~\ref{tab:a2} gives the descriptive A2 tables (violations by rule type, quote retention versus co-mention, handoff parse status).
\input{generated/posthoc-round2/tab-a2}

\input{generated/confirmatory-v3-sensitivity/sensitivity}

\subsection{Manipulation check and descriptive outcomes}
A post hoc manipulation check (Table~\ref{tab:sens-manip}) found that every Qwen3 worker in a summary cell returned a bare JSON assignment, with a median of 10 completion tokens, instead of a summary. Llama produced real summaries (median 127 tokens). For Qwen3, H3 therefore compares structured handoffs with an essentially empty handoff, and its pooled H3 estimate should be read in that light; Llama alone gives $+6.2 \pm \SDvThreeLlamaHThree$.

The single-context control lay on the quality--cost frontier at every family and length. For Llama it was the only frontier cell, at 75--86\% conformance. The parallel cells used 1.1 to 5.6 times its tokens. We regard this as a core negative result for the confirmatory bank: in v3, parallel delegation brought no conformance gain. Later layers qualify this: with the larger model and on the fresh roots, the best parallel cell was more conformant than the single context, at higher cost (Sections~\ref{sec:v5} and~\ref{sec:v8}). Latency benefits of parallel execution were not measured (requests were served sequentially).  This is consistent with the argument that a single agent can often replace a multi-agent system~\cite{RLi26}.

Quote retention of cross-branch rules in handoffs reached about 0.84 in full-visibility cells and at most 0.24 in brief cells, yet brief cells conformed as well or better. These retention--satisfaction associations (F4) are descriptive and do not attribute a loss to the delegation or the merge stage. Conformance by lineage is in Table~\ref{tab:sens-lineage}: the cross-entity-match lineage floors for Qwen3 even in the single-context cell. All post hoc tabulations are labeled as such.

\subsection{Pre-specified figures}
Figure~\ref{fig:conf-f2} shows the length gradient. The output of the pre-specified figure script follows; its F1 table uses the frozen scorer's pooled contrasts, which are confounded under cut~2 (Table~\ref{tab:sens-decomp}).
{\pgfplotsset{every axis/.append style={scale=0.62}}%
\input{generated/confirmatory-v3/f1-f5-prespecified}}

\subsection{Departures from the plan}
\label{sec:departures}
\begin{itemize}
\item \emph{Estimand under cut~2.} The cut rule states that matched pairs remain after two cells are dropped. In fact each hypothesis retains two pairs, not three. The frozen scorer's contrasts pool unequal cell sets and equal $\tfrac{2}{3}$ of the matched estimate plus $\tfrac{1}{3}$ of an off-diagonal contrast. Both estimates were examined; decisions use the matched pairs. The analysis scripts were written after collection, and their SHA-256 digests are recorded in the run log.
\item \emph{Truncation.} Truncation was visible in the second pilot but excluded from the instrument criterion by design. Its effect on H1 is bounded in Table~\ref{tab:sens-pooled}.
\item \emph{Summary manipulation.} The Qwen3 summary workers did not produce summaries; this was detected post hoc.
\item \emph{Not run in v3.} The larger-model tier, the frontier subset, the TravelPlanner variant track, H5--H6, the fixed-bundle track, and the solver integrations were not run. The larger-model tier, the frontier subset, the TravelPlanner track and H5 were later run in the separately frozen v5 layer (Section~\ref{sec:v5}); H6, the fixed-bundle track and the solver integrations were not.
\item \emph{H4.} H4 uses three lengths because cut~2 removed 4k.
\item \emph{v9.} The departures of the v9 layer (two resumed runs and a delayed local start) are listed in Section~\ref{sec:v9-departures}.
\end{itemize}

%% file: generated/confirmatory-v3/results-r2.tex
\begin{table}[t]
\caption{Confirmatory joint hard conformance on the 36 structurally held-out roots (cut-2 design; 36 roots per cell and length), mean whole-workflow tokens per root, and the share of roots ending in an output-length truncation. ``--'' marks cells not run under cut 2. Marks (\best{best}, \second{second best}; ties share): per family and column; higher conformance, fewer tokens and fewer truncations are better.}
\label{tab:conf-cells}
\footnotesize
\begin{tabularx}{\linewidth}{@{}llYYYrrr@{}}
\toprule
Family & Cell (visibility / handoff / merger) & 1k & 8k & 16k & Tokens 1k & Tokens 8k & Trunc. \\
\midrule
Qwen3 & Single context & 64 & \second{75} & \best{72} & \best{1.2k} & \best{7.4k} & \best{0\%} \\
Qwen3 & full / structured / reread & 61 & 69 & \second{67} & 6.8k & 31.0k & 5\% \\
Qwen3 & full / structured / handoff-only & \best{75} & 58 & -- & 6.0k & 23.5k & \second{4\%} \\
Qwen3 & full / summary / handoff-only & 25 & 28 & -- & 4.0k & 22.4k & \best{0\%} \\
Qwen3 & brief / structured / reread & \second{67} & \best{78} & -- & 4.8k & 17.1k & \best{0\%} \\
Qwen3 & brief / summary / reread & 50 & 64 & -- & 3.6k & 15.9k & \best{0\%} \\
Qwen3 & brief / summary / handoff-only & 28 & 47 & 42 & \second{2.7k} & \second{8.9k} & \best{0\%} \\
\midrule
Llama & Single context & \best{81} & \best{86} & \best{75} & \best{1.4k} & \best{8.7k} & \best{0\%} \\
Llama & full / structured / reread & 61 & 39 & 64 & 7.9k & 33.0k & 20\% \\
Llama & full / structured / handoff-only & 64 & 53 & -- & 6.9k & 27.7k & 15\% \\
Llama & full / summary / handoff-only & 47 & 47 & -- & 6.3k & 24.8k & 22\% \\
Llama & brief / structured / reread & \second{67} & \second{61} & -- & 5.5k & 18.8k & 6\% \\
Llama & brief / summary / reread & 64 & \second{61} & -- & 4.9k & 18.6k & 6\% \\
Llama & brief / summary / handoff-only & 56 & 53 & \second{67} & \second{3.9k} & \second{10.8k} & \second{4\%} \\

\bottomrule
\end{tabularx}
\end{table}
\begin{table}[t]
\caption{Preregistered contrasts in joint conformance (percentage points) over matched cell pairs that differ only in the tested factor (two pairs per hypothesis under cut 2), both Study-A lengths; $\Delta$ $\pm$ SD of the 36 per-base-root differences (the cluster bootstrap over base roots, $B=10{,}000$, gives $p$); Holm correction over H1--H3 within each block. Only the pooled block carries the confirmatory decisions; by-family rows are the preregistered sensitivity analysis~(iii).}
\label{tab:conf-contrasts}
\footnotesize
\begin{tabularx}{\linewidth}{@{}llrrrY@{}}
\toprule
Scope & Hypothesis & $\Delta$ & $\pm$ SD & Holm $p$ & Decision \\
\midrule
Pooled (primary) & H1 full vs.\ brief visibility & -9.7 & $\pm$ 17.5 & 0.002 & contrary (significant, opposite direction) \\
Pooled (primary) & H2 merger rereads vs.\ handoff only & +4.5 & $\pm$ 17.5 & 0.127 & not supported (inconclusive) \\
Pooled (primary) & H3 structured vs.\ summary & +17.0 & $\pm$ 23.9 & $<$0.001 & supported \\
\midrule
Qwen3 & H1 full vs.\ brief visibility & -9.0 & $\pm$ 20.8 & 0.019 & sensitivity (iii), no decision \\
Qwen3 & H2 merger rereads vs.\ handoff only & +9.0 & $\pm$ 26.2 & 0.039 & sensitivity (iii), no decision \\
Qwen3 & H3 structured vs.\ summary & +27.8 & $\pm$ 30.9 & $<$0.001 & sensitivity (iii), no decision \\
\midrule
Llama & H1 full vs.\ brief visibility & -10.4 & $\pm$ 33.5 & 0.221 & sensitivity (iii), no decision \\
Llama & H2 merger rereads vs.\ handoff only & +0.0 & $\pm$ 20.7 & 1.000 & sensitivity (iii), no decision \\
Llama & H3 structured vs.\ summary & +6.2 & $\pm$ 33.5 & 0.572 & sensitivity (iii), no decision \\

\bottomrule
\end{tabularx}
\end{table}
\begin{table}[t]
\caption{H4: logistic slope of joint conformance per doubling of nominal request length (1k, 8k, 16k; both families pooled). A slope is not a mean of per-root values, so no SD is printed; its cluster-bootstrap interval ($B=2{,}000$) is kept in the frozen output. A negative slope means conformance falls with length.}
\label{tab:conf-h4}
\footnotesize
\begin{tabular}{@{}lr@{}}
\toprule
Cell & Slope \\
\midrule
Single context & +0.049 \\
full / structured / reread & +0.011 \\
brief / summary / handoff-only & +0.123 \\
Interaction (third minus second) & +0.112 \\
\bottomrule
\end{tabular}
\end{table}
\begin{table}[t]
\caption{Pre-specified secondary outcome F5: decomposition of every assigned root per family and cell (all lengths). Other workflow failures are orchestrator-brief parse failures.}
\label{tab:conf-f5}
\footnotesize
\begin{tabularx}{\linewidth}{@{}llrrrrr@{}}
\toprule
Family & Cell & Conformant & Hard violation & Format failure & Truncation & Other \\
\midrule
Qwen3 & Single context & 76 & 32 & 0 & 0 & 0 \\
Qwen3 & full / structured / reread & 71 & 32 & 0 & 5 & 0 \\
Qwen3 & full / structured / handoff-only & 48 & 21 & 0 & 3 & 0 \\
Qwen3 & full / summary / handoff-only & 19 & 53 & 0 & 0 & 0 \\
Qwen3 & brief / structured / reread & 52 & 20 & 0 & 0 & 0 \\
Qwen3 & brief / summary / reread & 41 & 31 & 0 & 0 & 0 \\
Qwen3 & brief / summary / handoff-only & 42 & 66 & 0 & 0 & 0 \\
\midrule
Llama & Single context & 87 & 21 & 0 & 0 & 0 \\
Llama & full / structured / reread & 59 & 26 & 1 & 22 & 0 \\
Llama & full / structured / handoff-only & 42 & 19 & 0 & 11 & 0 \\
Llama & full / summary / handoff-only & 34 & 22 & 0 & 16 & 0 \\
Llama & brief / structured / reread & 46 & 19 & 1 & 4 & 2 \\
Llama & brief / summary / reread & 45 & 20 & 1 & 4 & 2 \\
Llama & brief / summary / handoff-only & 63 & 36 & 2 & 4 & 3 \\

\bottomrule
\end{tabularx}
\end{table}
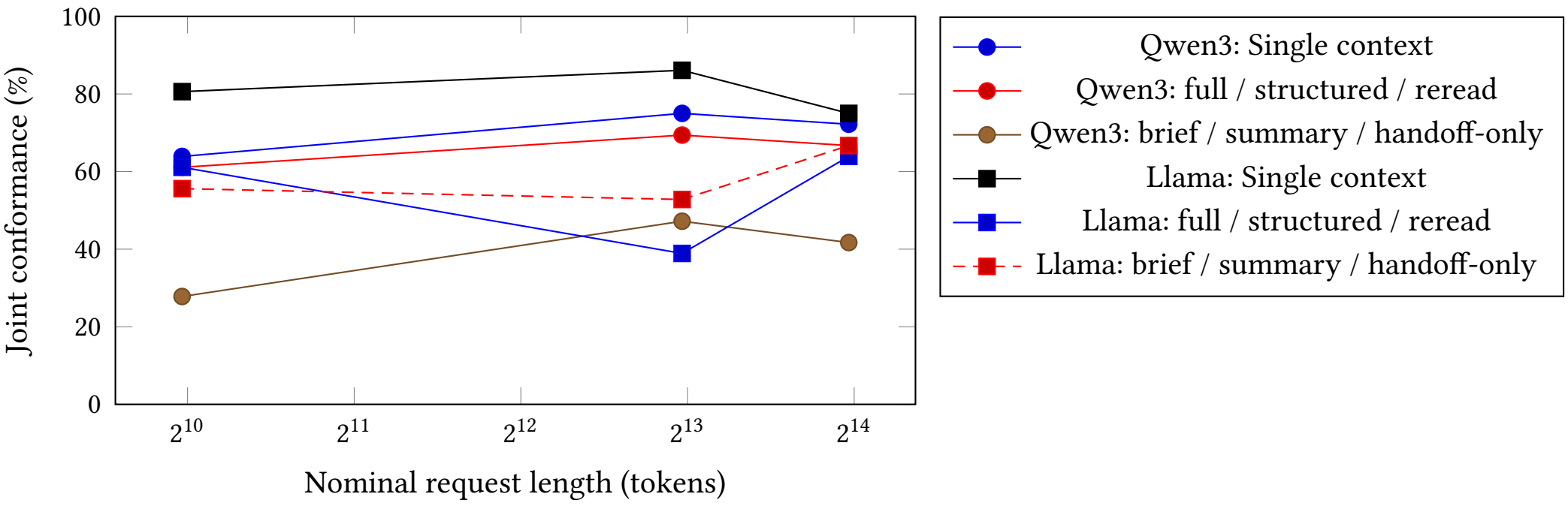
\begin{figure}[t]\centering\begin{tikzpicture}\begin{semilogxaxis}[log basis x=2,width=.62\linewidth,height=5cm,xlabel={Nominal request length (tokens)},ylabel={Joint conformance (\%)},ymin=0,ymax=100,legend style={font=\footnotesize,at={(1.03,1)},anchor=north west}]
\addplot+[mark=*] coordinates {(1000,63.9) (8000,75.0) (16000,72.2)};\addlegendentry{Qwen3: Single context}
\addplot+[mark=*] coordinates {(1000,61.1) (8000,69.4) (16000,66.7)};\addlegendentry{Qwen3: full / structured / reread}
\addplot+[mark=*] coordinates {(1000,27.8) (8000,47.2) (16000,41.7)};\addlegendentry{Qwen3: brief / summary / handoff-only}
\addplot+[mark=square*] coordinates {(1000,80.6) (8000,86.1) (16000,75.0)};\addlegendentry{Llama: Single context}
\addplot+[mark=square*] coordinates {(1000,61.1) (8000,38.9) (16000,63.9)};\addlegendentry{Llama: full / structured / reread}
\addplot+[mark=square*] coordinates {(1000,55.6) (8000,52.8) (16000,66.7)};\addlegendentry{Llama: brief / summary / handoff-only}
\end{semilogxaxis}\end{tikzpicture}
\caption{Pre-specified F2 for the three gradient cells at 1k, 8k (Study A) and 16k (Study B); 4k was dropped by the preregistered cut.}\label{fig:conf-f2}\end{figure}

%% file: generated/posthoc-round2/tab-a2.tex
\begin{table}[t]
\caption{Descriptive A2 tables (v3 confirmatory, all lengths; not interpreted). Left: cross-branch hard-rule violations by rule type. Right: per cell, the share of received hard requirements quoted verbatim vs.\ merely co-mentioned in the handoff, and the handoff parse status (share \texttt{ok} and share \texttt{shape\_mismatch}; the remainder is \texttt{incomplete}, \texttt{extra\_variable}, \texttt{unknown\_variable}, \texttt{out\_of\_domain}, or \texttt{no\_json}). Every Qwen3 summary handoff parsed as \texttt{incomplete}, consistent with the bare-assignment finding. Cell codes: F/B = full/brief visibility, S/U = structured/summary handoff, R/H = reread/handoff-only merger. Marks (\best{best}, \second{second best}; ties share): right table, per family and column; higher quote, co-mention and parse-ok shares and fewer shape mismatches are better.}
\label{tab:a2}
\footnotesize
\begin{tabular}{@{}lrr@{}}
\toprule
Rule type & Qwen3 & Llama \\
\midrule
chained\_condition & 27 & 15 \\
cross\_entity\_match & 97 & 49 \\
disjunctive\_cover & 66 & 71 \\
graded\_budget & 28 & 26 \\
nested\_exception & 52 & 12 \\
\bottomrule
\end{tabular}\hfill
\begin{tabular}{@{}llrrrr@{}}
\toprule
Family & Cell & Quote & Co-mention & Parse ok & Shape mism. \\
\midrule
Qwen3 & BSR & 18.3 & \second{87.5} & \best{100.0} & \best{0.0} \\
Qwen3 & BUH & 0.0 & 0.0 & 0.0 & \best{0.0} \\
Qwen3 & BUR & 0.0 & 0.0 & 0.0 & \best{0.0} \\
Qwen3 & FSH & \second{75.9} & \best{100.0} & \second{84.7} & \best{0.0} \\
Qwen3 & FSR & \best{80.1} & \best{100.0} & 82.7 & \second{0.3} \\
Qwen3 & FUH & 0.0 & 38.3 & 0.0 & \best{0.0} \\
Llama & BSR & 3.6 & 91.1 & 78.8 & \second{14.6} \\
Llama & BUH & 11.8 & 83.5 & 95.7 & \best{0.0} \\
Llama & BUR & 17.9 & 88.4 & \best{97.5} & \best{0.0} \\
Llama & FSH & \second{31.9} & \best{100.0} & 1.0 & 49.5 \\
Llama & FSR & 27.0 & \second{96.0} & 1.7 & 55.8 \\
Llama & FUH & \best{50.0} & \best{100.0} & \second{96.1} & \best{0.0} \\
\bottomrule
\end{tabular}
\end{table}

%% file: generated/confirmatory-v3-sensitivity/sensitivity.tex
\begin{table}[t]
\caption{Sensitivity of the pooled matched-pair contrasts (percentage points; Holm over H1--H3 within each row block). Rows marked (prereg) are preregistered sensitivity analyses; rows marked (post hoc) were added after data collection. The GEE row reports odds ratios. $\pm$ SD: sample SD of the per-cluster differences (36 base roots; 6 lineages in the lineage row). ``--'': no SD, because the estimate is not a mean of cluster values (the failure-excluded bound keeps unequal numbers of pairs per root; the GEE odds ratio is a model estimate).}
\label{tab:sens-pooled}
\footnotesize
\begin{tabularx}{\linewidth}{@{}Yrrrrrr@{}}
\toprule
Analysis & H1 $\Delta$ & $\pm$ SD & H2 $\Delta$ & $\pm$ SD & H3 $\Delta$ & $\pm$ SD \\
\midrule
Primary: ITT, base-root bootstrap & -9.7 & $\pm$ 17.5 & +4.5 & $\pm$ 17.5 & +17.0 & $\pm$ 23.9 \\
\quad Holm $p$ & \multicolumn{2}{r}{0.002} & \multicolumn{2}{r}{0.127} & \multicolumn{2}{r}{$<$0.001} \\
Strict parser (prereg iv) & -5.6 & $\pm$ 18.0 & -6.2 & $\pm$ 17.6 & +17.4 & $\pm$ 21.0 \\
\quad Holm $p$ & \multicolumn{2}{r}{0.081} & \multicolumn{2}{r}{0.080} & \multicolumn{2}{r}{$<$0.001} \\
Truncation counted as conformant (post hoc bound) & -0.7 & $\pm$ 15.8 & +5.9 & $\pm$ 14.8 & +16.3 & $\pm$ 20.4 \\
\quad Holm $p$ & \multicolumn{2}{r}{0.850} & \multicolumn{2}{r}{0.036} & \multicolumn{2}{r}{$<$0.001} \\
Pairs with any failure excluded (post hoc bound) & -7.3 & -- & +5.7 & -- & +18.8 & -- \\
\quad Holm $p$ & \multicolumn{2}{r}{0.018} & \multicolumn{2}{r}{0.058} & \multicolumn{2}{r}{$<$0.001} \\
Lineage bootstrap, 6 clusters (prereg ii) & -9.7 & $\pm$ 4.5 & +4.5 & $\pm$ 11.9 & +17.0 & $\pm$ 19.4 \\
\quad Holm $p$ & \multicolumn{2}{r}{$<$0.001} & \multicolumn{2}{r}{0.401} & \multicolumn{2}{r}{0.063} \\
GEE logistic, exchangeable (prereg i), OR & 0.56 & -- & 1.28 & -- & 2.63 & -- \\
\quad Holm $p$ & \multicolumn{2}{r}{0.001} & \multicolumn{2}{r}{0.115} & \multicolumn{2}{r}{$<$0.001} \\
\bottomrule
\end{tabularx}
\end{table}
\begin{table}[t]
\caption{By-family sensitivity analysis (prereg iii; percentage points, $\Delta$ $\pm$ SD over the 36 base roots; failed-pairs-excluded rows without SD, as their roots keep unequal numbers of pairs). These are not separate confirmatory decisions.}
\label{tab:sens-family}
\footnotesize
\begin{tabularx}{\linewidth}{@{}llYYY@{}}
\toprule
Family & Analysis & H1 & H2 & H3 \\
\midrule
Qwen3 & ITT & -9.0 $\pm$ 20.8 & +9.0 $\pm$ 26.2 & +27.8 $\pm$ 30.9 \\
Qwen3 & Strict parser & -9.0 $\pm$ 20.8 & +9.0 $\pm$ 26.2 & +27.8 $\pm$ 30.9 \\
Qwen3 & Truncation as conformant & -8.3 $\pm$ 21.5 & +7.6 $\pm$ 23.8 & +29.9 $\pm$ 30.9 \\
Qwen3 & Failed pairs excluded & -9.1 & +7.9 & +29.1 \\
Qwen3 & ITT by length 1k / 8k (post hoc) & -4.2 / -13.9 & +4.2 / +13.9 & +33.3 / +22.2 \\
\midrule
Llama & ITT & -10.4 $\pm$ 33.5 & +0.0 $\pm$ 20.7 & +6.2 $\pm$ 33.5 \\
Llama & Strict parser & -2.1 $\pm$ 31.3 & -21.5 $\pm$ 22.5 & +6.9 $\pm$ 25.1 \\
Llama & Truncation as conformant & +6.9 $\pm$ 27.8 & +4.2 $\pm$ 19.4 & +2.8 $\pm$ 27.9 \\
Llama & Failed pairs excluded & -4.9 & +3.3 & +6.1 \\
Llama & ITT by length 1k / 8k (post hoc) & -6.9 / -13.9 & +2.8 / -2.8 & +9.7 / +2.8 \\

\bottomrule
\end{tabularx}
\end{table}
\begin{table}[t]
\caption{Why the frozen scorer's pooled contrasts differ from the matched pairs under cut~2 (Study A, both lengths). Exactly, scorer $=\tfrac{2}{3}\,$matched $+\tfrac{1}{3}\,$(off-diagonal term), where the off-diagonal term compares the two remaining cells that differ in all three factors. Both estimates were examined before the decisions were written.}
\label{tab:sens-decomp}
\footnotesize
\begin{tabular}{@{}llrrr@{}}
\toprule
Family & Hypothesis & Scorer contrast & Matched pairs & Off-diagonal term \\
\midrule
Qwen3 & H1 & -2.8 & -9.0 & +9.7 \\
Qwen3 & H2 & +21.3 & +9.0 & +45.8 \\
Qwen3 & H3 & +27.8 & +27.8 & +27.8 \\
Llama & H1 & -8.3 & -10.4 & -4.2 \\
Llama & H2 & +5.6 & +0.0 & +16.7 \\
Llama & H3 & +2.8 & +6.2 & -4.2 \\
\bottomrule
\end{tabular}
\end{table}
\begin{table}[t]
\caption{Strict-format pass rate of the final output by family, cell, and length (post hoc tabulation of the preregistered strict criterion). The primary analysis uses the preregistered lenient parser. Marks (\best{best}, \second{second best}; ties share): per column; a higher pass rate is better.}
\label{tab:sens-strict}
\footnotesize
\begin{tabular}{@{}lrrrrrr@{}}
\toprule
Cell & Qwen3 1k & 8k & 16k & Llama 1k & 8k & 16k \\
\midrule
single & 100 & \best{100} & \best{100} & \best{100} & 8 & \second{92} \\
brief/struct/reread & 100 & \best{100} & -- & \second{94} & 6 & -- \\
brief/summ/h-only & 100 & \best{100} & \best{100} & 89 & \best{86} & \best{97} \\
brief/summ/reread & 100 & \best{100} & -- & \second{94} & 0 & -- \\
full/struct/h-only & 100 & 92 & -- & 92 & \second{78} & -- \\
full/struct/reread & 100 & \second{97} & \second{89} & 86 & 28 & 25 \\
full/summ/h-only & 100 & \best{100} & -- & 92 & 61 & -- \\
\bottomrule
\end{tabular}
\end{table}
\begin{table}[t]
\caption{Post hoc handoff-form manipulation check: share of worker handoffs in summary and structured cells that were a bare JSON assignment without any condition content, and median worker completion tokens.}
\label{tab:sens-manip}
\footnotesize
\begin{tabular}{@{}llrrr@{}}
\toprule
Family & Handoff form & Worker handoffs & Bare JSON & Median tokens \\
\midrule
Qwen3 & summary & 756 & 100\% & 10 \\
Qwen3 & structured & 737 & 0\% & 267 \\
Llama & summary & 682 & 0\% & 127 \\
Llama & structured & 684 & 0\% & 321 \\
\bottomrule
\end{tabular}
\end{table}
\begin{table}[t]
\caption{Descriptive (amendment A2): joint conformance by held-out lineage, single context vs.\ all parallel cells pooled.}
\label{tab:sens-lineage}
\footnotesize
\begin{tabular}{@{}lrrrr@{}}
\toprule
Lineage & Qwen3 single & Qwen3 parallel & Llama single & Llama parallel \\
\midrule
chained\_condition & 100 & 67 & 100 & 63 \\
cross\_entity\_match & 0 & 4 & 67 & 38 \\
disjunctive\_cover & 33 & 36 & 22 & 19 \\
graded\_budget & 100 & 81 & 100 & 64 \\
nested\_exception & 89 & 39 & 94 & 79 \\
preference\_chain & 100 & 99 & 100 & 81 \\
\bottomrule
\end{tabular}
\end{table}

%% file: generated/confirmatory-v3/f1-f5-prespecified.tex
\begin{table}[t]
\caption{Pre-specified F1: primary contrasts in joint conformance (percentage points), $\Delta$ $\pm$ SD of the per-base-root differences; Holm correction is applied in the text.}
\footnotesize
\begin{tabular}{@{}llrrr@{}}\toprule Report & Contrast & $\Delta$ & $\pm$ SD & Clusters\\\midrule
Qwen3-A & H1\_full\_vs\_brief & -2.8 & $\pm$ 23.1 & 36 \\
Qwen3-A & H2\_reread\_vs\_handoff\_only & +21.3 & $\pm$ 27.2 & 36 \\
Qwen3-A & H3a\_structured\_vs\_summary & +27.8 & $\pm$ 30.9 & 36 \\
Qwen3-B & H1\_full\_vs\_brief & +25.0 & $\pm$ 60.4 & 36 \\
Qwen3-B & H2\_reread\_vs\_handoff\_only & +25.0 & $\pm$ 60.4 & 36 \\
Qwen3-B & H3a\_structured\_vs\_summary & +25.0 & $\pm$ 60.4 & 36 \\
Llama-A & H1\_full\_vs\_brief & -8.3 & $\pm$ 33.9 & 36 \\
Llama-A & H2\_reread\_vs\_handoff\_only & +5.6 & $\pm$ 19.9 & 36 \\
Llama-A & H3a\_structured\_vs\_summary & +2.8 & $\pm$ 32.5 & 36 \\
Llama-B & H1\_full\_vs\_brief & -2.8 & $\pm$ 65.4 & 36 \\
Llama-B & H2\_reread\_vs\_handoff\_only & -2.8 & $\pm$ 65.4 & 36 \\
Llama-B & H3a\_structured\_vs\_summary & -2.8 & $\pm$ 65.4 & 36 \\
\bottomrule\end{tabular}\end{table}
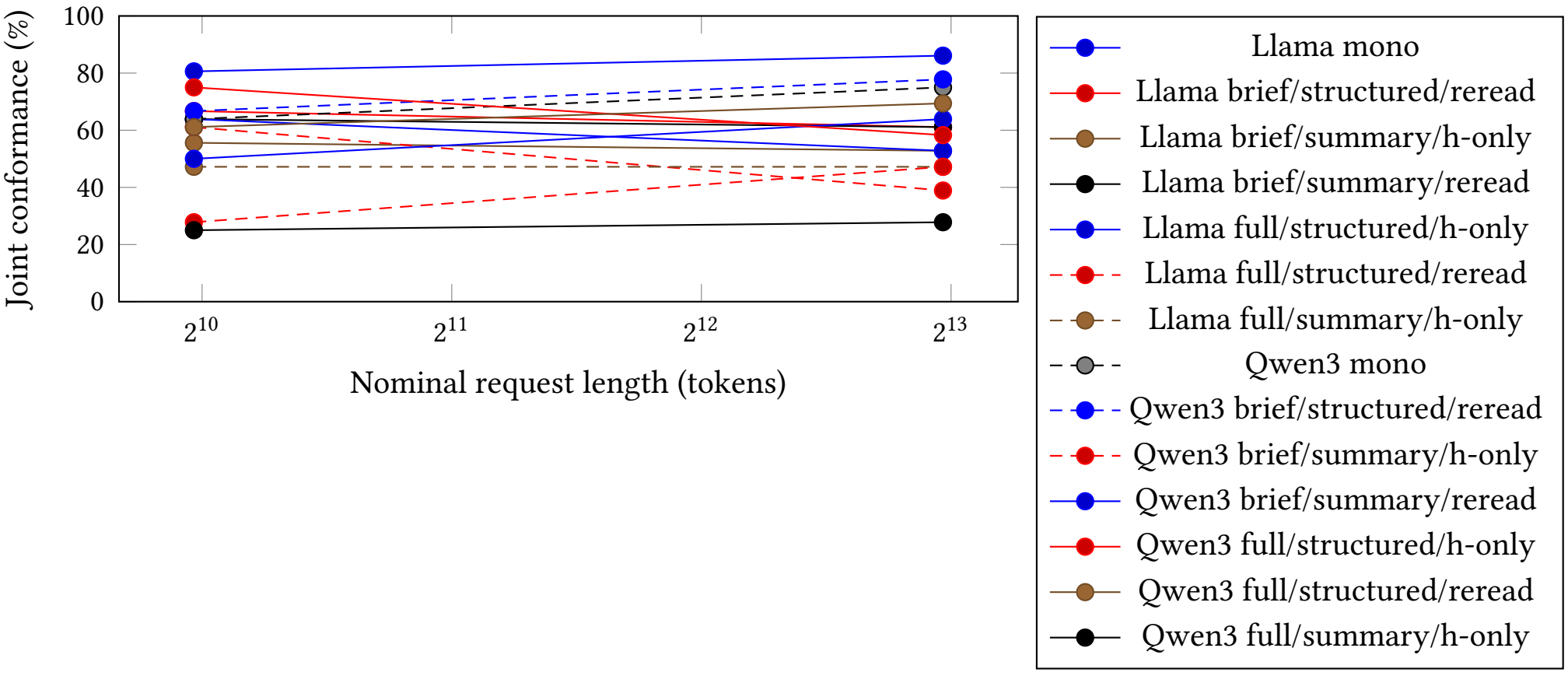
\begin{figure}[t]\centering\begin{tikzpicture}\begin{semilogxaxis}[log basis x=2,width=\linewidth,height=5.5cm,xlabel={Nominal request length (tokens)},ylabel={Joint conformance (\%)},ymin=0,ymax=100,legend style={font=\footnotesize,at={(1.02,1)},anchor=north west}]
\addplot+[mark=*] coordinates {(1000,80.6) (8000,86.1)};\addlegendentry{Llama mono}
\addplot+[mark=*] coordinates {(1000,66.7) (8000,61.1)};\addlegendentry{Llama brief/structured/reread}
\addplot+[mark=*] coordinates {(1000,55.6) (8000,52.8)};\addlegendentry{Llama brief/summary/h-only}
\addplot+[mark=*] coordinates {(1000,63.9) (8000,61.1)};\addlegendentry{Llama brief/summary/reread}
\addplot+[mark=*] coordinates {(1000,63.9) (8000,52.8)};\addlegendentry{Llama full/structured/h-only}
\addplot+[mark=*] coordinates {(1000,61.1) (8000,38.9)};\addlegendentry{Llama full/structured/reread}
\addplot+[mark=*] coordinates {(1000,47.2) (8000,47.2)};\addlegendentry{Llama full/summary/h-only}
\addplot+[mark=*] coordinates {(1000,63.9) (8000,75.0)};\addlegendentry{Qwen3 mono}
\addplot+[mark=*] coordinates {(1000,66.7) (8000,77.8)};\addlegendentry{Qwen3 brief/structured/reread}
\addplot+[mark=*] coordinates {(1000,27.8) (8000,47.2)};\addlegendentry{Qwen3 brief/summary/h-only}
\addplot+[mark=*] coordinates {(1000,50.0) (8000,63.9)};\addlegendentry{Qwen3 brief/summary/reread}
\addplot+[mark=*] coordinates {(1000,75.0) (8000,58.3)};\addlegendentry{Qwen3 full/structured/h-only}
\addplot+[mark=*] coordinates {(1000,61.1) (8000,69.4)};\addlegendentry{Qwen3 full/structured/reread}
\addplot+[mark=*] coordinates {(1000,25.0) (8000,27.8)};\addlegendentry{Qwen3 full/summary/h-only}
\end{semilogxaxis}\end{tikzpicture}
\caption{Pre-specified F2: joint conformance by length.}\end{figure}
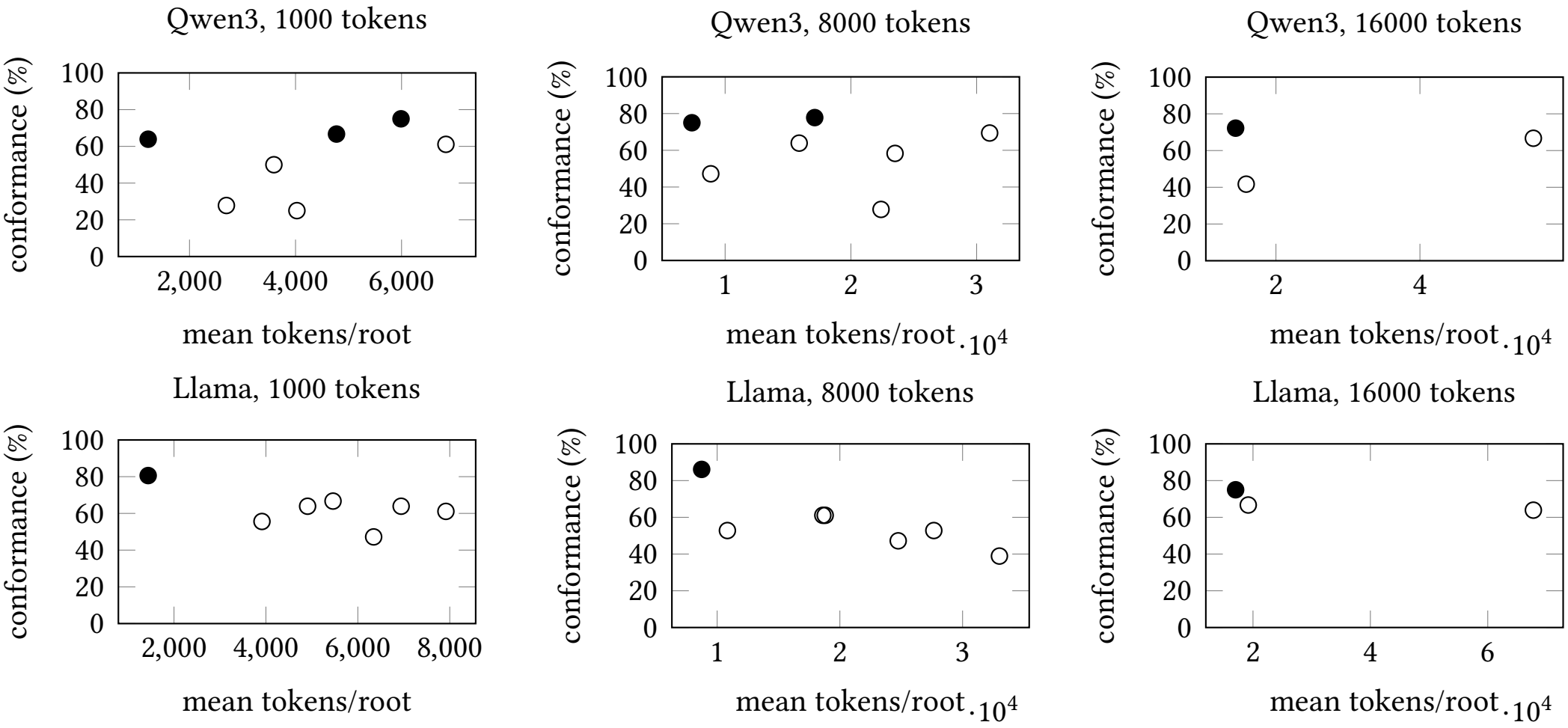
\begin{figure}[t]\centering
\begin{tikzpicture}\begin{axis}[width=.48\linewidth,height=4.2cm,title={Qwen3, 1000 tokens},xlabel={mean tokens/root},ylabel={conformance (\%)},ymin=0,ymax=100,tick label style={font=\footnotesize}]
\addplot[only marks,mark=o] coordinates {(2696,27.8) (3592,50.0) (6837,61.1) (4026,25.0)};
\addplot[only marks,mark=*] coordinates {(1220,63.9) (4773,66.7) (5990,75.0)};
\end{axis}\end{tikzpicture}\hfill
\begin{tikzpicture}\begin{axis}[width=.48\linewidth,height=4.2cm,title={Qwen3, 8000 tokens},xlabel={mean tokens/root},ylabel={conformance (\%)},ymin=0,ymax=100,tick label style={font=\footnotesize}]
\addplot[only marks,mark=o] coordinates {(8858,47.2) (15889,63.9) (23512,58.3) (31035,69.4) (22398,27.8)};
\addplot[only marks,mark=*] coordinates {(7357,75.0) (17125,77.8)};
\end{axis}\end{tikzpicture}\hfill
\begin{tikzpicture}\begin{axis}[width=.48\linewidth,height=4.2cm,title={Qwen3, 16000 tokens},xlabel={mean tokens/root},ylabel={conformance (\%)},ymin=0,ymax=100,tick label style={font=\footnotesize}]
\addplot[only marks,mark=o] coordinates {(15871,41.7) (55754,66.7)};
\addplot[only marks,mark=*] coordinates {(14400,72.2)};
\end{axis}\end{tikzpicture}\hfill
\begin{tikzpicture}\begin{axis}[width=.48\linewidth,height=4.2cm,title={Llama, 1000 tokens},xlabel={mean tokens/root},ylabel={conformance (\%)},ymin=0,ymax=100,tick label style={font=\footnotesize}]
\addplot[only marks,mark=o] coordinates {(5460,66.7) (3914,55.6) (4907,63.9) (6942,63.9) (7916,61.1) (6344,47.2)};
\addplot[only marks,mark=*] coordinates {(1438,80.6)};
\end{axis}\end{tikzpicture}\hfill
\begin{tikzpicture}\begin{axis}[width=.48\linewidth,height=4.2cm,title={Llama, 8000 tokens},xlabel={mean tokens/root},ylabel={conformance (\%)},ymin=0,ymax=100,tick label style={font=\footnotesize}]
\addplot[only marks,mark=o] coordinates {(18804,61.1) (10834,52.8) (18610,61.1) (27656,52.8) (33003,38.9) (24755,47.2)};
\addplot[only marks,mark=*] coordinates {(8737,86.1)};
\end{axis}\end{tikzpicture}\hfill
\begin{tikzpicture}\begin{axis}[width=.48\linewidth,height=4.2cm,title={Llama, 16000 tokens},xlabel={mean tokens/root},ylabel={conformance (\%)},ymin=0,ymax=100,tick label style={font=\footnotesize}]
\addplot[only marks,mark=o] coordinates {(19194,66.7) (67770,63.9)};
\addplot[only marks,mark=*] coordinates {(17039,75.0)};
\end{axis}\end{tikzpicture}
\caption{Pre-specified F3: quality--cost frontier; filled marks are Pareto-efficient cells.}\end{figure}
\begin{table}[t]\caption{Pre-specified F4 (descriptive): satisfaction of cross-branch hard rules when the source sentence was / was not retained verbatim in a worker handoff (n rule instances).}
\footnotesize\begin{tabular}{@{}llrr@{}}\toprule Report & Lineage & Retained & Not retained\\\midrule
Qwen3-A & chained\_condition & 100\% (41) & 78\% (101) \\
Qwen3-A & cross\_entity\_match & 78\% (23) & 46\% (117) \\
Qwen3-A & disjunctive\_cover & 87\% (47) & 57\% (97) \\
Qwen3-A & graded\_budget & 100\% (50) & 70\% (92) \\
Qwen3-A & nested\_exception & 68\% (41) & 71\% (103) \\
Qwen3-B & chained\_condition & 100\% (12) & 58\% (12) \\
Qwen3-B & cross\_entity\_match & 100\% (4) & 39\% (18) \\
Qwen3-B & disjunctive\_cover & 100\% (12) & 50\% (12) \\
Qwen3-B & graded\_budget & 100\% (10) & 100\% (12) \\
Qwen3-B & nested\_exception & 83\% (6) & 62\% (16) \\
Llama-A & chained\_condition & 95\% (39) & 88\% (75) \\
Llama-A & cross\_entity\_match & 69\% (13) & 69\% (119) \\
Llama-A & disjunctive\_cover & 62\% (58) & 58\% (64) \\
Llama-A & graded\_budget & 78\% (27) & 83\% (93) \\
Llama-A & nested\_exception & 93\% (27) & 93\% (105) \\
Llama-B & chained\_condition & 100\% (1) & 81\% (21) \\
Llama-B & cross\_entity\_match & 100\% (4) & 86\% (14) \\
Llama-B & disjunctive\_cover & -- & 67\% (24) \\
Llama-B & graded\_budget & -- & 80\% (20) \\
Llama-B & nested\_exception & 100\% (2) & 90\% (20) \\
\bottomrule\end{tabular}\end{table}
\begin{table}[t]\caption{Pre-specified F5: outcome decomposition over every assigned root.}
\footnotesize\begin{tabular}{@{}llrr@{}}\toprule Report & Outcome & Roots & Share\\\midrule
Qwen3-A & complete and conformant & 284 & 56.3\% \\
Qwen3-A & complete, hard violation & 216 & 42.9\% \\
Qwen3-A & final parse failure & 0 & 0.0\% \\
Qwen3-A & workflow failed (budget/brief/integrity) & 4 & 0.8\% \\
Qwen3-A & not run & 0 & 0.0\% \\
Qwen3-B & complete and conformant & 65 & 60.2\% \\
Qwen3-B & complete, hard violation & 39 & 36.1\% \\
Qwen3-B & final parse failure & 0 & 0.0\% \\
Qwen3-B & workflow failed (budget/brief/integrity) & 4 & 3.7\% \\
Qwen3-B & not run & 0 & 0.0\% \\
Llama-A & complete and conformant & 302 & 59.9\% \\
Llama-A & complete, hard violation & 136 & 27.0\% \\
Llama-A & final parse failure & 4 & 0.8\% \\
Llama-A & workflow failed (budget/brief/integrity) & 62 & 12.3\% \\
Llama-A & not run & 0 & 0.0\% \\
Llama-B & complete and conformant & 74 & 68.5\% \\
Llama-B & complete, hard violation & 27 & 25.0\% \\
Llama-B & final parse failure & 1 & 0.9\% \\
Llama-B & workflow failed (budget/brief/integrity) & 6 & 5.6\% \\
Llama-B & not run & 0 & 0.0\% \\
\bottomrule\end{tabular}\end{table}

%% file: sections/09c-v4-sensitivity.tex
\section{Preregistered Sensitivity Layer}
\label{sec:v4}
After the confirmatory analysis we froze a further layer, preregistration~v4, before any of its calls. It has three parts: A reruns the Llama H1 cells with max\_tokens 2048; B replays only the merger on the saved v3 handoffs under the opposite merger condition; D reruns Qwen3's summary cells with an instruction that enforces a genuine prose summary, together with a prespecified, gold-free manipulation check. The layer reports sensitivity results only, and the v3 decisions are unchanged (Table~\ref{tab:v4}).

\input{generated/confirmatory-v4/v4-table}

\paragraph{A: truncation was reduced but not removed.} Doubling the output limit cut Llama's truncation in the full-visibility cells from 22--24\% to 12.5--18\%. The brief cells stayed at 5.6\%. The preregistered rule required at most 10\% in every cell, so the confound is \emph{not} removed. Llama's H1 estimate shrank from $-10.4$ to $-4.2 \pm \SDvFourA$ points. As truncation falls, the H1 reversal on Llama weakens, consistent with the v3 bounds. Counting truncated roots as conformant gives $+5.6$, so the sign can flip. Per cell, the full-visibility cells rose (FSR 61.1/38.9 to 63.9/52.8 at 1k/8k; FUH 47.2/47.2 to 55.6/50.0), while the brief cells were essentially unchanged (BSR 66.7/61.1; BUH 55.6/52.8 to 55.6/55.6; Table~\ref{tab:posthoc}). The v3 reference row in Table~\ref{tab:v4} has the same estimate and SD as Table~\ref{tab:conf-contrasts}; only its bootstrap seed differs (20261019 instead of 20261016). We therefore do not claim an H1 effect for Llama.

\paragraph{B: rereading helps when the handoffs are held fixed.} Every completed v3 parallel workflow was replayed with the identical handoff block and only the merger instruction switched: 428 Qwen3 and 370 Llama workflows. Same-condition replays reproduced the original outcome in 97.7\% (Qwen3, 43 replays) and 100\% (Llama, 37) of cases. Pooled, rereading the request at merge raised joint conformance by $+6.5$ points (layer-Holm $p=0.007$). The effect came from Qwen3 ($+11.2$); Llama showed none ($+1.1$). This is the merge-stage effect that the v3 cell-level H2 could not isolate, because there different handoffs entered each merger condition. It is a sensitivity result, not a revision of the v3 H2 decision. Llama had 8 replay merger failures, counted as failures under ITT; Qwen3 had none.

\paragraph{B secondary (rebuilt post hoc).} The v4 preregistration also named a secondary contrast, full $-$ brief visibility with the merger condition held fixed, which the frozen analysis script did not implement. We rebuilt it after data collection (\texttt{v4/posthoc\_round2.py}) by filling the merger-level $2\times2$ from each v3 workflow and its opposite-merger replay, using completed workflows only. Full minus brief was $-3.1 \pm \SDvFourPhQwen$ points for Qwen3, $-5.1$ for Llama, and $-4.0$ pooled. The Qwen3 cells were S/R $-6.9$, S/H $+2.8$, U/R $+2.8$, and U/H $-11.1$ (Table~\ref{tab:posthoc}). The v3 H1 reversal is thus robust within the cut-2 pairs but weakens to inconclusive when the merger-level $2\times2$ is completed. This analysis is post hoc.

\paragraph{D: the summaries were real, but the check narrowly failed.} With the enforced instruction, 100\% of the 737 Qwen3 summary handoffs were prose rather than JSON, and all met the length rule (median 125 completion tokens, 10th--90th percentile 95--237). About 99\% contained the required choice line. The failures came almost entirely from the requirement criterion: about 10\% of summaries neither quoted a received requirement line verbatim nor named all variables of a multi-variable line. The pooled pass rate was 88.9\% in Study~A and 86.1\% at 16k, against the 90\% threshold; every cell exceeded the 80\% per-cell threshold. Under the preregistration, D's H3 estimate ($+16.0$ points) is therefore \emph{not} interpreted. Its point estimate is reported only for completeness; it is similar in size to the v3 estimate and is not evidence for or against H3. Descriptively and without interpretation, genuine summaries raised every Qwen3 summary cell by 5.5--22.2 points (FUH 1k 25.0 to 41.7, 8k 27.8 to 36.1; BUR 1k 50.0 to 66.7, 8k 63.9 to 69.4; BUH 1k 27.8 to 50.0, 8k 47.2 to 58.3, 16k 41.7 to 50.0) and quoted 15--43\% of received hard requirements verbatim, against 0\% in v3. D had 9 truncations, counted as failures.
\input{generated/posthoc-round2/tab-posthoc}

%% file: generated/confirmatory-v4/v4-table.tex
\begin{table}[t]
\caption{Preregistered sensitivity layer (preregistration~v4; percentage points; matched pairs or paired replays, cluster bootstrap over base roots, $B=10{,}000$; Holm over A, B, D within the layer; $\pm$ SD over the 36 base roots; ``--'' in that column: no SD, because B's replays give unequal numbers of pairs per root, so the estimate is not a mean of root values). These results do not replace the v3 decisions.}
\label{tab:v4}
\footnotesize
\begin{tabularx}{\linewidth}{@{}p{.33\linewidth}rrrY@{}}
\toprule
Test & $\Delta$ & $\pm$ SD & Holm $p$ & Status \\
\midrule
A: Llama H1 (full $-$ brief), max\_tokens 2048 & -4.2 & $\pm$ 29.6 & 0.424 & Not supported; truncation still up to 18\% $>$ 10\% (confound not removed) \\
\quad v3 reference (max\_tokens 1024) & -10.4 & $\pm$ 33.5 & -- & for comparison \\
B: merge-stage reread $-$ handoff-only, pooled & +6.5 & -- & 0.007 & Supported (sensitivity layer) \\
\quad Qwen3 & +11.2 & -- & -- & determinism 97.7\% of 43 \\
\quad Llama & +1.1 & -- & -- & determinism 100\% of 37 \\
D: Qwen H3 with enforced summaries & +16.0 & $\pm$ 20.0 & $<$0.001 & Not interpreted: manipulation check FAIL (pooled 88.9\% $<$ 90\%) \\
\bottomrule
\end{tabularx}
\end{table}

%% file: generated/posthoc-round2/tab-posthoc.tex
\begin{table}[t]
\caption{Post hoc and descriptive additions (percentage points or \%). Top: B's preregistered secondary contrast, full $-$ brief visibility with the merger condition and handoff form held fixed, rebuilt post hoc from the v3 workflows and their opposite-merger replays (completed workflows only; cluster bootstrap over base roots, $B=10{,}000$, seed 20261019; Qwen3 as $\Delta$ $\pm$ SD over base roots; the Llama and pooled rows have unequal numbers of pairs per root and are printed without SD). Middle: A per-cell joint conformance (Llama, 1k/8k), v3 (max\_tokens 1024) $\rightarrow$ A (2048). Bottom: D descriptive per-cell conformance and verbatim quote retention of received hard requirements (Qwen3 summary cells), v3 $\rightarrow$ D. D failed its manipulation check; these rows are descriptive and not interpreted.}
\label{tab:posthoc}
\footnotesize
\begin{tabularx}{\linewidth}{@{}p{.42\linewidth}Y@{}}
\toprule
Quantity & Value \\
\midrule
\multicolumn{2}{@{}l}{\emph{B secondary (post hoc rebuild): full $-$ brief, merger fixed}} \\
Qwen3 (36 roots, 288 pairs) & $-3.1$ $\pm$ 21.0; by handoff/merger: S/R $-6.9$, S/H $+2.8$, U/R $+2.8$, U/H $-11.1$ \\
Llama (35 roots, 214 pairs) & $-5.1$; S/R $-10.7$, S/H $+1.8$, U/R $-7.8$, U/H $-3.9$ \\
Pooled (502 pairs) & $-4.0$ \\
\midrule
\multicolumn{2}{@{}l}{\emph{A per cell (Llama), v3 $\rightarrow$ A, 1k / 8k}} \\
FSR & 61.1 / 38.9 $\rightarrow$ 63.9 / 52.8 \\
FUH & 47.2 / 47.2 $\rightarrow$ 55.6 / 50.0 \\
BSR & 66.7 / 61.1 $\rightarrow$ 66.7 / 61.1 \\
BUH & 55.6 / 52.8 $\rightarrow$ 55.6 / 55.6 \\
A H1, truncation counted as conformant & $+5.6$ (sign flips relative to ITT $-4.2$) \\
\midrule
\multicolumn{2}{@{}l}{\emph{D descriptive (Qwen3), conformance v3 $\rightarrow$ D; quote retention v3 $\rightarrow$ D}} \\
FUH 1k / 8k & 25.0 $\rightarrow$ 41.7; 27.8 $\rightarrow$ 36.1; quotes 0 $\rightarrow$ 43.1 / 43.3 \\
BUR 1k / 8k & 50.0 $\rightarrow$ 66.7; 63.9 $\rightarrow$ 69.4; quotes 0 $\rightarrow$ 23.3 / 15.0 \\
BUH 1k / 8k / 16k & 27.8 $\rightarrow$ 50.0; 47.2 $\rightarrow$ 58.3; 41.7 $\rightarrow$ 50.0; quotes 0 $\rightarrow$ 26.7 / 15.0 / 28.3 \\
D truncations & 9 roots (counted as failures under ITT) \\
\bottomrule
\end{tabularx}
\end{table}

%% file: sections/09d-v5-layer.tex
\section{Preregistered Extension Layer (v5): Full Factorial, a Larger Model, a Commercial Tier, Natural Requests, and a Checklist Method}
\label{sec:v5}
\paragraph{Design and freezes.}
Preregistration v5 was frozen before any of its calls. It is a new confirmatory layer with its own Holm families, and it neither replaces nor re-tests the v3 decisions. It has six components:
\begin{enumerate}
\item an uncut $2\times2\times2$ factorial (visibility $\times$ handoff $\times$ merger) with max\_tokens 2048;
\item a genuine-summary instruction (D$'$) that asks workers to quote each received requirement line, checked with the unchanged v4 manipulation check;
\item a checklist method arm, CHK, described below;
\item a 35B tier, Qwen3.6-35B-A3B in LM Studio with thinking off;
\item a frontier subset, GPT-5.6-luna through a hardened, stateless Codex CLI call (the v5 plan called it the frontier subset; GPT-5.6-luna is a low-cost commercial tier, and the GPT-6.1 frontier tiers are tested in v9, Section~\ref{sec:v9});
\item a natural-request track adapted by us from TravelPlanner.
\end{enumerate}

\emph{The checklist arm.} One orchestrator call returns briefs together with a list of requirement sentences copied verbatim from the request. A deterministic filter keeps only items that are verbatim substrings of the request. Workers see their brief plus the checklist, and the merger checks every checklist item without seeing the request. The arm uses no signatures and assumes no adversary.

\emph{The TravelPlanner track.} TravelPlanner~\cite{R10} is licensed CC BY 4.0. Our adaptation keeps the original query verbatim, builds five finite variables from the query's own reference information, and adds author-written cross-branch conditional rules. It is not the native benchmark, and no native score is reported.

\emph{Amendment v5.1.} The first launch gate failed. A full-visibility D$'$ worker on a 16k gate task copied hundreds of declared distractor notes and then looped until the output limit. Before any pilot or held-out call, amendment v5.1 made two changes, both frozen:
\begin{itemize}
\item the D$'$ instruction now excludes notes, quotes each sentence once and quotes at most 12 sentences;
\item the gate now checks identity and integrity only.
\end{itemize}

\paragraph{Pilot and the pre-specified D$'$ fallback.}
The development pilot passed every instrument criterion:
\begin{itemize}
\item truncation 6.5\%;
\item unroutable outputs 0;
\item checklist parsed in 17/18 workflows.
\end{itemize}
It failed the D$'$ manipulation check, with a pooled pass rate of 78.7\% against the required 90\%. Both full-visibility summary cells passed at 100\%, and both brief-visibility cells failed at 61.8\%.

The brief-cell failures come from the requirement criterion. Their workers quoted the orchestrator brief sentence by sentence, but the brief arrives as a single JSON line, so a partial quote never matches a whole line. This is a property of the pre-specified check, which we left unchanged.

\paragraph{Two readings of the preregistration for H3$'$.}
On held-out data the D$'$ check passed (93.9\% of 853 summary handoffs; every cell $\ge$88\%). The preregistration then gives two incompatible instructions:
\begin{itemize}
\item Its §3 says H3$'$ enters the family when the D$'$ check on that component's \emph{held-out} handoffs passes.
\item Its §4 says that relaunching with \texttt{--accept-d-fail} after a failed \emph{pilot} drops H3$'$ from the family.
\end{itemize}
We followed §4, the conservative reading, because the relaunch decision was taken under that clause before any held-out call. We report both readings.
\begin{itemize}
\item \emph{§4 reading (reported in Table~\ref{tab:v5-tests}).} The family is H1, H2 and HM. H2 is supported (Holm $p=0.028$). H3$'$ is descriptive.
\item \emph{§3 reading.} The family is H1, H2, H3$'$ and HM. H3$'$ is significant in the \emph{reverse} direction: genuine summaries score 7.6 points higher than structured handoffs ($\Delta = -7.6 \pm \SDvFiveHThreep$, $p=0.009$, Holm $p=0.036$). H2 remains supported (Holm $p=0.036$). H1 and HM remain unsupported.
\end{itemize}
Under either reading, the v3 headline result (structured beats summary by 17 points) does not survive once summaries are genuine. That result reflected empty summaries, not a weakness of summaries as such.

\input{generated/v5/tab-v5-tests}
\input{generated/v5/tab-v5-cells}
\input{generated/v5/tab-v5-cost}
\input{generated/v5/tab-v5-pairs}

\paragraph{Execution.}
Every component ran in a single attempt and every assigned workflow was scored under ITT. In total, 2{,}032 workflows ran across the three tiers (Table~\ref{tab:v5-cells}).
\begin{itemize}
\item \emph{Truncation.} 17 of Qwen3-8B's 720 Study A workflows truncated, concentrated in the full-visibility cells at 8k (8--11\%). Two cells (FSR and FSH at 8k, 11.1\%) exceed the 10\% flag, and they are flagged. For Qwen3.6-35B-A3B, 5 of 360 truncated on Study A and 19 of 140 on TravelPlanner, where every parallel cell is between 11\% and 21\%.
\item \emph{Codex.} No call was voided by an own-tool action. However, the GPT-5.6-luna orchestrator returned a final assignment instead of briefs in 29 of 144 brief and checklist workflows on Study A (15 BSR, 14 CHK) and in 5 on TravelPlanner. These count as failures under ITT. On Study A, every other Codex workflow was conformant except one FSH workflow at 8k, which violated a hard rule.
\item \emph{Analysis.} The automatic rescore after the Qwen3 run returned an error. One scorer subprocess (Study A) ended without output, so the analysis received an empty path. Rerunning the identical scoring command produced the results reported here; no analysis choice changed.
\end{itemize}

\paragraph{Results.}
Table~\ref{tab:v5-tests} gives the confirmatory decisions.
\begin{itemize}
\item \emph{Qwen3-8B (Study A).} With the full factorial and genuine summaries:
  \begin{itemize}
  \item \emph{H2 is supported, but the benefit depends on the pair} (Table~\ref{tab:v5-pairs}, post hoc). Rereading at merge raised conformance by $5.6 \pm \SDvFiveHTwo$ points (Holm $p=0.028$), and the result is robust to the truncation bound. The gain comes from three of the four pairs (FUR$-$FUH $+8.3$, BUR$-$BUH $+13.9$, BSR$-$BSH $+8.3$). In the full-visibility structured pair, rereading \emph{hurt}: FSR$-$FSH was $-8.3 \pm \SDvFiveFSRFSH$, driven by 1k ($-16.7$). The v3 data show the same pair at $-13.9$ at 1k.
  \item \emph{Consistency is across designs, not samples.} The Qwen3-8B reread effect has the same sign in v3 (by-family sensitivity analysis), in v4 (fixed-handoff replay, $+11.2$) and in v5 (confirmatory, $+5.6$). All three layers use the same 36 held-out base roots, so this is consistency across designs, not independent replication.
  \item \emph{H1 is not supported} ($+4.9 \pm \SDvFiveHOne$). Whether brief subagents beat full-request subagents depends on whether the summaries were empty. In the structured/reread pair, brief still beats full ($-9.7$; the same pair was $-6.9$ in v3). In the summary pairs, full now beats brief ($+8.3$ and $+13.9$), and that is what turns the overall estimate positive.
  \item \emph{HM is not supported.} The checklist arm completed 5.6 points below the single context ($\Delta = -5.6 \pm \SDvFiveHM$), at 1.6 times its tokens. HM pools Study~A and Study~B; on Study~A alone the difference is $-6.9$ (the H5 table below).
  \end{itemize}
\item \emph{Qwen3.6-35B-A3B (Study A).} Every structured parallel cell reached 92--100\%, against 81--83\% for the single context. The checklist arm scored 89--97\%, but neither HM ($+11.1$, Holm $p=0.13$) nor H1c ($+6.9$, Holm $p=0.079$) survives Holm correction. H2c is exactly zero.
\item \emph{GPT-5.6-luna (Study A).} The single context and the full-visibility cells are at the ceiling (97--100\%). Two results are significant, but both are produced entirely by the orchestrator non-compliance described above, not by any loss of conditional requirements:
  \begin{itemize}
  \item H1 is significant in the predicted direction ($+20.8$);
  \item HM is significant in the \emph{opposite} direction ($-19.4$).
  \end{itemize}
  Post hoc, excluding the 29 non-compliant workflows, H1c and HM are both $0.0$.
\item \emph{TravelPlanner track.} Qwen3-8B is at the floor (4--14\%), and no test is supported. Qwen3.6-35B-A3B has no supported test, with truncation above 10\% in every parallel cell. For GPT-5.6-luna, HM is contrary ($-25.0$), mostly because of orchestrator non-compliance (4 of the 7 non-conformant checklist workflows).
\end{itemize}

\paragraph{The method claim.}
The checklist arm met its cost criterion in four of six families (three model tiers $\times$ two tracks; Table~\ref{tab:v5-cost}): it was cheaper than the mean parallel cell. It did not beat the single context in any family, so the pre-specified method claim fails everywhere. The single context was the cheapest arm in every family; the checklist cost 1.6--5.9 times as much.

\paragraph{Exploratory capability trend (H5).}
Across the three tiers, the structured-pair contrasts on Study~A were:

\begin{center}\footnotesize
\begin{tabular}{@{}lrrr@{}}
\toprule
Tier & FSR$-$BSR & FSR$-$FSH & CHK$-$single \\
\midrule
Qwen3-8B & $-9.7$ & $-8.3$ & $-6.9$ \\
Qwen3.6-35B & $+6.9$ & $0.0$ & $+11.1$ \\
GPT-5.6-luna & $+20.8$ & $+1.4$ & $-19.4$ \\
\bottomrule
\end{tabular}
\end{center}

The tiers show no monotone trend that survives GPT-5.6-luna's protocol-compliance artifact. We report these numbers only descriptively.

%% file: generated/v5/tab-v5-tests.tex
\begin{table}[t]
\caption{v5 confirmatory tests (preregistration v5 with amendment v5.1; joint hard conformance, percentage points; matched pairs, cluster bootstrap over base roots, $B=10{,}000$, seed 20261020; Holm within each family; $\pm$ SD over the base roots, 36 for Study A and 28 for TravelPlanner). H3$'$ was dropped from the Qwen3-8B family as pre-specified, because the dev pilot failed the D$'$ manipulation check and the run proceeded with \texttt{--accept-d-fail}. ``Robust'': the truncation-as-conformant bound keeps the sign. $^a$Labeled H1s/H2s in the frozen analysis code; because BSH was not run in the 35B tier, each reduces to the single pair shown, as preregistered for F2/F6 (H1c/H2c).}
\label{tab:v5-tests}
\footnotesize
\setlength{\tabcolsep}{3pt}\begin{tabularx}{\linewidth}{@{}p{.21\linewidth}lrlrrYc@{}}
\toprule
Family & Test & $\Delta$ & $\pm$ SD & $p$ & Holm $p$ & Decision & Robust \\
\midrule
Qwen3-8B, Study A (HM: A+B) & H1 full$-$brief & +4.9 & $\pm$ 31.1 & 0.367 & 0.374 & not supported & yes \\
 & H2 reread$-$handoff-only & +5.6 & $\pm$ 13.2 & 0.009 & 0.028 & supported & yes \\
 & HM checklist$-$single & -5.6 & $\pm$ 24.7 & 0.187 & 0.374 & not supported & yes \\
\addlinespace
Qwen3.6-35B-A3B, Study A & H1c (FSR$-$BSR)$^a$ & +6.9 & $\pm$ 21.2 & 0.026 & 0.079 & not supported & yes \\
 & H2c (FSR$-$FSH)$^a$ & +0.0 & $\pm$ 0.0 & 1.000 & 1.000 & not supported & no \\
 & HM checklist$-$single & +11.1 & $\pm$ 36.1 & 0.063 & 0.126 & not supported & yes \\
\addlinespace
GPT-5.6-luna (Codex), Study A & H1 (FSR$-$BSR) & +20.8 & $\pm$ 30.2 & $<$0.001 & $<$0.001 & supported & yes \\
 & H2 (FSR$-$FSH) & +1.4 & $\pm$ 8.3 & 0.724 & 0.724 & not supported & yes \\
 & HM checklist$-$single & -19.4 & $\pm$ 32.2 & $<$0.001 & $<$0.001 & contrary to prediction & yes \\
\addlinespace
Qwen3-8B, TravelPlanner & H1s (2 structured pairs) & -5.4 & $\pm$ 36.9 & 0.510 & 1.000 & not supported & yes \\
 & H2s (2 structured pairs) & -1.8 & $\pm$ 16.6 & 0.775 & 1.000 & not supported & yes \\
 & HM checklist$-$single & +3.6 & $\pm$ 33.1 & 0.774 & 1.000 & not supported & yes \\
\addlinespace
GPT-5.6-luna, TravelPlanner & H1 (FSR$-$BSR) & +7.1 & $\pm$ 26.2 & 0.248 & 0.497 & not supported & yes \\
 & H2 (FSR$-$FSH) & -3.6 & $\pm$ 18.9 & 0.728 & 0.728 & not supported & yes \\
 & HM checklist$-$single & -25.0 & $\pm$ 44.1 & $<$0.001 & 0.002 & contrary to prediction & yes \\
\addlinespace
Qwen3.6-35B-A3B, TravelPlanner & H1c (FSR$-$BSR)$^a$ & -14.3 & $\pm$ 80.3 & 0.404 & 0.808 & not supported & yes \\
 & H2c (FSR$-$FSH)$^a$ & +3.6 & $\pm$ 42.9 & 0.828 & 0.828 & not supported & no \\
 & HM checklist$-$single & -21.4 & $\pm$ 68.6 & 0.129 & 0.386 & not supported & yes \\
\bottomrule
\end{tabularx}
\end{table}

%% file: generated/v5/tab-v5-cells.tex
\begin{table}[t]
\caption{v5 joint hard conformance (\%) by cell and length level; truncation rate (\%) in parentheses where non-zero. CHK = checklist arm; F/B = full/brief visibility, U/S = summary/structured handoff, R/H = reread/handoff-only merger. TravelPlanner (TP) is our adaptation (28 queries, natural length). ``--'' = not run in that tier. Per row, \best{best} and \second{second best} cell (ties share the mark).}
\label{tab:v5-cells}
\footnotesize
\begin{tabularx}{\linewidth}{@{}p{.22\linewidth}YYYYYYYYYY@{}}
\toprule
Family / level & Single & CHK & FUR & FUH & FSR & FSH & BUR & BUH & BSR & BSH \\
\midrule
Qwen3-8B 1k & 64 & 64 & \best{86} & 78 & 64 & \second{81} & 67 & 53 & 67 & 58 \\
Qwen3-8B 4k & \second{64} & \best{67} & -- & -- & -- & -- & -- & -- & -- & -- \\
Qwen3-8B 8k & 75 & 61 (8) & \second{81} (8) & 72 (8) & 58 (11) & 58 (11) & \best{83} & 69 & 75 & 67 \\
Qwen3-8B 16k & \best{72} & \second{61} (6) & -- & -- & -- & -- & -- & -- & -- & -- \\
Qwen3.6-35B 1k & 83 & \best{97} & -- & -- & \best{97} (3) & \best{97} (3) & -- & -- & \second{92} (3) & -- \\
Qwen3.6-35B 8k & 81 & 89 (6) & -- & -- & \best{100} & \best{100} & -- & -- & \second{92} & -- \\
GPT-5.6-luna 1k & \best{100} & 78 & -- & -- & \best{100} & \best{100} & -- & -- & \second{81} & -- \\
GPT-5.6-luna 8k & \best{100} & 83 & -- & -- & \best{100} & \second{97} & -- & -- & 78 & -- \\
Qwen3-8B TP natural & 7 & \second{11} & -- & -- & 7 & 4 & -- & -- & 7 & \best{14} \\
Qwen3.6-35B TP natural & \second{64} & 43 (18) & -- & -- & 57 (18) & 54 (21) & -- & -- & \best{71} (11) & -- \\
GPT-5.6-luna TP natural & \best{100} & 75 & -- & -- & \second{96} & \best{100} & -- & -- & 89 & -- \\
\bottomrule
\end{tabularx}
\end{table}

%% file: generated/v5/tab-v5-cost.tex
\begin{table}[t]
\caption{v5 method-arm cost criterion: mean whole-workflow tokens of the checklist arm, of the parallel cells run in the same component, and of the single context. The method claim requires HM supported \emph{and} checklist $\le$ parallel. Marks (\best{best}, \second{second best}; ties share): per row across checklist, parallel and single; fewer tokens are better.}
\label{tab:v5-cost}
\footnotesize
\begin{tabular}{@{}lrrrrll@{}}
\toprule
Family & Checklist & Parallel & Single & Checklist/single & Cost criterion & Method claim \\
\midrule
Qwen3-8B, Study A (HM: A+B) & \second{10.6k} & 12.8k & \best{6.7k} & 1.6$\times$ & met & no \\
Qwen3.6-35B-A3B, Study A & \second{10.0k} & 15.8k & \best{4.0k} & 2.5$\times$ & met & no \\
GPT-5.6-luna (Codex), Study A & \second{40.2k} & 45.1k & \best{11.6k} & 3.5$\times$ & met & no \\
Qwen3-8B, TravelPlanner & \second{6.4k} & 7.8k & \best{1.7k} & 3.7$\times$ & met & no \\
Qwen3.6-35B-A3B, TravelPlanner & 10.1k & \second{9.8k} & \best{1.7k} & 5.9$\times$ & not met & no \\
GPT-5.6-luna, TravelPlanner & 46.9k & \second{41.3k} & \best{9.7k} & 4.9$\times$ & not met & no \\
\bottomrule
\end{tabular}
\end{table}

%% file: generated/v5/tab-v5-pairs.tex
\begin{table}[t]
\caption{\emph{Post hoc} per-pair breakdown of Qwen3-8B's v5 tests on Study A (percentage points; $\Delta$ $\pm$ SD over the 36 base roots). Each test is the mean of its four pairs. H3$'$ is structured $-$ genuine summary.}
\label{tab:v5-pairs}
\footnotesize
\begin{tabular}{@{}llrll@{}}
\toprule
Test & Pair & All & 1k & 8k \\
\midrule
H1 full$-$brief & FUR$-$BUR & +8.3 $\pm$ 34.8 & +19.4 $\pm$ 46.7 & -2.8 $\pm$ 37.7 \\
 & FUH$-$BUH & +13.9 $\pm$ 48.7 & +25.0 $\pm$ 55.4 & +2.8 $\pm$ 56.0 \\
 & FSR$-$BSR & -9.7 $\pm$ 31.2 & -2.8 $\pm$ 29.1 & -16.7 $\pm$ 56.1 \\
 & FSH$-$BSH & +6.9 $\pm$ 41.7 & +22.2 $\pm$ 48.5 & -8.3 $\pm$ 55.4 \\
\addlinespace
H2 reread$-$handoff & FUR$-$FUH & +8.3 $\pm$ 18.9 & +8.3 $\pm$ 28.0 & +8.3 $\pm$ 28.0 \\
 & BUR$-$BUH & +13.9 $\pm$ 35.1 & +13.9 $\pm$ 35.1 & +13.9 $\pm$ 48.7 \\
 & FSR$-$FSH & -8.3 $\pm$ 18.9 & -16.7 $\pm$ 37.8 & +0.0 $\pm$ 23.9 \\
 & BSR$-$BSH & +8.3 $\pm$ 32.7 & +8.3 $\pm$ 36.8 & +8.3 $\pm$ 36.8 \\
\addlinespace
H3$'$ structured$-$summary & FSR$-$FUR & -22.2 $\pm$ 34.7 & -22.2 $\pm$ 42.2 & -22.2 $\pm$ 48.5 \\
 & FSH$-$FUH & -5.6 $\pm$ 35.4 & +2.8 $\pm$ 37.7 & -13.9 $\pm$ 59.3 \\
 & BSR$-$BUR & -4.2 $\pm$ 32.5 & +0.0 $\pm$ 41.4 & -8.3 $\pm$ 28.0 \\
 & BSH$-$BUH & +1.4 $\pm$ 22.3 & +5.6 $\pm$ 33.3 & -2.8 $\pm$ 29.1 \\
\bottomrule
\end{tabular}
\end{table}

%% file: sections/09e-v6-replication.tex
\section{Independent Replication on Fresh Roots (v6)}
\label{sec:v6}
All evidence for the Qwen3-8B rereading benefit came from the same 36 base roots, so preregistration v6 tested it once on 36 \emph{new} base roots. v6 was frozen before any of its calls.
\begin{itemize}
\item \emph{Fresh roots.} The six held-out lineages were re-instantiated with new rule templates and constants and three new domains. The 36 roots are disjoint from every earlier bank in request lines, rule sets and variable names.
\item \emph{Design.} The eight parallel cells of the v5 $2\times2\times2$, with byte-identical v5.1 prompts and the same settings, at 1k and 8k: 576 workflows.
\item \emph{Tests.} H2 is the sole primary test. FSR$-$FSH, H1 and H3$'$ are secondary, Holm over three.
\item \emph{Execution.} All 576 workflows ran in one attempt and were scored under ITT. Six failed through output truncation (at most 5.6\% per cell). The D$'$ summary check passed.
\end{itemize}

\input{generated/v5/tab-v6}

\paragraph{The rereading benefit did not replicate.}
On the fresh roots, rereading at merge raised conformance by only $2.4 \pm \SDvSixHTwo$ points ($p=0.44$). The primary test is therefore not supported. The direction matches v5 ($+5.6$), and the pattern across pairs is similar: positive for the summary pairs, negative for the full-visibility structured pair ($-6.9$). The difference from zero is not significant, and the frozen bootstrap interval also contains the v5 estimate. We therefore read the v5 result as not robust to a change of root set, not as an established benefit.

\paragraph{The secondary contrasts reversed between root sets.}
Two secondary tests were significant on the fresh roots, in directions that differ from v5 on the original roots.
\begin{itemize}
\item \emph{Visibility.} Brief-only subagents beat full-request subagents by 19.8 points (Holm $p=0.005$), most strongly in the summary pairs ($-30.6$ and $-27.8$). In v5 the same pairs were $+8.3$ and $+13.9$.
\item \emph{Handoff form.} Structured handoffs beat genuine summaries by 11.5 points (Holm $p=0.009$). In v5 the direction was the reverse ($-7.6$).
\end{itemize}
Prompts, model, settings and lineages were identical. The new root set also used new generator templates, constants and domains, so these reversals come from the task distribution, not from resampling within one distribution. The direction and size of interface effects in this design depend on the task distribution, not only on the interface.

%% file: generated/v5/tab-v6.tex
\begin{table}[t]
\caption{v6 confirmation on 36 fresh held-out base roots (Qwen3-8B, the eight parallel cells, 1k/8k; 576 workflows; joint hard conformance, percentage points; matched pairs, cluster bootstrap over the 36 new base roots, $B=10{,}000$, seed 20261022; $\pm$ SD over these roots). H2 is the primary test and stands alone; the three secondary tests are Holm-adjusted. v5 values (original 36 roots) are shown for comparison. Values pool 1k and 8k; the meta-analysis (Table~\ref{tab:v7meta}) uses 1k only, so its v6 entries differ.}
\label{tab:v6}
\footnotesize
\setlength{\tabcolsep}{3pt}\begin{tabular}{@{}llrrlr@{}}
\toprule
Test & v6 $\Delta$ $\pm$ SD & $p$ & Holm $p$ & Decision & v5 $\Delta$ \\
\midrule
H2 reread$-$handoff (primary) & +2.4 $\pm$ 17.6 & 0.438 & -- & not supported & $+5.6$ \\
H2 FSR$-$FSH & -6.9 $\pm$ 27.1 & 0.162 & 0.162 & not supported & $-8.3$ \\
H1 full$-$brief & -19.8 $\pm$ 38.5 & 0.002 & 0.005 & contrary to prediction & $+4.9$ \\
H3$'$ structured$-$summary & +11.5 $\pm$ 24.3 & 0.004 & 0.009 & supported & $-7.6$ \\
\midrule
\multicolumn{6}{@{}l}{\emph{Pairs (descriptive):} H2: FUR$-$FUH +6.9, BUR$-$BUH +9.7, FSR$-$FSH -6.9, BSR$-$BSH +0.0} \\
\multicolumn{6}{@{}l}{\phantom{\emph{Pairs (descriptive):}} H1: FUR$-$BUR -30.6, FUH$-$BUH -27.8, FSR$-$BSR -13.9, FSH$-$BSH -6.9} \\
\multicolumn{6}{@{}l}{\phantom{\emph{Pairs (descriptive):}} H3$'$: FSR$-$FUR +13.9, FSH$-$FUH +27.8, BSR$-$BUR -2.8, BSH$-$BUH +6.9} \\
\bottomrule
\end{tabular}
\end{table}

%% file: sections/09f-v7-meta.tex
\section{A Third Root Set and a Meta-Analysis Across Root Sets (v7)}
\label{sec:v7}
Section~\ref{sec:v6} found that the interface effects changed sign between the original roots and the first fresh set. To quantify this dependence instead of describing it, preregistration v7 added a third independent root set and pre-specified a random-effects meta-analysis across the three Qwen3-8B root sets. v7 was frozen before any of its calls.
\begin{itemize}
\item \emph{Third root set.} The six held-out lineages were re-instantiated a second time. Rule templates, constants, variable names and initial tuples are new, and so are three domains (laboratory, museum, freight). A test showed that no request line, rule set, base id or domain is shared with any earlier bank. During construction the test caught one shared initial-tuple line, which was fixed before the freeze.
\item \emph{Design.} The eight parallel cells, with byte-identical v5.1 prompts and the same settings: 288 workflows. The time budget allowed only the 1k level, which is also the only level all three root sets share. A planned Qwen3.6-35B-A3B family was cut before launch under a pre-stated time rule.
\item \emph{Meta-analysis (primary).} For each root set and contrast, the input is the matched-pair ITT estimate at 1k, with its cluster-bootstrap standard error over 36 base roots. The pooling uses:
  \begin{itemize}
  \item DerSimonian--Laird $\tau^2$;
  \item a modified Hartung--Knapp--Sidik--Jonkman interval with $t_2$;
  \item Cochran's $Q$ and $I^2$;
  \item a 95\% prediction interval with $t_1$.
  \end{itemize}
  Holm correction runs over H1, H2 and H3$'$.
\item \emph{Decision rules (fixed in advance).}
  \begin{itemize}
  \item A pooled effect is supported if Holm $p<.05$ with $\mu>0$.
  \item Heterogeneity is called \emph{root-set dependent} if $Q$ $p<.10$ and $I^2\ge 50\%$, and \emph{consistent} if $Q$ $p\ge .10$ and $I^2<25\%$.
  \item An effect \emph{generalizes} only if it is supported and its prediction interval excludes zero.
  \end{itemize}
  With $k=3$, $\tau^2$ and $I^2$ are imprecise, so a ``consistent'' label is not evidence of homogeneity.
\end{itemize}
\paragraph{Execution.}
\begin{itemize}
\item All 288 workflows ran in one attempt. None failed, and none was truncated.
\item The 3-call gate passed, and the D$'$ summary check passed.
\item The run took 2.4 hours.
\end{itemize}

\input{generated/v7/tab-v7-meta}

\paragraph{Within the third root set (secondary).}
\begin{itemize}
\item \emph{Handoff form.} Structured handoffs beat genuine summaries by $21.5 \pm \SDvSevenHThreep$ points (Holm $p<0.001$, robust to the truncation bound).
\item \emph{Rereading.} $+6.2 \pm \SDvSevenHTwo$ points (Holm $p=0.41$). Not supported.
\item \emph{Visibility.} $-2.1$ points (Holm $p=0.66$). Not supported.
\end{itemize}

\paragraph{Across root sets (primary).}
Table~\ref{tab:v7meta} gives the pooled results. No pooled interface effect is supported.
\begin{itemize}
\item \emph{Rereading at merge is the one consistent effect.}
  \begin{itemize}
  \item At 1k it is positive in all three root sets ($+3.5$, $+3.5$, $+6.2$), with $I^2=0\%$ and $\tau^2=0$.
  \item The pooled mean is $+3.9$ points. It is not significant under the pre-specified Hartung--Knapp test (Holm $p=0.47$).
  \item The inverse-variance fixed-effect sensitivity analysis also gives $+3.9$.
  \end{itemize}
  The data are therefore compatible with a small, stable rereading benefit of a few points, but they do not establish one under the pre-specified rule.
\item \emph{Visibility and handoff form are root-set dependent} by the pre-specified rule.
  \begin{itemize}
  \item Visibility: $I^2=86\%$, $Q$ $p=0.001$, and the between-set SD $\tau$ is 13.9 points.
  \item Handoff form: $I^2=87\%$, $Q$ $p<0.001$, and $\tau$ is 12.3 points.
  \end{itemize}
  Each between-set SD exceeds the pooled mean ($-1.4$ and $+6.5$). The prediction intervals reach beyond the possible range of $\pm100$ points, so with $k=3$ they are uninformative.
\end{itemize}

The visibility effect went from $+16.0$ to $-20.1$ to $-2.1$, and the handoff-form effect from $-3.5$ to $+2.1$ to $+21.5$. Model, prompts, settings and lineages were held fixed throughout. Each root set comes from its own generator templates, constants and domains, so this heterogeneity reflects the task distribution (templates and domains), not only sampling error: $I^2$ of 86--87\% far exceeds what within-set sampling explains. A single root set cannot settle these two questions.

\paragraph{Post hoc fallback.}
Before the v7 freeze, the same script was applied to v5 and v6 alone ($k=2$; labeled post hoc; output in the materials).
\begin{itemize}
\item At 1k it showed $I^2=92\%$ for visibility and $I^2=0$ for rereading.
\item Handoff form looked consistent at 1k ($I^2=0$) but was heterogeneous when both levels were used ($I^2=93\%$). With both levels, visibility had $I^2=89\%$; that output is in the materials.
\end{itemize}
The preregistered $k=3$ analysis confirms the visibility and rereading patterns. Once the third set is added, it also shows handoff form to be root-set dependent at 1k.

%% file: generated/v7/tab-v7-meta.tex
\begin{table}[t]
\caption{Random-effects meta-analysis across independent root sets (Qwen3-8B, 1k, joint hard conformance in percentage points; preregistered v7, $k=3$). Per-set estimates are matched-pair ITT differences over 36 base roots. $\mu$: DerSimonian--Laird random-effects mean; Holm over the three contrasts on the modified Hartung--Knapp--Sidik--Jonkman $p$. A pooled random-effects mean is not a mean of cluster values, so it is printed without an interval; its HKSJ interval and the prediction interval are kept in the frozen output. All entries are at 1k only, so the v6 values differ from Table~\ref{tab:v6}, which pools 1k and 8k. Last column: pooled decision (supp.\ = supported, n.s.\ = not supported) / heterogeneity decision (dependent = root-set dependent).}
\label{tab:v7meta}
\footnotesize
\setlength{\tabcolsep}{3pt}
\begin{tabularx}{\linewidth}{@{}lrrrrrrrY@{}}
\toprule
Contrast & v5 & v6 & v7 & $\mu$ & $\tau^2$ & $I^2$ & Holm $p$ & Pooled / het. \\
\midrule
H1 (full $-$ brief) & $+16.0$ & $-20.1$ & $-2.1$ & $-1.4$ & 192.7 & 86\% & 0.971 & n.s. / dependent \\
H2 (reread $-$ h.-only) & $+3.5$ & $+3.5$ & $+6.2$ & $+3.9$ & 0.0 & 0\% & 0.473 & n.s. / consistent \\
H3$'$ (struct. $-$ summ.) & $-3.5$ & $+2.1$ & $+21.5$ & $+6.5$ & 151.3 & 87\% & 0.971 & n.s. / dependent \\
\bottomrule
\end{tabularx}
\end{table}

%% file: generated/v8/section.tex
\section{Single-Context Control on Fresh Roots and a Second Model (v8)}
\label{sec:v8}
Preregistration v8 was frozen before any of its calls. It answers two open points:
\begin{itemize}
\item the single-context conclusion had not been tested on the fresh roots;
\item every fresh-root layer used one 8B model.
\end{itemize}
The design has two parts.
\begin{itemize}
\item \emph{Single-context control.} Qwen3-8B, single context, on the v6 root set (1k and 8k) and the v7 root set (1k), with the frozen prompts. Each root set's single-context arm is compared with that set's \emph{best} parallel cell, chosen on the observed data. That choice favors the parallel arm. Holm correction runs over the two root sets. The single-context arm is dominated if some parallel cell is both more conformant and cheaper.
\item \emph{Second model.} Qwen3.6-35B-A3B, on a pre-specified subset of the third root set (variant 1 of every lineage $\times$ domain, at 1k), with the eight parallel cells. H2 and H3$'$ are primary, with Holm over two. Only roots with all eight cells executed are analyzed.
\end{itemize}
A wall-clock stopping time was fixed in advance, with any incomplete part to be labeled descriptive; both parts completed before it.

\begin{table}[t]
\caption{v8 results (joint hard conformance, percentage points; matched pairs; cluster bootstrap over base roots, $B=10{,}000$; $\pm$ SD over the base roots, 36 per root set and 18 for the 35B rows). Top: Qwen3-8B single context (SC) against the best parallel cell of each fresh root set; tokens are mean whole-workflow tokens. Bottom: Qwen3.6-35B-A3B on the third root set; Qwen3-8B on the same roots is shown for comparison.}
\label{tab:v8}
\footnotesize
\setlength{\tabcolsep}{3pt}
\begin{tabularx}{\linewidth}{@{}YrYrrYY@{}}
\toprule
Root set & SC & Best parallel cell & SC $-$ best $\pm$ SD & Holm $p$ & Tokens: SC / cheapest parallel & Decision \\
\midrule
v6 & 52.8 & BUR 68.1 & $-15.3$ $\pm$ 37.5 & $0.018$ & 4307 / 7380 & single context worse; not dominated \\
v7 & 55.6 & FSR 69.4 & $-13.9$ $\pm$ 48.7 & $0.114$ & 1240 / 4294 & not distinguishable; not dominated \\
\midrule
Contrast (35B, 18 roots) & 35B & Qwen3-8B same roots & SD (35B) & Holm $p$ & 35B $-$ Qwen3 $\pm$ SD & Decision \\
\midrule
H2 reread $-$ handoff-only & $+5.6$ & $-2.8$ & $\pm$ 18.3 & $0.496$ & $+8.3$ $\pm$ 22.7 & not supported \\
H3$'$ structured $-$ summary & $+0.0$ & $+25.0$ & $\pm$ 33.2 & $1.000$ & $-25.0$ $\pm$ 49.3 & not supported \\
H1 full $-$ brief & $-5.6$ & $+0.0$ & $\pm$ 32.7 & -- & $-5.6$ $\pm$ 45.0 & descriptive \\
\bottomrule
\end{tabularx}
\end{table}

\paragraph{Single context on fresh roots.} On the two fresh root sets it was again never dominated, because it was the cheapest arm. Against the best parallel cell, its conformance differed by $-15.3$ points in v6 (significantly lower) and by $-13.9$ points in v7 (not distinguishable). Its fresh-root status therefore matches the original roots: on these banks it never wins on conformance against the best parallel cell, but it is not dominated, because no more-conformant cell is cheaper.

\paragraph{Second model.} A second model, Qwen3.6-35B-A3B, on 18 roots of the third set (Holm over two) gave structured $-$ summary $+0.0$ (Holm $p=1.000$, not supported) and reread $-$ handoff-only $+5.6$ (not supported). The model contrasts are descriptive. The preregistered power statement puts the minimum detectable effect at about 12--15 points for 12--18 roots, so a null H2 does not show that the effect is absent.

%% file: sections/09g-v9-frontier.tex
\section{Frozen Replication on Five New Model Families (v9)}
\label{sec:v9}
Up to v8, every surviving claim rested on 8B--35B open-weight models and on GPT-5.6-luna, a low-cost commercial tier. Preregistration v9 asks whether the claims hold for frontier models and for other vendors. It ran the confirmatory core again, unchanged, on five new model families and on the two fresh root sets of v6 and v7, which none of these models had seen. Its plan, code, configurations, data and lint reports were hash-frozen with SHA-256 before the first test call (75 files, including the frozen v3--v8 dependencies). v9 replaces no earlier layer and is never pooled with one.

\subsection{Design}
\begin{itemize}
\item \emph{Families.} Two frontier tiers, GPT-6.1-sol and GPT-6.1-terra, called through the Codex CLI with reasoning effort ``high'' (the CLI exposes no temperature or seed control). Three local open-weight families from three vendors: gpt-oss-20b (reasoning cannot be switched off; effort ``low''), Gemma-4-12B and GLM-4.7-Flash (thinking off). Local calls used temperature 0 and seed 0. Every family is analyzed on its own.
\item \emph{Reserve family.} The plan named Nemotron-3-Nano as the third local family and GLM-4.7-Flash as a reserve that runs only if a family fails its smoke gate. Nemotron-3-Nano failed the frozen gate on dev data: $\VnineNemoGtwo\%$ of its smoke calls stopped at the length limit, and $\VnineNemoThink$ of $\VnineNemoCalls$ calls returned thinking text although thinking was off. As preregistered, GLM-4.7-Flash ran instead.
\item \emph{Tasks and cells.} The v7 root set at 1k and the v6 root set (both levels for the frontier tiers; 1k only for the local families). Each model ran ten cells with the byte-identical v5.1 prompts: the single context (SC), the eight parallel cells and the checklist arm (CHK). The frontier tiers also repeated SC and FSR on the v7 roots as a retest part. This gives $\VnineWfFrontier$ workflows per frontier tier and $\VnineWfLocal$ per local family, $\VnineWfTotal$ in total, all scored by the frozen exact scorer under ITT.
\item \emph{Primary tests (per family, Holm over four).} SC $-$ FSR compares the single context with a \emph{fixed} parallel cell, the most information-rich one (full visibility, structured handoff, reread). The v8 comparison with the best observed cell favors the parallel arm, so it is secondary here. H1 (full $-$ brief), H2 (reread $-$ handoff-only) and H3$'$ (structured $-$ genuine summary) each average four matched pairs. A positive SC $-$ FSR means that the single context was more conformant. The bootstrap resamples the 36 root families ($B=10{,}000$), because the two variants of a family share rule templates.
\item \emph{Equivalence.} A null difference test does not show that an effect is absent. v9 therefore adds a two one-sided test (TOST) with a margin of $\pm 10$ points, computed from the same bootstrap and Holm-corrected over the four tests. The decision words were fixed in advance: \emph{difference supported} (Holm $p<0.05$), \emph{equivalent} (TOST Holm $p<0.05$, so no effect larger than 10 points) and \emph{not established} (neither). The equivalence bound is the smallest margin that TOST would accept. If every cell of a family reaches 97.5\%, the family is flagged at the ceiling and only TOST is interpreted.
\item \emph{Secondary analyses.} The checklist arm against SC (HM); SC against the best observed cell (v8 rule); and the quality--cost frontier on tokens, wall-clock seconds and, for the two GPT-6.1 tiers, USD at list prices, with cached input priced as uncached. As in v8, SC is dominated if some cell is both strictly more conformant and strictly cheaper.
\item \emph{Power, stated in advance.} At the variance of Qwen3-8B, TOST power for SC and H1 at a true difference of zero was at most 0.12. A ``not established'' for these two tests is therefore not evidence of absence.
\item \emph{Checks.} Gates G1--G3 (parse rate, length stops, system failures) passed for all five families. The D$'$ summary check passed in every family. An independent JavaScript observer recomputed cells, point estimates, gates, USD and dominance from the raw files. It agreed with the analysis for all five families, with 0 mismatches.
\end{itemize}

\begin{table}[t]
\caption{v9 primary tests (joint hard conformance, percentage points; matched pairs; cluster bootstrap over 36 root families, $B=10{,}000$). $\Delta$ is the first cell minus the second; a positive SC $-$ FSR means that the single context was more conformant. $\pm$ SD: sample SD over the 36 root-family values; ``--'': no SD, because for GPT-6.1-sol these two contrasts have unequal numbers of pairs per family, so the estimate is not a mean of family values. TOST uses a margin of $\pm 10$ points; ``Eq.\ bound'' is the smallest margin that TOST would accept (the larger absolute limit of the frozen 90\% bootstrap interval). It is the frozen equivalence statistic, not a confidence interval, and is kept. Decision words were fixed in advance. Families flagged ``at ceiling'' had every cell at 97.5\% or more, so only TOST is interpreted for them. Re-typeset from the frozen output; no estimate, $p$ value or decision changed.}
\label{tab:v9}
\footnotesize
\input{generated/v9/tab-v9-primary-rt}
\end{table}

\subsection{Results}
Table~\ref{tab:v9} gives the primary tests.

\paragraph{Frontier tiers.} Both GPT-6.1 tiers were at the ceiling. All four contrasts were equivalent for both tiers, with equivalence bounds of at most $\VnineGPTSOsolSCEqb$ points (sol) and $\VnineGPTSOterraSCEqb$ points (terra). No orchestrator answered instead of delegating, so the GPT-5.6-luna artifact of v5 did not recur. The retest of SC and FSR on the $\VnineRetestN$ v7 roots agreed on every workflow for both tiers, and the two tiers differed by at most $\VnineTierMax$ points on any primary test.

\paragraph{gpt-oss-20b.} All four contrasts were equivalent, with bounds of at most $\VnineGptOssTZBHOEqb$ points. SC and FSR were both at 100\%.

\paragraph{Gemma-4-12B\@.} H1, H2 and H3$'$ were equivalent (bounds $\VnineGemmaFOTBHTEqb$--$\VnineGemmaFOTBHTpEqb$ points). SC $-$ FSR was $\VnineGemmaFOTBSCDiff$ points (Holm $p=\VnineGemmaFOTBSCP$, TOST Holm $p=\VnineGemmaFOTBSCTost$), so neither a difference nor equivalence was established. The secondary comparison with the best observed cell (\VnineGemmaSCbestCell) gave $\VnineGemmaSCbestDiff$ points (Holm $p=\VnineGemmaSCbestHolm$): as for Qwen3-8B in v8, the single context was less conformant than the best parallel cell, which was chosen after seeing the data.

\paragraph{GLM-4.7-Flash.} Two differences were supported: SC $-$ FSR $\VnineGLMFSFlashSCDiff$ points (Holm $p=\VnineGLMFSFlashSCP$) and H1 $\VnineGLMFSFlashHODiff$ points (Holm $p\VnineGLMFSFlashHOP$). H2 was equivalent and H3$'$ was not established (bound $\VnineGLMFSFlashHTpEqb$). The two differences have opposite signs but the same source. The single context beat FSR, and brief visibility beat full visibility, because the full-visibility structured cells did worst (Table~\ref{tab:v9cost}). In those two cells, $\VnineGLMTruncFSR\%$ (FSR) and $\VnineGLMTruncFSH\%$ (FSH) of the workflows ended at the output-length limit, which counts as a failure under ITT. Gate G2 still passed ($\VnineGLMGtwo\%$ of all calls), because the truncation was concentrated in these two cells. Under the preregistered bound that counts truncated workflows as conformant, SC $-$ FSR becomes $\VnineGLMSCTruncDiff \pm \SDvNineGLMSCTrunc$ points and H1 becomes $\VnineGLMHOTruncDiff \pm \SDvNineGLMHOTrunc$. We therefore read the GLM differences as a length limit on long full-request outputs, the instrument factor already seen for Llama in v3, and not as evidence for a general interface effect.

\paragraph{Reference: Qwen3-8B on the same roots.} Re-analyzed post hoc with the frozen v9 code, the already-seen Qwen3-8B rows of v6--v8 give H1 $\VnineQwenHODiff$ (Holm $p=\VnineQwenHOHolm$) and H3$'$ $\VnineQwenHTpDiff$ (Holm $p\VnineQwenHTpHolm$). The large interface effects on these roots therefore belong to the weaker model; none of the five new families reproduced them. This reference is descriptive and is not pooled with v9.

\begin{table}[t]
\caption{v9 joint conformance and cost per cell (pooled over the parts of each family). Cell codes as in Table~\ref{tab:v5-cells}. USD per workflow at list prices, with cached input priced as uncached. Per column, \best{best} and \second{second best} (higher conformance, lower USD; ties share the mark). Conformance is not marked for the two GPT-6.1 tiers, which are at the ceiling. Tokens and seconds are in Table~\ref{tab:v9cost-full}.}
\label{tab:v9cost}
\footnotesize
\setlength{\tabcolsep}{4pt}
\input{generated/v9/tab-v9-matrix}
\end{table}

\paragraph{Cost and the single context.} The single context was never dominated, in any family, part or cost axis (tokens, seconds and USD). It was the cheapest cell in every family (Tables~\ref{tab:v9cost} and~\ref{tab:v9cost-full}), and its bootstrap probability of lying on the frontier was 1.00 in every family. With GPT-6.1, the cheapest parallel cell cost $\VnineSolUsdRatio$ times (sol) and $\VnineTerraUsdRatio$ times (terra) as much as the single context, at the same ceiling conformance. The preregistered verdict ``single context survives at the frontier'' is therefore \emph{yes} for both tiers. Under the frozen strict-dominance rule, cells that tie at 100\% never dominate each other. The pooled USD frontier of GPT-6.1-terra therefore contains all ten cells; for GPT-6.1-sol it contains SC, FUH, BUR, BSR and BSH.

\paragraph{Checklist arm.} The checklist arm did not beat the single context in any family. Across the five families (Holm over five), no HM difference was established. Within gpt-oss-20b alone (Holm over two), checklist minus single context was $\VnineGptOssHMDiff$ points (Holm $p=\VnineGptOssHMHolm$; $p=\VnineGptOssHMxHolm$ after Holm across families).

\paragraph{Spend.} The two GPT-6.1 tiers cost USD $\VnineUsdTotal$ in total (sol $\VnineUsdSol$, terra $\VnineUsdTerra$, including the pre-freeze smoke), under the preregistered cap of USD 400.

\subsection{Departures from the v9 plan}
\label{sec:v9-departures}
\begin{itemize}
\item \emph{Resumed Gemma-4-12B run.} On 2026-11-19 the Gemma-4-12B run stopped in the v6 part with a transport or I/O failure, not a data or prompt problem. At that point the v7 part was complete (360 of 360 workflows) and the v6 part had 227 complete, 1 failed and 132 not run. The plan says that such a failure stops the run with no silent retry. On 2026-12-02, before any v9 outcome had been inspected, the authors decided to resume the frozen launcher from its to-do list rather than start a new run. No frozen file, prompt, item or analysis changed, and the failed workflow counts as non-conformant. We flag the Gemma-4-12B results for this reason.
\item \emph{GPT-6.1-sol retries.} On 2026-11-19 expired provider credentials made every GPT-6.1-sol call fail, and the run halted. Four roots reached the preregistered limit of three executions. The run was resumed on 2026-11-26 under the same run identifier. The four roots count as system failures under G3: with one further failure, $\VnineSolSysFail$ of 1,080 test workflows ($\VnineSolGthree\%$), within the 5\% gate.
\item \emph{Local start delayed.} The frozen guard that keeps local runs from overlapping with other local jobs also counted the v9 remote runs as busy. Local families therefore started only after both remote runs had finished. This changed timing only.
\item \emph{Reserve family.} The switch from Nemotron-3-Nano to GLM-4.7-Flash followed the preregistered smoke-gate rule; it is listed here for completeness.
\end{itemize}

\subsection{Reading}
On these task sets, the interface choices that looked important in earlier layers made no difference larger than 10 points for both GPT-6.1 tiers and for gpt-oss-20b, and the three interface contrasts were equally bounded for Gemma-4-12B. The one family with differences, GLM-4.7-Flash, showed them only where its outputs hit the length limit. The single context stayed the cheapest design and was never dominated, and with GPT-6.1 it cost less than a fifth as much as the cheapest parallel cell. Three limits apply. The frontier tiers were at the ceiling, so equivalence there says that the interface did not matter on these tasks, not that it cannot matter on harder ones. The local families ran at 1k only. The five families are analyzed separately and are not pooled with each other or with earlier layers.

%% file: generated/v9/tab-v9-primary-rt.tex
\begin{tabular}{@{}lrrrrrl@{}}
\toprule
Contrast & $\Delta$ (pts) & $\pm$ SD & Holm $p$ & TOST Holm $p$ & Eq.\ bound & Decision \\
\midrule
\multicolumn{7}{@{}l}{\emph{GPT-6.1-sol (at ceiling)}} \\
SC $-$ FSR & +0.9 & -- & $1.000$ & $<0.001$ & 2.7 & equivalent \\
H1 full $-$ brief & -0.5 & -- & $1.000$ & $<0.001$ & 1.2 & equivalent \\
H2 reread $-$ handoff-only & +0.0 & $\pm$ 2.1 & $1.000$ & $<0.001$ & 0.7 & equivalent \\
H3$'$ structured $-$ summary & +0.0 & $\pm$ 2.1 & $1.000$ & $<0.001$ & 0.7 & equivalent \\
\midrule
\multicolumn{7}{@{}l}{\emph{GPT-6.1-terra (at ceiling)}} \\
SC $-$ FSR & +0.0 & $\pm$ 0.0 & $1.000$ & $<0.001$ & 0.0 & equivalent \\
H1 full $-$ brief & +0.0 & $\pm$ 0.0 & $1.000$ & $<0.001$ & 0.0 & equivalent \\
H2 reread $-$ handoff-only & +0.0 & $\pm$ 0.0 & $1.000$ & $<0.001$ & 0.0 & equivalent \\
H3$'$ structured $-$ summary & +0.0 & $\pm$ 0.0 & $1.000$ & $<0.001$ & 0.0 & equivalent \\
\midrule
\multicolumn{7}{@{}l}{\emph{gpt-oss-20b}} \\
SC $-$ FSR & +0.0 & $\pm$ 0.0 & $1.000$ & $<0.001$ & 0.0 & equivalent \\
H1 full $-$ brief & +2.8 & $\pm$ 13.1 & $0.878$ & $0.002$ & 6.6 & equivalent \\
H2 reread $-$ handoff-only & +0.7 & $\pm$ 7.3 & $1.000$ & $<0.001$ & 2.8 & equivalent \\
H3$'$ structured $-$ summary & +0.7 & $\pm$ 7.3 & $1.000$ & $<0.001$ & 2.8 & equivalent \\
\midrule
\multicolumn{7}{@{}l}{\emph{Gemma-4-12B}} \\
SC $-$ FSR & -8.3 & $\pm$ 22.4 & $0.118$ & $0.284$ & 13.9 & not established \\
H1 full $-$ brief & +2.1 & $\pm$ 10.6 & $0.517$ & $<0.001$ & 5.2 & equivalent \\
H2 reread $-$ handoff-only & +2.1 & $\pm$ 7.6 & $0.367$ & $<0.001$ & 4.2 & equivalent \\
H3$'$ structured $-$ summary & -0.7 & $\pm$ 16.6 & $0.903$ & $0.002$ & 5.6 & equivalent \\
\midrule
\multicolumn{7}{@{}l}{\emph{GLM-4.7-Flash}} \\
SC $-$ FSR & +16.7 & $\pm$ 37.8 & $0.025$ & $1.000$ & 27.8 & difference supported \\
H1 full $-$ brief & -13.9 & $\pm$ 23.5 & $<0.001$ & $1.000$ & 20.5 & difference supported \\
H2 reread $-$ handoff-only & -0.7 & $\pm$ 16.4 & $1.000$ & $0.003$ & 5.2 & equivalent \\
H3$'$ structured $-$ summary & -1.4 & $\pm$ 29.2 & $1.000$ & $0.110$ & 9.4 & not established \\
\bottomrule
\end{tabular}

%% file: generated/v9/tab-v9-matrix.tex
\begin{tabular}{@{}lrrrrrrr@{}}
\toprule
 & \multicolumn{5}{c}{Joint conformance (\%)} & \multicolumn{2}{c@{}}{USD per workflow} \\
\cmidrule(lr){2-6}\cmidrule(l){7-8}
Cell & GPT-6.1-sol & GPT-6.1-terra & gpt-oss-20b & Gemma-4-12B & GLM-4.7-Flash & GPT-6.1-sol & GPT-6.1-terra \\
\midrule
SC & 100.0 & 100.0 & \best{100.0} & 87.5 & 79.2 & \best{0.028} & \best{0.013} \\
\midrule
FUR & 99.1 & 100.0 & 97.2 & \best{97.2} & 75.0 & 0.166 & 0.075 \\
FUH & 100.0 & 100.0 & 97.2 & 93.1 & 69.4 & \second{0.162} & \second{0.072} \\
FSR & 99.1 & 100.0 & \best{100.0} & \second{95.8} & 62.5 & 0.178 & 0.078 \\
FSH & 99.1 & 100.0 & \second{98.6} & 94.4 & 66.7 & 0.170 & 0.074 \\
BUR & 100.0 & 100.0 & 95.8 & 94.4 & 77.8 & 0.218 & 0.092 \\
BUH & 99.1 & 100.0 & 95.8 & 93.1 & \second{81.9} & 0.210 & 0.089 \\
BSR & 100.0 & 100.0 & 95.8 & 93.1 & \best{84.7} & 0.203 & 0.085 \\
BSH & 100.0 & 100.0 & 94.4 & 91.7 & \best{84.7} & 0.197 & 0.081 \\
\midrule
CHK & 99.1 & 100.0 & 91.7 & 94.4 & 79.2 & 0.213 & 0.091 \\
\bottomrule
\end{tabular}

%% file: sections/10-discussion.tex
\section{Interpretation and Evidence Boundaries}
\label{sec:discussion}
\subsection{What has to survive a handoff}
The retained object is a relation and its applicability, not just a list of individually permissible choices. This matters when a child proposal is valid under one completion and the merger supplies another. Source and entity bindings make the condition interpretable in the current request; they do not make a false premise true. An implementation can preserve the same semantics by explicit condition return, complete-request recovery, or a shared constraint representation. The study is format-neutral about these choices.

The distinction between hard feasibility and ordinal quality is equally important. A repaired tuple can obey all prohibitions while using a value ranked worse under the final trigger context. Conversely, a preferred tuple can violate a hard restriction. The endpoints keep these outcomes separate, and quality attainment uses the same predeclared feasible quality set for every method rather than a method-dependent success subset.

\subsection{Reading the confirmatory results}
The H1 reversal, which holds within the cut-2 pairs but weakens to inconclusive when the merger-level comparison is completed post hoc ($-4.0$ pooled), has a plausible mechanism that we did not test: an orchestrator brief acts as a distractor filter. The per-length split, which is post hoc, places the effect mainly at 8k, where full-request workers must read hundreds of declared non-binding sentences. Full-request workers also produce longer outputs, which caused most of Llama's truncations. The structured-handoff advantage reflected a manipulation failure for Qwen3. It was small and inconclusive for Llama, and it reversed with genuine summaries in the extension layer (Section~\ref{sec:v5}). Taken together with the single-context frontier, the results suggest that in the confirmatory bank the interface losses of parallel delegation were not repaid by conformance. The later layers qualify this. With Qwen3.6-35B-A3B every structured parallel cell was more conformant than the single context (Section~\ref{sec:v5}), and on the fresh roots the best parallel cell was 15.3 and 13.9 points more conformant (Section~\ref{sec:v8}). In both cases the single context remained the cheapest arm, so it was never dominated, but it was not the most conformant one. Whether parallelism repays these losses in latency remains open.

\subsection{What the five new models add}
The v9 layer changes the type of evidence. Earlier layers could only report that an interface effect was not significant or changed sign. With an equivalence margin, v9 can state an upper bound: on the fresh roots, the interface choices make no difference larger than 10 points for both GPT-6.1 tiers, gpt-oss-20b and (for the three interface contrasts) Gemma-4-12B. The large effects that Qwen3-8B showed on the same roots (H1 $\VnineQwenHODiff$, H3$'$ $\VnineQwenHTpDiff$ in a post hoc re-analysis) did not appear in any of the new models. The one exception, GLM-4.7-Flash, again points to the instrument: its differences sit in the cells whose long outputs hit the length limit, and they shrink below 5 points under the truncation bound. Two cautions keep this from being a general claim. The GPT-6.1 tiers were at the ceiling, so these tasks may be too easy to separate interfaces for frontier models; harder banks could still show effects. And the bounds hold for these six lineages and three domains, not for other task distributions.

\subsection{The appropriate incremental claim}
Whole-request checking and finite constraint search already supply powerful protection (Section~\ref{sec:finite}). A condition interface does not establish a new algorithmic advantage simply because it outperforms concatenation or an incomplete checker. Capability matching makes the remaining research question precise: can selective condition retention, extraction, or scoped repair improve the quality--cost frontier relative to complete-request recovery with the same information and search opportunities? Answering it requires actual messages and inference costs, not the finite input-byte unit.

The current global profiles deliberately expose their shared kernels. Their equality is an interpretable control result, not a reason to remove a strong comparator. The finite study supplies a verified reference behavior and an assay that a subsequent language experiment can use without confusing an objective difference with an interface effect.

\subsection{Validity and applicability}

\begin{table}[t]
\caption{Threats to validity for the confirmatory study and the later layers, mitigations fixed in advance, and residual risk.}
\label{tab:threats}
\footnotesize
\begin{tabularx}{\linewidth}{@{}p{.22\linewidth}YY@{}}
\toprule
Threat & Mitigation & Residual risk \\
\midrule
Authored, fictional request bank & Held-out lineages and domains unseen in development; separate TravelPlanner variant track & Natural requests may combine conditions differently \\
Distractor realism & Declared non-binding distractors, including out-of-scope near-miss conditions; source sentences verbatim and in order & Real long requests contain relevant noise \\
Length differs by tokenizer & Nominal levels; per-family token counts measured (not used as a covariate) & Levels are not identical across families \\
Parser leniency & One shared non-gold parser for every arm; strict-parser sensitivity and strict pass rates reported & Under the strict parser H2 reverses; Llama's 8k strict pass rates are low \\
Handoff-form manipulation & Identical worker instructions per form & Qwen3 summary workers returned bare assignments, so its summary cells test a near-empty handoff \\
Truncation & Counted as failure (ITT); bounds reported & Pooled and Llama H1 are not robust to the bounds; nor are the two v9 GLM-4.7-Flash differences \\
Single sample per workflow & Local models at temperature 0, seed 0; the Codex frontier calls expose no temperature or seed control; no sampling-variance claims & Effects may differ under sampling \\
Model tiers & v3: two 8B families; v5 adds Qwen3.6-35B-A3B and GPT-5.6-luna; v9 adds GPT-6.1-sol, GPT-6.1-terra and three local families from other vendors & GPT-5.6-luna and GPT-6.1 at the ceiling; GPT-5.6-luna contrasts reflect orchestrator protocol compliance; v9 local families at 1k only \\
36 base-root clusters & Cluster bootstrap; minimum detectable effect (MDE) of about 11--13 points stated in the preregistration & Small effects remain undetected \\
Multiple contrasts & Holm correction over H1--H3; descriptive tables outside the family & Secondary patterns are hypothesis-generating \\
Pilot-informed design & Pilot may change only the throughput cut; one disclosed pilot-informed instrument fix (v3) on development data & Reduced cells under cut 2; the instrument was revised once \\
Runtime drift or interruption & 12-call identity gate per launch; fingerprint checks; speed-only retry policy (v3: one attempt per family) & v9: two halted runs were resumed from their to-do lists (Section~\ref{sec:v9-departures}) \\
Ceiling at the frontier & v9 pre-declared a ceiling flag and equivalence tests & Equivalence at the ceiling does not show that interfaces cannot matter on harder tasks \\
\bottomrule
\end{tabularx}
\end{table}
Table~\ref{tab:threats} lists the threats that the confirmatory design addresses in advance and the risk each leaves.

The task bank contains six authored structural lineages with small Boolean domains. Business labels provide concrete explanations but not independently sampled enterprise environments. Development outcome frequencies describe this bank only. The global search enumerates the complete finite space; larger domains require separately measured bounded search, and an uncompleted search cannot be labeled infeasible. Current exceptions are authored into scoped relations: the study does not evaluate natural-language exception extraction or automatic priority resolution. The three independent root sets (v5, v6 and v7) are new instances of the same six lineages, not new lineages. The meta-analysis was run on Qwen3-8B only, at the 1k level only; v9 reused the v6 and v7 roots for five other models but does not pool them. With $k=3$, $\tau^2$ and $I^2$ are imprecise, so the heterogeneity verdicts are evidence of strong between-set variation, not precise estimates of it.

The preference endpoint is the absence of a permitted strict single-variable improvement under the declared finite profile. It is not a cardinal utility, a complete human preference ranking, or a claim about implicit wishes. Opposing active statements can produce incomparable alternatives; the finite evaluator preserves this relation rather than resolving normative ambiguity with weights. Improvement cycles are explicitly diagnosed. Whether the visible request itself needs clarification is a separate language/semantic-review question.

Independent Python validation is a separate implementation within this research project. It strengthens implementation checking through raw-event reconstruction and directed mutations, but it is not an external replication or a deployment certificate. Hashes detect changes; semantic reconstruction checks meaning. Neither replaces natural-language review, real model execution, or an appropriately scoped external task study.

\subsection{Privacy, authorization, and release}
All reported task instances are fictional. No private product architecture, enterprise credentials, customer records, or unpublished internal workflow implementation is an input to the study. Published literature and the license-qualified external utility have explicit provenance. The research mechanism concerns whether a proposed plan satisfies a current authorized specification; it does not turn a favorable preference into permission to execute an action.

Artifacts are available from the authors on request; availability statements describe only those materials, not a promised public repository. Each model layer (Sections~\ref{sec:confirmatory}--\ref{sec:v9}) is reported from its own frozen evidence; later layers were separately preregistered and add to, rather than replace, earlier ones.

%% file: sections/11-conclusion.tex
\section{Conclusion}
We asked which handoff-interface choices preserve conditional requirements in parallel delegation. Over seven preregistered layers, the answers are the following (Table~\ref{tab:survives}).

\emph{Instrument artifacts.} A GPT-5.6-luna orchestrator that answered instead of delegating produced that model's contrasts, and empty Qwen3 summaries produced the 17-point confirmatory structured-over-summary effect. The two Qwen3 confirmatory effects (brief over full, structured over summary) were inflated or distorted by empty summaries and truncation. They are not purely artifacts, however. Re-measured with genuine summaries and little truncation on fresh roots, they remained large: brief beat full by 19.8 points in v6, and structured beat summary by 11.5 in v6 and 21.5 in v7. Their direction changed from one root set to the next (Table~\ref{tab:survives}).

\emph{A strong single-context baseline.} A single-context agent was never dominated on conformance and cost. It was the cheapest arm everywhere, and a checklist interface designed to beat it never did. \SCconclusion

\emph{Interface effects do not replicate.} Rereading the original request at merge helped Qwen3-8B on the original roots, consistently across a fixed-handoff replay and the uncut factorial. On 36 fresh roots the benefit shrank to $+2.4$ points and was not significant. On the fresh roots, visibility and handoff form were significant in directions opposite to the v5 estimates on the original roots. A third root set and a preregistered meta-analysis made this precise.
\begin{itemize}
\item No pooled interface effect was significant.
\item Visibility and handoff form varied between root sets by 12--14 points (SD), more than their pooled means.
\item Rereading was small but consistent ($+3.9$ points, $I^2=0\%$). It is the only candidate effect, and it needs more root sets to confirm.
\end{itemize}
None of the interface effects we tested generalized under the pre-specified rule.\MthirtyfiveConclusion

\emph{Bounded at the frontier and on most new models.} The last layer (v9) replaced ``not significant'' with an equivalence bound. On the fresh roots, every primary contrast was within $\pm 10$ points for GPT-6.1-sol, GPT-6.1-terra and gpt-oss-20b, and the three interface contrasts were within $\pm 10$ points for Gemma-4-12B. GLM-4.7-Flash was the only model with differences, and both came from its full-visibility structured cells, where many outputs hit the length limit. The single context was never dominated for any of the five models, and with GPT-6.1 it cost less than a fifth as much as the cheapest parallel cell at the same ceiling conformance.

For practitioners, the study supports starting from a single context, especially with strong models, treating interface recommendations derived from one request set with caution, and measuring truncation, format compliance and protocol compliance before attributing differences to the interface. For researchers, it shows how preregistered layers can expose artifacts that a single confirmatory run would have reported as findings.

Since the between-set SD is larger than most pooled effects, an interface comparison needs many independent request sets, and should report heterogeneity, before it can support a recommendation. The fixed-bundle solver track and stage-level causal attribution remain open. The finite reference and all frozen evidence are available from the authors on request.

%% file: sections/05-method.tex
\section{Condition Preservation and Joint Repair}
\label{sec:method}
This appendix and the next three give the finite reference summarized in Section~\ref{sec:finite}: the method (this appendix), its verification obligations (Appendix~\ref{app:properties}), the study design (Appendix~\ref{sec:design}) and the results (Appendix~\ref{sec:results}).
\subsection{Represent only what has semantic work to do}
The interface associates a requirement with its source, hard/soft type, variables, trigger, scope, and explicitly compiled current exception. These fields support interpretation; the number of fields and syntactic schema conformance are not correctness measures. The reported finite implementation receives authored relations and records their identities. It neither extracts factors from text nor selects which factors to transmit. Its checking kernel evaluates the full relation rather than independent allowed-value lists, with proposal assumptions retained for audit.

The language extension must retain unresolved triggers until facts or clarification resolve them. It can recover information by rereading or chunking the original request; the complete-request control must have the same options and accounting. These are protocol requirements, not measured finite operations. In the finite layer, the exact authored specification is shared and all triggers have defined Boolean semantics. Preference gain never replaces authorization.

\subsection{Check the actual tuple}
After receiving proposals, the merger binds them to the same request and entities, verifies completeness, and checks all applicable hard relations on the actual combined assignment. Explicitly relied-on assumptions are discharged against that assignment. Conditional preference comparisons use the final trigger context. An apparently sound local ranking is not reused when another branch changes its context.

\begin{enumerate}
\item Read the current request, common facts, role variables, and available candidate values; charge the visible input.
\item Preserve or recover every applicable cross-branch factor and each premise relied on by a local proposal.
\item Assemble the tuple without deleting required branches; check the actual hard relations and premise bindings.
\item If necessary, search the common edit space for a hard-feasible repair and record the violated conditions and changed variables.
\item If preference selection is enabled, compare feasible alternatives under the same conditional relation as its capability-matched control.
\item Recheck the final tuple and return completion or a typed failure. A legal draft or clarification is not a completed task.
\end{enumerate}

The procedure separates interpretation, coverage, actual-tuple checking, and repair. The candidate uses the same enumeration and repair primitives as strong controls. A performance difference must therefore arise from a measured selection or information-management difference, not from withholding search opportunities from a control.

\subsection{Repair objectives are not interchangeable}
Let $y_0$ be the initial tuple. A finite minimum-repair objective is
\begin{equation}
\begin{gathered}
\min_{y\in\Feas}\Delta(y,y_0),\\
\Delta(y,y_0)=\sum_{x\in X}\mathbf{1}[y(x)\ne y_0(x)].
\end{gathered}
\label{eq:repair}
\end{equation}
Ties use the prospectively fixed enumeration order. This objective preserves the number of local decisions, not necessarily ordinal preference quality. The reported preference-selecting profile chooses the first member of $Q$ in that same enumeration order; it does not subsequently minimize changes to $y_0$. It is compared with a control that has exactly that capability. Comparing preference selection only against feasibility or minimum-change repair would attribute an objective difference to an algorithm.

All controls can replace local choices or reconstruct the full tuple within the same finite candidate space. Their feedback comes from the visible specification, not an offline gold oracle. The language extension separates a shared non-gold parser track from end-to-end extraction, where each method's extraction errors and costs remain observable. A parsed condition is not repaired using hidden labels solely for the candidate.

\subsection{Complexity and communication}
For $n$ finite variables with domain sizes $d_1,\ldots,d_n$, exhaustive enumeration can inspect $\prod_i d_i$ assignments. Checking an assignment depends on expression size and relation scope. The implementation records whole-condition visits and assignment checks as well as serialized input bytes. These are transparent finite-work units, not floating-point operation counts, actual model tokens, or billed fees.

Retaining a relation can increase message size while avoiding later reconstruction. Cached full-request access can make rereading cheaper. No universal communication advantage follows from the procedure. A practical advantage must appear on a quality--cost frontier with actual receive multiplicity, caching, search, failed attempts, and repair included.

%% file: sections/06-properties.tex
\Needspace{10\baselineskip}
\section{Conditional Properties and Verification Obligations}
\label{app:properties}
\begin{proposition}[Finite joint soundness]
Suppose the hard specification is complete for the declared task, variable and entity bindings are correct, all local contract checks pass, all applicable cross-branch relations and relied-on assumptions pass on the complete assignment $y$, and the delivered assignment is exactly $y$. Then $y$ satisfies the declared hard specification. If all necessary task obligations are also discharged, it is a hard-complete outcome.
\end{proposition}
\begin{proof}
Every applicable hard requirement is either checked within a local contract or checked as a cross-branch relation, under the stated complete coverage. Binding correctness makes each check refer to the actual corresponding values. Since every such check passes, the conjunction defining Equation~\eqref{eq:feasible} is true. Delivery equality prevents a different unverified tuple from replacing $y$. Completeness of obligations is a separate premise, not a consequence of the truth of the conjunction.
\end{proof}
The proposition specializes established constraint and compositional reasoning~\cite{R04,R06}. Its coverage and delivery premises are verification obligations: source references alone do not establish them. The property applies to a fixed assignment; actual execution additionally needs protection against changes after checking.

\paragraph{Quality evaluation invariant.}
A delivered assignment in $Q$ has no hard-feasible strictly improving single-variable change under the implemented conditional statements, directly by Equation~\eqref{eq:quality}. This specifies the quality flag using established ordinal semantics~\cite{R02}, without implying a unique optimum, cardinal utility maximization, or optimality for preferences absent from the profile.

Verification targets the premises rather than only the output hash. Tests remove a hard condition, enlarge an exception, substitute a trigger, omit a required variable, change a returned tuple after checking, or hide a failed assignment. A structurally separate Python implementation reconstructs finite truth and costs. Mutation testing uses rehashed altered records so that a semantic rejection cannot be attributed merely to a stale digest. Passing a finite mutation set is not a general error-detection rate.

%% file: sections/07-study-design.tex
\section{Finite Reference Study Design}
\label{sec:design}
\subsection{Evidence layers and task provenance}
The reported layer is a deterministic finite development study. Three fictional domains---procurement, customer quotations, and project scheduling---instantiate six structural families with two variants each. The resulting 36 request roots are authored test cases, not 36 independently sampled users or businesses. The six structural lineages are the top-level relatedness groups; changing an entity name or amount does not create another independent family.

The families cover a binary hard exclusion, a conditional soft ordering, a higher-order restriction, entity/scope binding, a current-request exception, and an independent negative control. Before method outcomes are observed, the fixed bundles are checked for branch-level extendability and for at least one joint feasible solution. Already-valid interacting bundles remain in the panel. Main tasks and deliberately invalid or budget-insufficient diagnostics have separate denominators. The panel can exhibit a failure mechanism but cannot estimate its population prevalence.

The methods receive the same exact structured specification, finite candidate domains, initial tuple, and allowed edits. Hidden qualification and quality labels are used only for offline scoring. The shared exact specification does not count as successful natural-language extraction. The task text supports handoff preparation, while a task-specific semantic review is required before treating it as an end-to-end language benchmark.

\subsection{Controls and capability matching}
Mechanical concatenation, local-only checks, and pairwise-only checks are diagnostic arms. Strong arms include complete-request checking with repair, joint CSP search, assumption checking with general repair, and exact finite minimum repair. Conditional preservation is compared with a preference-search control sharing the same conditional relation, candidate search, repair opportunities, and work limits. No arm is called a native reproduction of PMC, DPPM, RGH, or ATLAS.

The complete-request arm can reconstruct the full assignment rather than merely reject the initial tuple. All arms use the same finite editing language. Preference search and minimum repair have different objectives; their comparison is descriptive, while the matched preference-search arm controls that objective difference. Nine recorded configurations represent seven computational behavior groups, not nine independent algorithms. Complete-request checking and matched CSP share the first-feasible implementation. Conditional preservation and matched preference search share the non-dominated search implementation; only an explanatory factor-preservation event differs. The assumption-audit configuration checks the initial premises and then uses ordinary hard-feasibility repair, returning no reliance on those premises. It is not an implemented assumption-guided repair algorithm.

\subsection{Whole-workflow accounting}
Two main budget profiles bound serialized visible input bytes, candidate checks, whole hard/assumption condition visits, and preference comparisons. They permit strong controls to read the full request and specification. Input bytes are not converted to token or currency estimates. Failed checks, revalidation, alternative search, and final output remain in the trace. CPU measurements, if recorded, are implementation diagnostics and are not claimed to represent model latency or parallel speedup.

The runner creates a new evidence root, freezes the task bank, source and contract, and retains every assigned record. A manuscript build cannot start a run. A corrected implementation uses a new evidence version rather than replacing a failed root. The source and output digests establish provenance; the separate semantic checks establish what the events and final assignment mean.

\subsection{Endpoints and analysis units}
For task $t$ and method $a$, let $C_{ta}$ indicate complete hard feasibility and let $V_{ta}$ indicate a delivered hard violation. The quality endpoint is
\begin{equation}
A_{ta}=\mathbf{1}[C_{ta}=1\ \land\ y_{ta}\in Q_t].
\label{eq:attainment}
\end{equation}
All assigned main tasks remain in the completion and attainment denominators. Rejection, timeout, budget exhaustion, missing variables, and a merely valid draft are not completions. A method's soft score among its own successful outputs is descriptive because that subset is method-dependent. It cannot replace Equation~\eqref{eq:attainment}.

Fixed-bundle merge failures are measured only on bundles qualified before methods run. In a future end-to-end layer, local validity is a post-treatment variable and its subset cannot determine the primary method ranking. Results are paired by the same root and budget; variants and domains remain nested within their structural lineage. The current finite panel reports exact descriptive outcomes rather than a confidence interval for a population of users. A model confirmation study must specify its independent sampling unit and precision before looking at test outcomes.

%% file: sections/08-results.tex
\section{Finite Development Results}
\label{sec:results}
\subsection{Evidence closure and exact denominators}
The create-only development record contains 36 main roots, nine configurations, and two budgets: 648 main assignments, plus 36 assignments on four typed diagnostics. All 684 records are present and were independently reconstructed from the frozen tasks, source, and raw events. The six structural families, rather than the 648 repeated method/budget assignments, describe the bank's top-level relatedness. The main roots are locally extendable and jointly solvable; 24 initial tuples are hard-feasible and 12 are not.

Eighteen roots have declared preference statements. The other 18 have $Q=\Feas$, so their quality attainment restates hard completion. Table~\ref{tab:outcomes} retains the all-root endpoint and separately reports the fixed preference-statement subset. Within that subset, only the conditional-order family changes a ranking with another variable's context; unconditional orderings in the other families are not additional evidence of a conditional trigger effect.

\FiniteEndpointTable

\subsection{Coverage of the actual joint tuple}
Concatenation delivers all initial tuples, including 12 hard violations. Local-only checking has the same hard outcomes because it skips the relevant cross-branch relations, despite having received them in the common input. Pairwise-only checking rejects nine initial tuples but delivers three violating tuples in the three-change restriction family. Its 27 delivered outcomes contain 24 hard-complete assignments. Rejection and violation are not pooled into a successful completion.

The complete-request/first-feasible profile achieves hard completion on all 36 roots. Its matched CSP alias has identical assignments, outcomes, and costs. The assumption-audit profile has the same final choices and adds premise-checking work; it relies on the full hard specification at delivery rather than using its audited assumptions as facts. Exact minimum-change repair and both preference-selecting configurations also achieve 36 hard completions. These are finite coverage and search results, not measurements of natural-language information loss or model collaboration.

\subsection{Preference objectives and unnecessary changes}
Complete-request first-feasible search reaches $Q$ on 30 of 36 roots, including 12 of the 18 preference-statement roots. Exact minimum-change repair reaches $Q$ on 27 of 36, including nine of the 18 preference roots. For a hard-invalid binary-exclusion tuple $(1,1)$, for example, minimum-change repair selects $(0,1)$ in the fixed enumeration tie-break while first-feasible search selects $(0,0)$. The authored local orderings prefer the latter. A smaller edit set and higher ordinal quality are different objectives.

Both non-dominated-search configurations reach $Q$ on all 36 roots and all 18 preference roots. Their assignments, endpoints, and four work dimensions are exactly equal. The additional factor-preservation event therefore establishes audit visibility, not an incremental search or communication benefit.

The prequalified positive controls show another distinction. Non-dominated search changes 15 of the 24 initially hard-feasible tuples, affecting 33 variables in total. Nine changed roots already belonged to $Q$; their changes arise from the fixed lexicographic selection rather than a necessary quality repair. There is no quality degradation on those initially attained controls, but the changes are gratuitous under the measured hard and ordinal endpoints. The first-feasible and exact minimum-change profiles preserve all initially feasible tuples. A future preservation policy must separately specify how it values edits among quality-equivalent plans.

We therefore added one such policy as a separate create-only root that leaves the frozen record untouched. Lexicographic minimal-edit-within-$Q$ repair keeps hard feasibility first, then membership in $Q$, then the smallest number of changed variables relative to the frozen tuple, and finally the fixed enumeration order. It uses exactly the same candidate checks, whole-hard visits, and preference comparisons as non-dominated search under both budgets. It reaches $Q$ on all 36 roots and all 18 preference roots. Among the 24 initially feasible controls it changes only the six whose initial tuple lies outside $Q$, nine variables in total instead of 33, and it changes none of the 18 controls already in $Q$. Across all 36 roots it changes 24 variables, compared with 72 for non-dominated search. The Python checker independently recomputes $Q$, the expected selection, and every endpoint for all 288 assignments of this root. The result removes the gratuitous edits; it is an objective specification, not evidence of a communication benefit.

\subsection{Work, budgets, and diagnostic failures}
\FiniteCostTable
All groups read the same aggregate 74,532 UTF-8 input bytes. Relative to first-feasible global checking, the preference-selecting profile uses 300 additional candidate checks, 510 additional whole-hard visits, and 144 preference comparisons per budget across 36 roots. These counts reflect exhaustive enumeration and the extra selection objective. The capability-matched preference control incurs the same work. Both main budgets are nonbinding on this small bank, and their outcomes and costs are equal; they do not demonstrate a budget-constrained efficiency frontier.

The four diagnostic roots are kept outside the feasible main denominator. On the genuinely unsatisfiable root, all six global configurations return \texttt{infeasible}; concatenation delivers a hard violation, and the local/pairwise diagnostics reject. On the deliberately bad-local bundle, the six global configurations repair to hard-feasible tuples, while concatenation violates and the incomplete diagnostics reject. Such a bundle is not eligible for the locally extendable main panel. An unsupported expression is rejected as \texttt{invalid\_input} by all configurations, with its read bytes retained; it is a schema diagnostic, not a language-ambiguity or clarification experiment. The insufficient-input-budget root yields nine \texttt{budget\_exhausted} outcomes before the read operation is charged. This finite accounting behavior does not estimate the real cost of a failed inference request.

\subsection{Independent reconstruction and mutations}
The Python implementation rebuilds the feasible set, conditional improvement relation, local qualification, whole trace protocol, final output, and each charged operation. It independently verifies the two pairs of behavioral aliases and the 18/24 fixed subdenominators. Source and raw-file digests bind the record; separate semantic checks reject an altered condition or assignment even after its digest is updated.

Forty directed mutations are tested on temporary copies. They include deleted tasks or failures, duplicated assignments, transferred scope/exception, changed preference trigger/order, restricted edits, removed checks together with their costs, substituted delivery after final checking, a hidden gold payload, and truncated or duplicate events. All 40 pass the rehash layer and are then rejected by semantic validation. This establishes detection of these specified mutations, not a general detection rate or external replication. The independent record and table generator preserve the exact task-level results used in this manuscript.

%% file: sections/a-reproduction.tex
\section{Reproduction and Interface Details}
\label{app:reproduction}
\subsection{Evidence identity and commands}
The materials contain the full finite record and its source closure. The development manifest begins with SHA-256 \texttt{5dd6fa828e7c5c30}; the frozen source-closure digest begins with \texttt{3100a35833f9f285}. Complete digests, per-file digests, all assigned records, and raw event files are in the manifest. These identifiers refer to the same record reconstructed by the separate checker, not to a public registration.

The finite implementation needs Node.js built-ins and Python's standard library. From the paper root, the principal commands are:
\begin{quote}\small
\texttt{node --test tests/mechanism.test.mjs}\\
\texttt{python3 -B -m unittest discover -s validation}\\
\texttt{node artifact/run.mjs --development NEW\_ABSOLUTE\_ROOT}\\
\texttt{python3 -B validation/verify\_evidence.py ROOT}\\
\texttt{python3 -B validation/mutation\_audit.py ROOT}
\end{quote}
The collection directory must not exist. Migration validation uses the frozen source rather than requiring an unchanged author workstation. Reports are created outside the evidence root so that the root's manifest remains a complete, immutable file closure. Reproduction does not invoke a model or a service.

Manuscript tables are generated from the independently reconstructed report after revalidating it with the frozen checker. The generator checks the manifest identity, behavioral aliases, per-budget equality, and fixed subdenominators before emitting the TeX tables. A manuscript build uses these verified assets; it does not implicitly collect a new experiment.

\subsection{Finite operators and scopes}
The expression profile supports Boolean truth, equality, upper bounds, negation, conjunction, disjunction, implication, and a sum bound. Integer sums use exact arithmetic. Unknown operators, duplicate fields, missing variables or obligations, enlarged scope, and source quotes absent from the request are rejected. A hard rule binds its request, referenced variables, and entities; a preference additionally binds its trigger and ranked variable. A trigger cannot reference its own target variable.

Variables and domains have a prospectively fixed enumeration order. First-feasible search preserves a legal initial tuple; otherwise it enumerates until finding a legal replacement. Minimum-change search enumerates all candidates, minimizes the number of changed variables, and retains enumeration order for ties. Preference search enumerates all feasible candidates and permitted single-variable comparisons, then takes the first member of $Q$. The two aliases of this last kernel differ only in explanatory logging.

The current-order exception fixture compiles the permitted order into a relation and preserves the other order's prohibition. It tests this scoped relation, not priority parsing, future-request persistence, or an exception learner. Likewise, the unsupported-expression fixture tests schema refusal rather than three-valued reasoning about an unresolved natural-language request.

\subsection{Event and budget reconstruction}
Events have consecutive sequence numbers, a kind, and a payload. Start/input events bind the exact task and common budget. Charges precede candidate, hard/assumption, and preference operations. Selection and final events bind the actual delivered assignment. A denied operation records its requested work without claiming that it ran or charging it as performed. Full global configurations recheck every hard relation on the final tuple; diagnostic partial-check configurations remain identifiable as such.

The standard budget vector is $(65{,}536,256,4{,}096,4{,}096)$ for input bytes, candidate checks, whole hard/assumption visits, and preference comparisons. The generous vector doubles each component. A whole-expression visit is one declared finite-work unit, not a count of AST nodes or hardware instructions. Offline bank qualification is research preparation, not an online feedback operation supplied free to a single method. Actual language-model costs belong to Section~\ref{sec:models}'s separate protocol.

\subsection{Availability and external provenance}
The finite reference implementation, the frozen evidence records, the independent checker, and the preregistered collection, parsing, and scoring tooling are available from the authors on request. The materials contain no customer data or production code.

External-source qualification freezes a MIT-licensed TravelPlanner format utility and its license at an identified upstream commit. The TravelPlanner query data are by Xie et al.~\cite{R10} and are used under the Creative Commons Attribution 4.0 license (\url{https://creativecommons.org/licenses/by/4.0/}) from the authors' Hugging Face release (osunlp/TravelPlanner, revision \texttt{8736504e}), pinned by per-file hashes. Conditional variants derived from these queries are modifications made by the present authors; they are labeled as such and reported separately from unmodified tasks. Hash and static syntax checks succeeded. Neither the upstream utility nor the native TravelPlanner evaluation was executed; the adapted queries were run only in the v5 TravelPlanner track (Section~\ref{sec:v5}) and scored by our finite scorer. Native external outcomes and author-added conditional variants cannot substitute for each other's evidence.

%% file: sections/b-v9-cells.tex
\section{v9 Cell Results}
\label{app:v9}
Table~\ref{tab:v9cost-full} lists, for every v9 family and cell, the pooled joint conformance, the mean whole-workflow tokens, the mean USD (GPT-6.1 tiers only) and the mean wall-clock seconds per workflow. Tokens are counted within a family and are not comparable across families. The frozen analysis outputs also contain each part separately, the per-axis Pareto sets, the bootstrap stability of the single context on the frontier, the manipulation checks, the 8k $-$ 1k level effect for the frontier tiers and the retest agreement.

\begin{table}[h]
\caption{v9 conformance and cost per family and cell (pooled over parts; re-typeset from the frozen output). Within each family and column, \best{best} and \second{second best} (higher conformance; lower tokens, USD and seconds; ties share the mark). Conformance is not marked for the two GPT-6.1 tiers, which are at the ceiling. ``--'' = no USD price (local model).}
\label{tab:v9cost-full}
\footnotesize
\input{generated/v9/tab-v9-cost-rt-a}
\end{table}

\begin{table}[h]
\caption*{Table~\ref{tab:v9cost-full} (continued).}
\footnotesize
\input{generated/v9/tab-v9-cost-rt-b}
\end{table}

%% file: generated/v9/tab-v9-cost-rt-a.tex
\begin{tabular}{@{}llrrrr@{}}
\toprule
Family & Cell & Conf.\ (\%) & Tokens & USD & Seconds \\
\midrule
GPT-6.1-sol & SC & 100.0 & \best{12,464} & \best{0.028} & \best{7} \\
 & FUR & 99.1 & 59,543 & 0.166 & \second{71} \\
 & FUH & 100.0 & \second{56,625} & \second{0.162} & \second{71} \\
 & FSR & 99.1 & 61,354 & 0.178 & 87 \\
 & FSH & 99.1 & 58,063 & 0.170 & 86 \\
 & BUR & 100.0 & 66,862 & 0.218 & 112 \\
 & BUH & 99.1 & 63,356 & 0.210 & 112 \\
 & BSR & 100.0 & 65,618 & 0.203 & 110 \\
 & BSH & 100.0 & 62,435 & 0.197 & 115 \\
 & CHK & 99.1 & 65,096 & 0.213 & 124 \\
\midrule
GPT-6.1-terra & SC & 100.0 & \best{12,272} & \best{0.013} & \best{4} \\
 & FUR & 100.0 & 57,666 & 0.075 & 33 \\
 & FUH & 100.0 & \second{54,384} & \second{0.072} & \second{32} \\
 & FSR & 100.0 & 58,276 & 0.078 & 39 \\
 & FSH & 100.0 & 54,937 & 0.074 & 37 \\
 & BUR & 100.0 & 62,299 & 0.092 & 47 \\
 & BUH & 100.0 & 59,193 & 0.089 & 47 \\
 & BSR & 100.0 & 60,816 & 0.085 & 46 \\
 & BSH & 100.0 & 57,411 & 0.081 & 46 \\
 & CHK & 100.0 & 60,834 & 0.091 & 53 \\
\midrule
gpt-oss-20b & SC & \best{100.0} & \best{1,626} & -- & \best{7} \\
 & FUR & 97.2 & 9,144 & -- & 45 \\
 & FUH & 97.2 & 8,173 & -- & 42 \\
 & FSR & \best{100.0} & 10,267 & -- & 61 \\
 & FSH & \second{98.6} & 9,174 & -- & 60 \\
 & BUR & 95.8 & 6,855 & -- & 39 \\
 & BUH & 95.8 & 5,890 & -- & \second{37} \\
 & BSR & 95.8 & 6,920 & -- & 45 \\
 & BSH & 94.4 & \second{5,881} & -- & 43 \\
 & CHK & 91.7 & 8,575 & -- & 68 \\
\bottomrule
\end{tabular}

%% file: generated/v9/tab-v9-cost-rt-b.tex
\begin{tabular}{@{}llrrrr@{}}
\toprule
Family & Cell & Conf.\ (\%) & Tokens & USD & Seconds \\
\midrule
Gemma-4-12B & SC & 87.5 & \best{1,293} & -- & \best{4} \\
 & FUR & \best{97.2} & 7,385 & -- & 52 \\
 & FUH & 93.1 & 6,453 & -- & 53 \\
 & FSR & \second{95.8} & 8,877 & -- & 98 \\
 & FSH & 94.4 & 7,961 & -- & 97 \\
 & BUR & 94.4 & 5,218 & -- & 47 \\
 & BUH & 93.1 & \second{4,281} & -- & \second{45} \\
 & BSR & 93.1 & 6,397 & -- & 86 \\
 & BSH & 91.7 & 5,473 & -- & 81 \\
 & CHK & 94.4 & 7,119 & -- & 106 \\
\midrule
GLM-4.7-Flash & SC & 79.2 & \best{1,199} & -- & \best{3} \\
 & FUR & 75.0 & 7,183 & -- & 34 \\
 & FUH & 69.4 & 6,336 & -- & 33 \\
 & FSR & 62.5 & 7,676 & -- & 55 \\
 & FSH & 66.7 & 6,978 & -- & 52 \\
 & BUR & 77.8 & 5,086 & -- & 28 \\
 & BUH & \second{81.9} & \second{4,229} & -- & \second{27} \\
 & BSR & \best{84.7} & 6,295 & -- & 47 \\
 & BSH & \best{84.7} & 5,344 & -- & 44 \\
 & CHK & 79.2 & 7,771 & -- & 68 \\
\bottomrule
\end{tabular}

%% file: main.bbl

\begin{thebibliography}{43}


\ifx \showCODEN    \undefined \def \showCODEN     #1{\unskip}     \fi
\ifx \showISBNx    \undefined \def \showISBNx     #1{\unskip}     \fi
\ifx \showISBNxiii \undefined \def \showISBNxiii  #1{\unskip}     \fi
\ifx \showISSN     \undefined \def \showISSN      #1{\unskip}     \fi
\ifx \showLCCN     \undefined \def \showLCCN      #1{\unskip}     \fi
\ifx \shownote     \undefined \def \shownote      #1{#1}          \fi
\ifx \showarticletitle \undefined \def \showarticletitle #1{#1}   \fi
\ifx \showURL      \undefined \def \showURL       {\relax}        \fi
\providecommand\bibfield[2]{#2}
\providecommand\bibinfo[2]{#2}
\providecommand\natexlab[1]{#1}
\providecommand\showeprint[2][]{arXiv:#2}

\bibitem[Anchan and Sen(2026)]%
        {R27}
\bibfield{author}{\bibinfo{person}{Akshit Anchan} {and}
  \bibinfo{person}{Nayonika Sen}.} \bibinfo{year}{2026}\natexlab{}.
\newblock \bibinfo{title}{Attention Tax, Handoff Tax: A Stylised Model of When
  Multi-Agent {LLM} Systems Help}.
\newblock
\showeprint[arxiv]{2610.06069v1}
\href{https://doi.org/10.48550/arXiv.2610.06069}{doi:\nolinkurl{10.48550/arXiv.2610.06069}}
\newblock
\shownote{arXiv preprint}.


\bibitem[Banerjee and Chadha(2026)]%
        {R16}
\bibfield{author}{\bibinfo{person}{Pratyay Banerjee} {and}
  \bibinfo{person}{Ankit Chadha}.} \bibinfo{year}{2026}\natexlab{}.
\newblock \bibinfo{title}{Routed Graph Handoff: Adaptive Format Selection for
  Multi-Agent {LLM} Delegation}.
\newblock
\showeprint[arxiv]{2608.25277v1}~[cs.CL]
\href{https://doi.org/10.48550/arXiv.2608.25277}{doi:\nolinkurl{10.48550/arXiv.2608.25277}}
\newblock
\shownote{arXiv preprint; author-reported acceptance at EMNLP 2026}.


\bibitem[Bistarelli et~al\mbox{.}(2002)]%
        {R32}
\bibfield{author}{\bibinfo{person}{Stefano Bistarelli},
  \bibinfo{person}{Philippe Codognet}, {and} \bibinfo{person}{Francesca
  Rossi}.} \bibinfo{year}{2002}\natexlab{}.
\newblock \showarticletitle{Abstracting soft constraints: Framework,
  properties, examples}.
\newblock \bibinfo{journal}{\emph{Artificial Intelligence}}
  \bibinfo{volume}{139}, \bibinfo{number}{2} (\bibinfo{year}{2002}),
  \bibinfo{pages}{175--211}.
\newblock
\href{https://doi.org/10.1016/S0004-3702(02)00208-4}{doi:\nolinkurl{10.1016/S0004-3702(02)00208-4}}


\bibitem[Bistarelli et~al\mbox{.}(1997)]%
        {R03}
\bibfield{author}{\bibinfo{person}{Stefano Bistarelli}, \bibinfo{person}{Ugo
  Montanari}, {and} \bibinfo{person}{Francesca Rossi}.}
  \bibinfo{year}{1997}\natexlab{}.
\newblock \showarticletitle{Semiring-based constraint satisfaction and
  optimization}.
\newblock \bibinfo{journal}{\emph{J. ACM}} \bibinfo{volume}{44},
  \bibinfo{number}{2} (\bibinfo{year}{1997}), \bibinfo{pages}{201--236}.
\newblock
\href{https://doi.org/10.1145/256303.256306}{doi:\nolinkurl{10.1145/256303.256306}}


\bibitem[Boutilier et~al\mbox{.}(2004)]%
        {R02}
\bibfield{author}{\bibinfo{person}{Craig Boutilier}, \bibinfo{person}{Ronen~I.
  Brafman}, \bibinfo{person}{Carmel Domshlak}, \bibinfo{person}{Holger~H.
  Hoos}, {and} \bibinfo{person}{David Poole}.} \bibinfo{year}{2004}\natexlab{}.
\newblock \showarticletitle{{CP}-nets: A Tool for Representing and Reasoning
  with Conditional Ceteris Paribus Preference Statements}.
\newblock \bibinfo{journal}{\emph{Journal of Artificial Intelligence Research}}
   \bibinfo{volume}{21} (\bibinfo{year}{2004}), \bibinfo{pages}{135--191}.
\newblock
\href{https://doi.org/10.1613/jair.1234}{doi:\nolinkurl{10.1613/jair.1234}}


\bibitem[Cemri et~al\mbox{.}(2025)]%
        {R13}
\bibfield{author}{\bibinfo{person}{Mert Cemri}, \bibinfo{person}{Melissa~Z.
  Pan}, \bibinfo{person}{Shuyi Yang}, \bibinfo{person}{Lakshya~A. Agrawal},
  \bibinfo{person}{Bhavya Chopra}, \bibinfo{person}{Rishabh Tiwari},
  \bibinfo{person}{Kurt Keutzer}, \bibinfo{person}{Aditya Parameswaran},
  \bibinfo{person}{Dan Klein}, \bibinfo{person}{Kannan Ramchandran},
  \bibinfo{person}{Matei~A. Zaharia}, \bibinfo{person}{Joseph~E. Gonzalez},
  {and} \bibinfo{person}{Ion Stoica}.} \bibinfo{year}{2025}\natexlab{}.
\newblock \showarticletitle{Why Do Multi-Agent {LLM} Systems Fail?}. In
  \bibinfo{booktitle}{\emph{Advances in Neural Information Processing
  Systems}}, Vol.~\bibinfo{volume}{38}.
\newblock
\href{https://doi.org/10.52202/085713-4082}{doi:\nolinkurl{10.52202/085713-4082}}
\newblock
\shownote{Datasets and Benchmarks Track}.


\bibitem[Chen et~al\mbox{.}(2026b)]%
        {R22}
\bibfield{author}{\bibinfo{person}{Mengzhuo Chen}, \bibinfo{person}{Junjie
  Wang}, \bibinfo{person}{Fangwen Mu}, \bibinfo{person}{Yawen Wang},
  \bibinfo{person}{Zhe Liu}, \bibinfo{person}{Huanxiang Feng}, {and}
  \bibinfo{person}{Qing Wang}.} \bibinfo{year}{2026}\natexlab{b}.
\newblock \showarticletitle{Seeing the Whole Elephant: A Benchmark for Failure
  Attribution in {LLM}-based Multi-Agent Systems}. In
  \bibinfo{booktitle}{\emph{Proceedings of the 64th Annual Meeting of the
  Association for Computational Linguistics (Volume 1: Long Papers)}}.
  \bibinfo{publisher}{Association for Computational Linguistics},
  \bibinfo{pages}{19888--19905}.
\newblock
\href{https://doi.org/10.18653/v1/2026.acl-long.912}{doi:\nolinkurl{10.18653/v1/2026.acl-long.912}}


\bibitem[Chen et~al\mbox{.}(2026a)]%
        {RChen26gci}
\bibfield{author}{\bibinfo{person}{Xiaobo Chen}, \bibinfo{person}{Yan Mo},
  {and} \bibinfo{person}{Sihong He}.} \bibinfo{year}{2026}\natexlab{a}.
\newblock \bibinfo{title}{Green {CI}, Swallowed Errors: {LLM} Agents Clear
  Warnings but Keep the Bug}.
\newblock
\showeprint[arxiv]{2612.02421}
\href{https://doi.org/10.48550/arXiv.2612.02421}{doi:\nolinkurl{10.48550/arXiv.2612.02421}}
\newblock
\shownote{arXiv preprint}.


\bibitem[Chen et~al\mbox{.}(2026c)]%
        {RChen26abw}
\bibfield{author}{\bibinfo{person}{Xiaobo Chen}, \bibinfo{person}{Genliang
  Zhu}, \bibinfo{person}{Ziyuan Wang}, {and} \bibinfo{person}{Chu Wang}.}
  \bibinfo{year}{2026}\natexlab{c}.
\newblock \bibinfo{title}{Accepted but Wrong: Silent Failures of {LLM} Code
  Repairs after {API} Migrations}.
\newblock
\showeprint[arxiv]{2611.08269}
\href{https://doi.org/10.48550/arXiv.2611.08269}{doi:\nolinkurl{10.48550/arXiv.2611.08269}}
\newblock
\shownote{arXiv preprint}.


\bibitem[Chen et~al\mbox{.}(2026d)]%
        {RChen26sig}
\bibfield{author}{\bibinfo{person}{Xiaobo Chen}, \bibinfo{person}{Genliang
  Zhu}, \bibinfo{person}{Ziyuan Wang}, {and} \bibinfo{person}{Chu Wang}.}
  \bibinfo{year}{2026}\natexlab{d}.
\newblock \bibinfo{title}{Signed but Not Safe: Requirement Integrity in
  Multi-Agent {LLM} Handoffs}.
\newblock
\showeprint[arxiv]{2611.07483}
\href{https://doi.org/10.48550/arXiv.2611.07483}{doi:\nolinkurl{10.48550/arXiv.2611.07483}}
\newblock
\shownote{arXiv preprint}.


\bibitem[Choi et~al\mbox{.}(2026)]%
        {R21}
\bibfield{author}{\bibinfo{person}{Jihye Choi}, \bibinfo{person}{Jinsung Yoon},
  \bibinfo{person}{Jiefeng Chen}, \bibinfo{person}{Somesh Jha}, {and}
  \bibinfo{person}{Tomas Pfister}.} \bibinfo{year}{2026}\natexlab{}.
\newblock \showarticletitle{{ATLAS}: Constraints-Aware Multi-Agent
  Collaboration for Real-World Travel Planning}. In
  \bibinfo{booktitle}{\emph{International Conference on Learning
  Representations}}.
\newblock
\urldef\tempurl%
\url{https://proceedings.iclr.cc/paper_files/paper/2026/hash/6c78ae0c1140902bf3a430b1725bcc4e-Abstract-Conference.html}
\showURL{%
\tempurl}


\bibitem[Cobleigh et~al\mbox{.}(2003)]%
        {R06}
\bibfield{author}{\bibinfo{person}{Jamieson~M. Cobleigh},
  \bibinfo{person}{Dimitra Giannakopoulou}, {and} \bibinfo{person}{Corina~S.
  P{\u a}s{\u a}reanu}.} \bibinfo{year}{2003}\natexlab{}.
\newblock \showarticletitle{Learning Assumptions for Compositional
  Verification}. In \bibinfo{booktitle}{\emph{Tools and Algorithms for the
  Construction and Analysis of Systems}} \emph{(\bibinfo{series}{Lecture Notes
  in Computer Science}, Vol.~\bibinfo{volume}{2619})}.
  \bibinfo{publisher}{Springer}, \bibinfo{pages}{331--346}.
\newblock
\href{https://doi.org/10.1007/3-540-36577-X_24}{doi:\nolinkurl{10.1007/3-540-36577-X_24}}


\bibitem[Grattafiori et~al\mbox{.}(2024)]%
        {RLlama3}
\bibfield{author}{\bibinfo{person}{Aaron Grattafiori},
  \bibinfo{person}{Abhimanyu Dubey}, \bibinfo{person}{Abhinav Jauhri},
  \bibinfo{person}{Abhinav Pandey}, \bibinfo{person}{Abhishek Kadian},
  {et~al\mbox{.}}} \bibinfo{year}{2024}\natexlab{}.
\newblock \bibinfo{title}{The {Llama} 3 Herd of Models}.
\newblock
\showeprint[arxiv]{2407.21783}
\href{https://doi.org/10.48550/arXiv.2407.21783}{doi:\nolinkurl{10.48550/arXiv.2407.21783}}
\newblock
\shownote{arXiv preprint}.


\bibitem[Kahani and Bagherzadeh(2026)]%
        {RKah26}
\bibfield{author}{\bibinfo{person}{Nafiseh Kahani} {and}
  \bibinfo{person}{Mojtaba Bagherzadeh}.} \bibinfo{year}{2026}\natexlab{}.
\newblock \bibinfo{title}{Mutation Testing for Multi-Agent Workflows}.
\newblock
\showeprint[arxiv]{2611.09895}
\href{https://doi.org/10.48550/arXiv.2611.09895}{doi:\nolinkurl{10.48550/arXiv.2611.09895}}
\newblock
\shownote{arXiv preprint}.


\bibitem[Kapoor et~al\mbox{.}(2024)]%
        {RKap24}
\bibfield{author}{\bibinfo{person}{Sayash Kapoor}, \bibinfo{person}{Benedikt
  Stroebl}, \bibinfo{person}{Zachary~S. Siegel}, \bibinfo{person}{Nitya
  Nadgir}, {and} \bibinfo{person}{Arvind Narayanan}.}
  \bibinfo{year}{2024}\natexlab{}.
\newblock \bibinfo{title}{{AI} Agents That Matter}.
\newblock
\showeprint[arxiv]{2407.01502}
\href{https://doi.org/10.48550/arXiv.2407.01502}{doi:\nolinkurl{10.48550/arXiv.2407.01502}}
\newblock
\shownote{arXiv preprint}.


\bibitem[Kapp{\'e} et~al\mbox{.}(2016)]%
        {R08}
\bibfield{author}{\bibinfo{person}{Tobias Kapp{\'e}}, \bibinfo{person}{Farhad
  Arbab}, {and} \bibinfo{person}{Carolyn Talcott}.}
  \bibinfo{year}{2016}\natexlab{}.
\newblock \showarticletitle{A Compositional Framework for Preference-Aware
  Agents}. In \bibinfo{booktitle}{\emph{Verification and Validation of
  Cyber-Physical Systems ({V2CPS}-16)}} \emph{(\bibinfo{series}{Electronic
  Proceedings in Theoretical Computer Science}, Vol.~\bibinfo{volume}{232})}.
  \bibinfo{publisher}{Open Publishing Association}, \bibinfo{pages}{21--35}.
\newblock
\href{https://doi.org/10.4204/EPTCS.232.6}{doi:\nolinkurl{10.4204/EPTCS.232.6}}
\newblock
\shownote{Workshop proceedings}.


\bibitem[KC and Budathoki(2026)]%
        {R28}
\bibfield{author}{\bibinfo{person}{Dipesh KC} {and} \bibinfo{person}{Anjila
  Budathoki}.} \bibinfo{year}{2026}\natexlab{}.
\newblock \bibinfo{title}{Handoff Debt: The Rediscovery Cost When Coding Agents
  Take Over Interrupted Tasks}.
\newblock
\showeprint[arxiv]{2606.02875v2}
\href{https://doi.org/10.48550/arXiv.2606.02875}{doi:\nolinkurl{10.48550/arXiv.2606.02875}}
\newblock
\shownote{arXiv preprint}.


\bibitem[Kim et~al\mbox{.}(2024)]%
        {R11}
\bibfield{author}{\bibinfo{person}{Sehoon Kim}, \bibinfo{person}{Suhong Moon},
  \bibinfo{person}{Ryan Tabrizi}, \bibinfo{person}{Nicholas Lee},
  \bibinfo{person}{Michael~W. Mahoney}, \bibinfo{person}{Kurt Keutzer}, {and}
  \bibinfo{person}{Amir Gholami}.} \bibinfo{year}{2024}\natexlab{}.
\newblock \showarticletitle{An {LLM} Compiler for Parallel Function Calling}.
  In \bibinfo{booktitle}{\emph{Proceedings of the 41st International Conference
  on Machine Learning}} \emph{(\bibinfo{series}{Proceedings of Machine Learning
  Research}, Vol.~\bibinfo{volume}{235})}. \bibinfo{publisher}{PMLR},
  \bibinfo{pages}{24370--24391}.
\newblock
\urldef\tempurl%
\url{https://proceedings.mlr.press/v235/kim24y.html}
\showURL{%
\tempurl}


\bibitem[Li and Wang(2026)]%
        {R24}
\bibfield{author}{\bibinfo{person}{Bowen Li} {and} \bibinfo{person}{Guojun
  Wang}.} \bibinfo{year}{2026}\natexlab{}.
\newblock \bibinfo{title}{Governance at the Boundary: How Agent Decomposition
  Degrades Policy Compliance}.
\newblock
\showeprint[arxiv]{2608.16055v1}
\href{https://doi.org/10.48550/arXiv.2608.16055}{doi:\nolinkurl{10.48550/arXiv.2608.16055}}
\newblock
\shownote{arXiv preprint}.


\bibitem[Li et~al\mbox{.}(2026a)]%
        {R20}
\bibfield{author}{\bibinfo{person}{Jialin Li}, \bibinfo{person}{Zhenhao Chen},
  \bibinfo{person}{Hanjun Luo}, {and} \bibinfo{person}{Hanan Salam}.}
  \bibinfo{year}{2026}\natexlab{a}.
\newblock \bibinfo{title}{{PrefIx}: Understand and Adapt to User Preference in
  Human-Agent Interaction}.
\newblock
\showeprint[arxiv]{2602.06714v1}~[cs.HC]
\href{https://doi.org/10.48550/arXiv.2602.06714}{doi:\nolinkurl{10.48550/arXiv.2602.06714}}
\newblock
\shownote{arXiv preprint}.


\bibitem[Li et~al\mbox{.}(2026b)]%
        {R30}
\bibfield{author}{\bibinfo{person}{Tianxiao Li}, \bibinfo{person}{Yixing Ma},
  \bibinfo{person}{Haiquan Wen}, \bibinfo{person}{Zhenglin Huang},
  \bibinfo{person}{Qianyu Zhou}, {et~al\mbox{.}}}
  \bibinfo{year}{2026}\natexlab{b}.
\newblock \bibinfo{title}{Safe Multi-Agent Behavior Must Be Maintained, Not
  Merely Asserted: Constraint Drift in {LLM}-Based Multi-Agent Systems}.
\newblock
\showeprint[arxiv]{2605.10481}
\href{https://doi.org/10.48550/arXiv.2605.10481}{doi:\nolinkurl{10.48550/arXiv.2605.10481}}
\newblock
\shownote{arXiv preprint}.


\bibitem[Li(2026)]%
        {RLi26}
\bibfield{author}{\bibinfo{person}{Xiaoxiao Li}.}
  \bibinfo{year}{2026}\natexlab{}.
\newblock \bibinfo{title}{When Single-Agent with Skills Replace Multi-Agent
  Systems and When They Fail}.
\newblock
\showeprint[arxiv]{2601.04748}
\href{https://doi.org/10.48550/arXiv.2601.04748}{doi:\nolinkurl{10.48550/arXiv.2601.04748}}
\newblock
\shownote{arXiv preprint}.


\bibitem[Lin et~al\mbox{.}(2026)]%
        {R31}
\bibfield{author}{\bibinfo{person}{Yexiong Lin}, \bibinfo{person}{Shanshan Ye},
  \bibinfo{person}{Yu Yao}, \bibinfo{person}{Zhen Fang}, \bibinfo{person}{Bo
  Han}, {et~al\mbox{.}}} \bibinfo{year}{2026}\natexlab{}.
\newblock \bibinfo{title}{{SquidAgent}: Parallelize Wisely, Coordinate
  Efficiently}.
\newblock
\showeprint[arxiv]{2610.08647}
\href{https://doi.org/10.48550/arXiv.2610.08647}{doi:\nolinkurl{10.48550/arXiv.2610.08647}}
\newblock
\shownote{arXiv preprint}.


\bibitem[Lu et~al\mbox{.}(2025)]%
        {R15}
\bibfield{author}{\bibinfo{person}{Zhengdong Lu}, \bibinfo{person}{Weikai Lu},
  \bibinfo{person}{Yiling Tao}, \bibinfo{person}{Yun Dai},
  \bibinfo{person}{ZiXuan Chen}, \bibinfo{person}{Huiping Zhuang},
  \bibinfo{person}{Cen Chen}, \bibinfo{person}{Hao Peng}, {and}
  \bibinfo{person}{Ziqian Zeng}.} \bibinfo{year}{2025}\natexlab{}.
\newblock \bibinfo{title}{Decompose, Plan in Parallel, and Merge: A Novel
  Paradigm for Large Language Models based Planning with Multiple Constraints}.
\newblock
\showeprint[arxiv]{2506.02683v1}~[cs.CL]
\href{https://doi.org/10.48550/arXiv.2506.02683}{doi:\nolinkurl{10.48550/arXiv.2506.02683}}
\newblock
\shownote{arXiv preprint}.


\bibitem[Miller(2024)]%
        {RMil24}
\bibfield{author}{\bibinfo{person}{Evan Miller}.}
  \bibinfo{year}{2024}\natexlab{}.
\newblock \bibinfo{title}{Adding Error Bars to Evals: A Statistical Approach to
  Language Model Evaluations}.
\newblock
\showeprint[arxiv]{2411.00640}
\href{https://doi.org/10.48550/arXiv.2411.00640}{doi:\nolinkurl{10.48550/arXiv.2411.00640}}
\newblock
\shownote{arXiv preprint}.


\bibitem[Pakhomov et~al\mbox{.}(2026)]%
        {RPak26}
\bibfield{author}{\bibinfo{person}{Egor Pakhomov}, \bibinfo{person}{Anurag
  Koul}, \bibinfo{person}{Hongjun Liu}, \bibinfo{person}{Bo Pang},
  \bibinfo{person}{Shafiq Joty}, {and} \bibinfo{person}{Erik Nijkamp}.}
  \bibinfo{year}{2026}\natexlab{}.
\newblock \bibinfo{title}{Cleaning an Agent's History Hurts When the World
  Still Holds the Error}.
\newblock
\showeprint[arxiv]{2611.14654}
\href{https://doi.org/10.48550/arXiv.2611.14654}{doi:\nolinkurl{10.48550/arXiv.2611.14654}}
\newblock
\shownote{arXiv preprint}.


\bibitem[Petcu and Faltings(2005)]%
        {R05}
\bibfield{author}{\bibinfo{person}{Adrian Petcu} {and} \bibinfo{person}{Boi
  Faltings}.} \bibinfo{year}{2005}\natexlab{}.
\newblock \showarticletitle{A Scalable Method for Multiagent Constraint
  Optimization}. In \bibinfo{booktitle}{\emph{Proceedings of the 19th
  International Joint Conference on Artificial Intelligence}}.
  \bibinfo{pages}{266--271}.
\newblock
\urldef\tempurl%
\url{https://www.ijcai.org/Proceedings/05/Papers/0445.pdf}
\showURL{%
\tempurl}


\bibitem[Qi et~al\mbox{.}(2025)]%
        {R12}
\bibfield{author}{\bibinfo{person}{Yunjia Qi}, \bibinfo{person}{Hao Peng},
  \bibinfo{person}{Xiaozhi Wang}, \bibinfo{person}{Amy Xin},
  \bibinfo{person}{Youfeng Liu}, \bibinfo{person}{Bin Xu}, \bibinfo{person}{Lei
  Hou}, {and} \bibinfo{person}{Juanzi Li}.} \bibinfo{year}{2025}\natexlab{}.
\newblock \showarticletitle{{AGENTIF}: Benchmarking Large Language Models
  Instruction Following Ability in Agentic Scenarios}. In
  \bibinfo{booktitle}{\emph{Advances in Neural Information Processing
  Systems}}, Vol.~\bibinfo{volume}{38}.
\newblock
\href{https://doi.org/10.52202/085713-1892}{doi:\nolinkurl{10.52202/085713-1892}}
\newblock
\shownote{Datasets and Benchmarks Track; arXiv:2505.16944}.


\bibitem[Salemi et~al\mbox{.}(2024)]%
        {R34}
\bibfield{author}{\bibinfo{person}{Alireza Salemi}, \bibinfo{person}{Sheshera
  Mysore}, \bibinfo{person}{Michael Bendersky}, {and} \bibinfo{person}{Hamed
  Zamani}.} \bibinfo{year}{2024}\natexlab{}.
\newblock \showarticletitle{{LaMP}: When Large Language Models Meet
  Personalization}. In \bibinfo{booktitle}{\emph{Proceedings of the 62nd Annual
  Meeting of the Association for Computational Linguistics (Volume 1: Long
  Papers)}}. \bibinfo{publisher}{Association for Computational Linguistics},
  \bibinfo{pages}{7370--7392}.
\newblock
\href{https://doi.org/10.18653/v1/2024.acl-long.399}{doi:\nolinkurl{10.18653/v1/2024.acl-long.399}}


\bibitem[Srinivasan et~al\mbox{.}(2026)]%
        {R18}
\bibfield{author}{\bibinfo{person}{Tejas Srinivasan}, \bibinfo{person}{Shikib
  Mehri}, \bibinfo{person}{Nandita~Shankar Naik}, \bibinfo{person}{Anirban
  Das}, \bibinfo{person}{William~M. Campbell}, {and} \bibinfo{person}{Jesse
  Thomason}.} \bibinfo{year}{2026}\natexlab{}.
\newblock \bibinfo{title}{{AcCoRD}: Evaluating User-Agent Collaboration Under
  Realistic User Preference Dynamics}.
\newblock
\showeprint[arxiv]{2608.27818v1}~[cs.AI]
\href{https://doi.org/10.48550/arXiv.2608.27818}{doi:\nolinkurl{10.48550/arXiv.2608.27818}}
\newblock
\shownote{arXiv preprint}.


\bibitem[Stojanovska et~al\mbox{.}(2026)]%
        {RSto26}
\bibfield{author}{\bibinfo{person}{Tamara Stojanovska},
  \bibinfo{person}{Elisabeth Kirsten}, \bibinfo{person}{Leon Swazinna}, {and}
  \bibinfo{person}{Muhammad~Bilal Zafar}.} \bibinfo{year}{2026}\natexlab{}.
\newblock \bibinfo{title}{Lost in Delegation: Studying the Effectiveness of
  Task Orchestration in Generative Search}.
\newblock
\showeprint[arxiv]{2611.16526}
\href{https://doi.org/10.48550/arXiv.2611.16526}{doi:\nolinkurl{10.48550/arXiv.2611.16526}}
\newblock
\shownote{arXiv preprint}.


\bibitem[Toma{\v s}ev et~al\mbox{.}(2026)]%
        {R17}
\bibfield{author}{\bibinfo{person}{Nenad Toma{\v s}ev}, \bibinfo{person}{Matija
  Franklin}, {and} \bibinfo{person}{Simon Osindero}.}
  \bibinfo{year}{2026}\natexlab{}.
\newblock \bibinfo{title}{Intelligent {AI} Delegation}.
\newblock
\showeprint[arxiv]{2602.11865v1}~[cs.AI]
\href{https://doi.org/10.48550/arXiv.2602.11865}{doi:\nolinkurl{10.48550/arXiv.2602.11865}}
\newblock
\shownote{arXiv preprint}.


\bibitem[Wang and Mannby(2026)]%
        {RWan26}
\bibfield{author}{\bibinfo{person}{Keegan Wang} {and} \bibinfo{person}{Anantika
  Mannby}.} \bibinfo{year}{2026}\natexlab{}.
\newblock \bibinfo{title}{Only as Safe as the Weakest Agent: A Break That
  Appears Only When the System Is Multi-Agent}.
\newblock
\showeprint[arxiv]{2611.17520}
\href{https://doi.org/10.48550/arXiv.2611.17520}{doi:\nolinkurl{10.48550/arXiv.2611.17520}}
\newblock
\shownote{arXiv preprint}.


\bibitem[Wang et~al\mbox{.}(2026a)]%
        {R23}
\bibfield{author}{\bibinfo{person}{Yian Wang}, \bibinfo{person}{Agam Goyal},
  \bibinfo{person}{Eshwar Chandrasekharan}, {and} \bibinfo{person}{Hari
  Sundaram}.} \bibinfo{year}{2026}\natexlab{a}.
\newblock \bibinfo{title}{Facts Without Rules: Boundary Metadata Collapse in
  Multi-Agent {LLM} Handoffs}.
\newblock
\showeprint[arxiv]{2608.29028v1}
\href{https://doi.org/10.48550/arXiv.2608.29028}{doi:\nolinkurl{10.48550/arXiv.2608.29028}}
\newblock
\shownote{arXiv preprint}.


\bibitem[Wang et~al\mbox{.}(2026b)]%
        {R25}
\bibfield{author}{\bibinfo{person}{Zhiqi Wang}, \bibinfo{person}{Yichi Zhang},
  \bibinfo{person}{Dongwon Lee}, \bibinfo{person}{Nathalie Baracaldo}, {and}
  \bibinfo{person}{Yuchen Yang}.} \bibinfo{year}{2026}\natexlab{b}.
\newblock \bibinfo{title}{Lost in Context Compaction: When {LLM} Systems Drop
  Side Constraints}.
\newblock
\showeprint[arxiv]{2608.11242v2}
\href{https://doi.org/10.48550/arXiv.2608.11242}{doi:\nolinkurl{10.48550/arXiv.2608.11242}}
\newblock
\shownote{arXiv preprint}.


\bibitem[Xie et~al\mbox{.}(2024)]%
        {R10}
\bibfield{author}{\bibinfo{person}{Jian Xie}, \bibinfo{person}{Kai Zhang},
  \bibinfo{person}{Jiangjie Chen}, \bibinfo{person}{Tinghui Zhu},
  \bibinfo{person}{Renze Lou}, \bibinfo{person}{Yuandong Tian},
  \bibinfo{person}{Yanghua Xiao}, {and} \bibinfo{person}{Yu Su}.}
  \bibinfo{year}{2024}\natexlab{}.
\newblock \showarticletitle{{TravelPlanner}: A Benchmark for Real-World
  Planning with Language Agents}. In \bibinfo{booktitle}{\emph{Proceedings of
  the 41st International Conference on Machine Learning}}
  \emph{(\bibinfo{series}{Proceedings of Machine Learning Research},
  Vol.~\bibinfo{volume}{235})}. \bibinfo{publisher}{PMLR},
  \bibinfo{pages}{54590--54613}.
\newblock
\urldef\tempurl%
\url{https://proceedings.mlr.press/v235/xie24j.html}
\showURL{%
\tempurl}


\bibitem[Xu et~al\mbox{.}(2026)]%
        {R29}
\bibfield{author}{\bibinfo{person}{Zhuoning Xu}, \bibinfo{person}{Xiucheng
  Zhang}, \bibinfo{person}{Hanjun Luo}, \bibinfo{person}{Yingbin Jin},
  \bibinfo{person}{Yinpeng Dong}, {et~al\mbox{.}}}
  \bibinfo{year}{2026}\natexlab{}.
\newblock \bibinfo{title}{{MasDrift}: Benchmarking Authorization Preservation
  Across Multi-Agent Architectures}.
\newblock
\showeprint[arxiv]{2608.07556}
\href{https://doi.org/10.48550/arXiv.2608.07556}{doi:\nolinkurl{10.48550/arXiv.2608.07556}}
\newblock
\shownote{arXiv preprint}.


\bibitem[Yang et~al\mbox{.}(2025)]%
        {RQwen3}
\bibfield{author}{\bibinfo{person}{An Yang}, \bibinfo{person}{Anfeng Li},
  \bibinfo{person}{Baosong Yang}, \bibinfo{person}{Beichen Zhang},
  \bibinfo{person}{Binyuan Hui}, \bibinfo{person}{Bo Zheng},
  \bibinfo{person}{Bowen Yu}, \bibinfo{person}{Chang Gao}, {et~al\mbox{.}}}
  \bibinfo{year}{2025}\natexlab{}.
\newblock \bibinfo{title}{{Qwen3} Technical Report}.
\newblock
\showeprint[arxiv]{2505.09388}
\href{https://doi.org/10.48550/arXiv.2505.09388}{doi:\nolinkurl{10.48550/arXiv.2505.09388}}
\newblock
\shownote{arXiv preprint}.


\bibitem[Yokoo et~al\mbox{.}(1998)]%
        {R04}
\bibfield{author}{\bibinfo{person}{Makoto Yokoo}, \bibinfo{person}{Edmund~H.
  Durfee}, \bibinfo{person}{Toru Ishida}, {and} \bibinfo{person}{Kazuhiro
  Kuwabara}.} \bibinfo{year}{1998}\natexlab{}.
\newblock \showarticletitle{The Distributed Constraint Satisfaction Problem:
  Formalization and Algorithms}.
\newblock \bibinfo{journal}{\emph{IEEE Transactions on Knowledge and Data
  Engineering}} \bibinfo{volume}{10}, \bibinfo{number}{5}
  (\bibinfo{year}{1998}), \bibinfo{pages}{673--685}.
\newblock
\href{https://doi.org/10.1109/69.729707}{doi:\nolinkurl{10.1109/69.729707}}


\bibitem[Zhang et~al\mbox{.}(2025a)]%
        {R01}
\bibfield{author}{\bibinfo{person}{Cong Zhang}, \bibinfo{person}{{Derrick Goh
  Xin Deik}}, \bibinfo{person}{Dexun Li}, \bibinfo{person}{Hao Zhang}, {and}
  \bibinfo{person}{Yong Liu}.} \bibinfo{year}{2025}\natexlab{a}.
\newblock \showarticletitle{Planning with Multi-Constraints via Collaborative
  Language Agents}. In \bibinfo{booktitle}{\emph{Proceedings of the 31st
  International Conference on Computational Linguistics}}.
  \bibinfo{publisher}{Association for Computational Linguistics},
  \bibinfo{pages}{10054--10082}.
\newblock
\urldef\tempurl%
\url{https://aclanthology.org/2025.coling-main.672/}
\showURL{%
\tempurl}


\bibitem[Zhang et~al\mbox{.}(2025b)]%
        {R14}
\bibfield{author}{\bibinfo{person}{Shaokun Zhang}, \bibinfo{person}{Ming Yin},
  \bibinfo{person}{Jieyu Zhang}, \bibinfo{person}{Jiale Liu},
  \bibinfo{person}{Zhiguang Han}, \bibinfo{person}{Jingyang Zhang},
  \bibinfo{person}{Beibin Li}, \bibinfo{person}{Chi Wang},
  \bibinfo{person}{Huazheng Wang}, \bibinfo{person}{Yiran Chen}, {and}
  \bibinfo{person}{Qingyun Wu}.} \bibinfo{year}{2025}\natexlab{b}.
\newblock \showarticletitle{Which Agent Causes Task Failures and When? On
  Automated Failure Attribution of {LLM} Multi-Agent Systems}. In
  \bibinfo{booktitle}{\emph{Proceedings of the 42nd International Conference on
  Machine Learning}} \emph{(\bibinfo{series}{Proceedings of Machine Learning
  Research}, Vol.~\bibinfo{volume}{267})}. \bibinfo{publisher}{PMLR},
  \bibinfo{pages}{76583--76599}.
\newblock
\urldef\tempurl%
\url{https://proceedings.mlr.press/v267/zhang25cq.html}
\showURL{%
\tempurl}


\bibitem[Zhao et~al\mbox{.}(2025)]%
        {R09}
\bibfield{author}{\bibinfo{person}{Siyan Zhao}, \bibinfo{person}{Mingyi Hong},
  \bibinfo{person}{Yang Liu}, \bibinfo{person}{Devamanyu Hazarika}, {and}
  \bibinfo{person}{Kaixiang Lin}.} \bibinfo{year}{2025}\natexlab{}.
\newblock \showarticletitle{Do {LLM}s Recognize Your Preferences? Evaluating
  Personalized Preference Following in {LLM}s}. In
  \bibinfo{booktitle}{\emph{International Conference on Learning
  Representations}}.
\newblock
\urldef\tempurl%
\url{https://proceedings.iclr.cc/paper_files/paper/2025/hash/28a46044775d97a4efcbcf14e7f13209-Abstract-Conference.html}
\showURL{%
\tempurl}


\bibitem[Zhu et~al\mbox{.}(2025)]%
        {RZhu25}
\bibfield{author}{\bibinfo{person}{Yuxuan Zhu}, \bibinfo{person}{Tengjun Jin},
  \bibinfo{person}{Yada Pruksachatkun}, \bibinfo{person}{Andy Zhang},
  \bibinfo{person}{Shu Liu}, \bibinfo{person}{Sasha Cui},
  \bibinfo{person}{Sayash Kapoor}, \bibinfo{person}{Shayne Longpre},
  {et~al\mbox{.}}} \bibinfo{year}{2025}\natexlab{}.
\newblock \showarticletitle{Establishing Best Practices in Building Rigorous
  Agentic Benchmarks}. In \bibinfo{booktitle}{\emph{Advances in Neural
  Information Processing Systems}}, Vol.~\bibinfo{volume}{38}.
  \bibinfo{pages}{184435--184475}.
\newblock
\href{https://doi.org/10.52202/085713-5547}{doi:\nolinkurl{10.52202/085713-5547}}


\end{thebibliography}
